\documentclass[journal]{IEEETran}

\usepackage{graphicx}
\usepackage{xcolor}
\usepackage{svg}
\usepackage{multirow}
\usepackage{booktabs}
\usepackage[algoruled, vlined, noend, linesnumbered]{algorithm2e}
\usepackage{eso-pic}
\usepackage{soul}
\usepackage{bm}

\usepackage{amsmath}
\usepackage{amssymb}
\usepackage{subcaption}
\usepackage{todonotes}
\usepackage{mathtools}
\usepackage{centernot}
\usepackage{listings} %
\usepackage{diagbox}
\usepackage{adjustbox} %

\usepackage{enumitem}

\makeatletter
\let\NAT@parse\undefined
\makeatother
\usepackage{hyperref}
\hypersetup{pdfa,colorlinks,bookmarksopen,bookmarksnumbered,allcolors=blue}
\usepackage{cite}

\usepackage{tikz}
\usetikzlibrary{automata,positioning,shapes,arrows,shadows,shadows.blur, fit, decorations.pathmorphing}

\usepackage{comment}

\usepackage[
activate   = {true},
protrusion = true,
expansion  = true,
kerning    = true,
spacing    = true,
tracking   = false,
auto       = true,
selected   = true,
factor     = 1000,
stretch    = 20,
shrink     = 20,
]{microtype}

\usepackage{amsthm}

\newtheoremstyle{main}
                {1em}                                                %
                {1em}                                              %
                {\normalfont}                                        %
                {0pt}                                                %
                {\scshape}                                           %
                {\\*}                                                %
                {2pt}                                                %
                {\thmname{#1}\thmnumber{ #2}: \thmnote{\itshape #3}} %

\newtheorem{problem}{Problem}
\newtheorem{proposition}{Proposition}
\newtheorem{theorem}{Theorem}

\newtheorem{definition}{Definition}
\newtheorem{remark}{Remark}
\newtheorem{corollary}{Corollary}
\newtheorem{lemma}{Lemma}

\newtheorem{example}{Example}

\newcommand{\lang}{\mathcal{L}}
\newcommand{\A}{\mathcal{A}}

\newcommand{\G}{\mathcal{G}}    %
\newcommand{\PA}{\mathcal{P}}   %

\newcommand{\Tau}{\mathrm{T}}   %
\newcommand{\gTau}{\mathrm{T}}   %
\newcommand{\pTau}{\bm{\mathrm{T}}}   %
\newcommand{\ptau}{\bm{\tau}}   %
\newcommand{\gSigma}{\Sigma}   %
\newcommand{\pSigma}{\bm{\Sigma}}   %
\newcommand{\psigma}{\bm{\sigma}}   %
\renewcommand{\phi}{\varphi}
\newcommand{\play}{P}
\newcommand{\aterm}{a_{\text{term}}}
\newcommand{\sterm}{s_{\text{term}}}

\newcommand{\vterm}{v_{\text{term}}}

\def\Sys{\textsf{Sys}\xspace}
\def\Env{\textsf{Env}\xspace}
\DeclareMathOperator{\last}{last} %
\DeclareMathOperator{\Val}{Val} %
\DeclareMathOperator{\aVal}{aVal}   %
\DeclareMathOperator{\cVal}{cVal}   %
\DeclareMathOperator{\acVal}{acVal}   %

\DeclareMathOperator\adm{\textbf{Adm}\xspace}
\DeclareMathOperator\hadm{\textbf{HAdm}\xspace}
\DeclareMathOperator\admrat{\textbf{Adm-Rat}\xspace}
\DeclareMathOperator\safeadm{\textbf{SAdm}\xspace}
\DeclareMathOperator{\safe}{\textbf{safe}\xspace}   %
\DeclareMathOperator{\win}{win} %
\DeclareMathOperator{\los}{los} %
\DeclareMathOperator{\pen}{pen}
\DeclareMathOperator{\hopeful}{\raisebox{-0.5ex}{\scriptsize HF}}   %
\DeclareMathOperator{\hopeless}{\raisebox{-0.5ex}{\scriptsize {HL}}}   %

\DeclareMathOperator\rand{\textbf{Rand}\xspace} %

\DeclareMathOperator*{\arginf}{arg\,inf}

\newcommand{\subtitle}[1]{%
 \posttitle{%
  \par\end{center}
  \begin{center}\large#1\end{center}
  \vskip0.5em}%
}

\newcommand{\U}{\mathcal{U}}

\newcommand{\Next}{\mathcal{X}}
\newcommand{\Until}{\mathop{\U}}
\newcommand{\Eventually}{\mathcal{F}}
\newcommand{\Globally}{\mathcal{G}}
\newcommand{\trueVal}{\mathit{true}} %

\newcommand{\ltl}{{\sf LTL}\xspace}
\newcommand{\ltlf}{{\sf LTL}_f\xspace}

\DeclareMathOperator{\wco}{\textbf{WCO}}

\DeclareMathOperator{\sco}{\textbf{SCO}}

\DeclareMathOperator{\coop}{\textbf{Co-Op}}
\DeclareMathOperator{\wcoop}{\textbf{WCo-Op}}

\newif\ifproof
\prooffalse %

\definecolor{Gray}{gray}{0.85}
\definecolor{LightCyan}{rgb}{0.88,1,1}

\usetikzlibrary{calc}
\newcommand{\AsymCloud}[3]{
\begin{scope}[shift={#1},scale=#3]
\draw (-1.6,-0.7) .. controls (-2.3,-1.1)
and (-2.7,0.3) .. (-1.7,0.3)coordinate(asy1) .. controls (-1.6,0.7)
and (-1.2,0.9) .. (-0.8,0.7) .. controls (-0.5,1.5)
and (0.6,1.3) .. (0.7,0.5) .. controls (1.5,0.4)
and (1.2,-1) .. (0.4,-0.6)coordinate(asy2) .. controls (0.2,-1)
and (-0.2,-1) .. (-0.5,-0.7) .. controls (-0.9,-1)
and (-1.3,-1) .. cycle;
\node at ($(asy1)!0.5!(asy2)$) {#2};
\end{scope}
}

\SetCommentSty{commentfont}

\SetKwComment{Comment}{$\triangleright$ }{}

\newcommand{\edit}[1]{\textcolor{black}{#1}}
\newcommand{\nedit}[1]{\textcolor{black}{#1}}

\title{\LARGE \bf
Admissible Over Winning:\\Rational Reactive Synthesis in Robotics
}

\author{Karan Muvvala and Morteza Lahijanian%
\thanks{*Authors are with the Department of Aerospace Engineering Sciences at the University of Colorado Boulder, CO, USA
        {\tt\small \{\textit{firstname}.\textit{lastname}\}@colorado.edu}
        }%
}

\begin{document}
\AddToShipoutPictureBG*{%
  \AtPageUpperLeft{%
    \hspace{12.5cm}%
    \raisebox{-1.5cm}{%
      \makebox[0pt][r]{\textbf{Preprint Under Review}}}}}

\maketitle
\thispagestyle{empty}
\pagestyle{empty}

\begin{abstract}  
    
    Reactive synthesis is a framework for synthesizing strategies for robots from high-level (task) requirements to interact with dynamic environments.  This is typically achieved through modeling the interaction as a 2-player reachability game and computing a \emph{winning} strategy. However, winning strategies may not exist, even in simple scenarios. In such cases, it is still desirable for the robot to attempt the task rather than ``give up."
    In this work, we explore the notion of admissibility to define strategies beyond winning, tailored for robotic systems.
    We introduce an ordering of admissible strategies and define \emph{admissibly-rational strategies}, which aim to be winning and cooperative when possible, and task-feasibility preserving and hopeful when necessary. 
    We provide a theoretical analysis of these strategies, showing that they always exist \nedit{whenever the task can be achieved} and can be implemented using memoryless strategies. We then present an efficient fixed-point-based algorithm for their synthesis. Finally, through benchmarks and case studies in mobile robotics and robotic manipulation, we demonstrate that admissibly-rational strategies yield desirable behaviors both quantitatively and qualitatively.
\end{abstract}

\section{Introduction}

\IEEEPARstart{R}{eactive} synthesis
in robotics is the problem of automatically generating strategies for robotic systems to interact with a dynamic environment with the purpose of achieving a complex task expressed in a formal language.
Its applications span various domains, from human-robot interaction~\cite{kress2018synthesis, schlossman2019toward, he2017reactive} to autonomous navigation~\cite{kress2009temporal, bhatia2011motion, wongpiromsarn2023formal}, where robots face uncertainty and adversarial conditions. The interaction is modeled as a game between the robot and the environment, and the goal is to find a \emph{winning strategy} for the robot which guarantees task achievement, regardless of the environment’s actions. However, in complex scenarios, such strategies may not always exist, leading to robot's inability to take actions strategically.
To address this, the concept of \emph{best effort} \cite{benjamin2021best} was introduced but appears too optimistic for robotics. Another approach, \emph{admissibility} \cite{brandenburger2008admissibility, berwanger2007admissibility}, relaxes winning strategies, but existing work assumes rationality and known objectives for the environment, which is unrealistic for robotics. 
In this work, we aim to use the concept of admissibility to define strategies beyond winning, specifically tailored for robotic systems, and develop an \emph{efficient} reactive synthesis algorithm to generate such strategies.

Consider a human-robot co-assembly scenario in Fig. 1, where the task of the robot is to build an arch on the right side of the table using the blocks while a human may also manipulate them.
The corresponding game abstraction modeling the interaction between the robot (\Sys player) and human (\Env player) is shown in Fig. \ref{fig: manip_abs}.
The robot has no \emph{winning strategy} to complete the task as the human can always undo its progress. Hence, standard synthesis algorithms cannot generate a strategy, causing the robot to effectively `give up'. However, the robot still has a \textit{chance} to complete the task if the human does not intervene, partially cooperates, or even makes miscalculated moves. Therefore, instead of giving up, the robot should try its best to pursue the goal in a principled manner, while avoiding overly optimistic assumptions about human behavior. This work aims to enable exactly this behavior.

To approach this problem, we draw inspiration from admissible strategies \cite{berwanger2007admissibility, brandenburger2008admissibility}.  
Admissible strategies are
strategies that are not dominated by others based on an ordering, e.g., induced by action costs.  
A desirable property of admissible strategies is that they always exist.
However, they are too broad, leading to large behavioral variations, most of which can be undesirable in robotics.
Our key insight is that, given a robotic task specification in \textit{linear temporal logic over finite traces} ($\ltlf$)~\cite{vardi2013ltlf}, a popular formal language to express complex tasks, the objective in the game becomes reachability in an extended state space. This naturally partitions the state space intro three regions: \emph{winning}, \emph{pending}, and \emph{losing}. 
This partitioning enables us to focus on a specific subclass of admissible strategies that yield desirable behaviors in each region.

\begin{figure}[t!]
    \centering
    \includegraphics[width=0.85\linewidth]
    {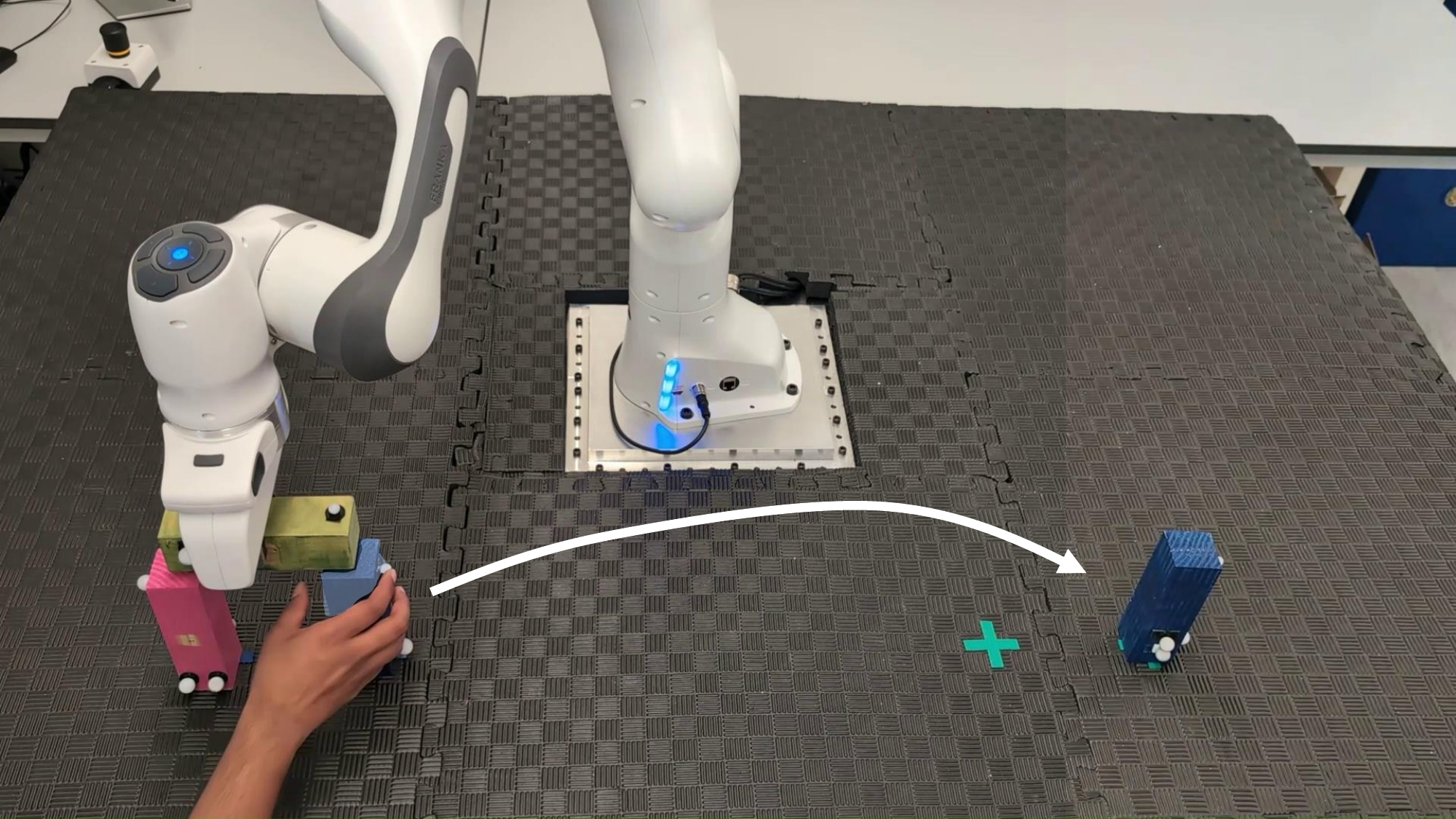}
    \caption{Human-robot co-assembly example. Prior approaches fail to synthesize a winning strategy due to human intervention. 
    }
    \label{fig: manip_mot}
\end{figure}

Namely, in the winning region, we define a subset of admissible strategies that guarantee task completion while seeking cooperation. 
In the pending region, we combine notions of \emph{invariance} and admissibility to ensure that the task remains feasible while attempting to complete it. For the cases that task feasibility cannot be guaranteed, we introduce the notion of \textit{hopeful-admissible strategies}, which assume that the environment player does not always take the worst possible actions. By integrating these concepts, we construct the notion of \emph{admissibly-rational strategies} and 
show that they always exist (including for the example in Fig.~\ref{fig: manip_mot}) \nedit{whenever the task is achievable}.
Further, we prove that these strategies are history-independent (memoryless) and hence are attractive from computational perspective. Finally,
we introduce a polynomial-time algorithm for synthesis of these strategies.
Our experiments demonstrate that admissibly-rational strategies produce desirable behaviors.

In short, our key contributions are fivefold.   
\begin{enumerate}[label=\roman*.]
    \item
    We introduce admissibly-rational strategies for robotic reactive synthesis and show that they always exist \nedit{whenever task is achievable}.
    \item We show that, unlike general admissible strategies,
    admissibly-rational strategy can be implemented using memoryless strategies.
    \item We provide an efficient synthesis algorithm that is sound and complete. 
    \item We illustrate the advantage of these strategies as well as the emergent behavior in two sets of case studies: a human-robot manipulation domain and gridworld domain.
    We demonstrate that a robot playing admissibly rational produces effective and intuitive behaviors.
    \item Finally, we provide a reactive synthesis tool for admissibly-rational strategies for the community. (The tool 
    will be made publicly available upon the manuscript's acceptance.)
\end{enumerate}

\subsection{Related Work} 
Existing approaches that address similar challenges arising from the inability to guarantee task completion can be broadly classified into three categories: methods that 
(a) revise the task specification for the \Sys player to partially satisfy it,
(b) add assumptions on the \Env player to constrain its behavior, and 
(c) define alternate notions of strategies and guarantees to enable \Sys player to operate beyond its winning region.

\paragraph{Specification revision (partial satisfaction)} 
A task can be rendered infeasible if either the system lacks the physical capability (unsatisfiable), or the environment prevents completion (unrealizable). Work \cite{raman2012automated} systematically analyzes infeasible tasks, classifies it, and provides feedback to the user on why it cannot be satisfied. For unrealizable specifications, \cite{fainekos2011, kim2015minimal, Lahijanian:CDC:2016} not only offer feedback, they automate
the process of synthesizing a provably-correct minimally revised task that is satisfiable. Their approach uses a metric to quantify the difference between the original and revised task.  Then, they formulate it as SAT problem and compute a minimally revised satisfiable task. However, this problem is NP-complete and generally hard to solve.

Works \cite{Maly:HSCC:2013, lahijanian2016partial, lahijanian2015time, ren2024ltl} focus on unsatisfiable tasks. 
Specifically, \cite{Maly:HSCC:2013, lahijanian2016partial} introduce qualitative approaches to partial satisfaction based on modifications to the way progress can be made on the automaton that represents the Linear Temporal Logic (\ltl) task. The method prevents violations \edit{of} the hard (safety) constraints and enables partial achievement of the soft (liveness) requirements. 
In \cite{lahijanian2015time}, a quantitative approach is proposed based on user-defined violation costs to atomic symbols that make up the $\ltl$ task.  Then, the synthesis algorithm computes a plan that minimizes the total cost of violation.
Work \cite{ren2024ltl} explores online optimal replanning approach for unrealizable and unsatisfiable $\ltl$ tasks 
by combining distance metrics over automatons with D* Lite heuristic graph search\cite{guo2015multi, koenig2005fast}. 

All these approaches are developed for the planning setting, where there is no adversarial \Env, and thus they are able to reduce the problem to the computation of an optimal path in a graph. In contrast \cite{dimitrova2020reactive, dimitrova2018maximum}, consider the worst-case \Env behavior and iteratively solve the problem using SAT solvers. However, input to the synthesis algorithm consists of a set of hard specifications which must be satisfied by \Sys and a set of soft specifications which describe other desired, possibly prioritized properties, whose violation is acceptable. In this work, we consider unrealizable tasks as there exists \Env behavior(s) such that \Sys cannot enforce task completion. 
Further, we do not decompose the task into hard-soft constraints.  Rather, our approach aims to complete the entire task by enabling \Sys to strategically interact with \Env until an opportunity for full satisfaction arises, and then seize the moment.

\paragraph{Imposing assumptions on the \Env player} 
This line of work considers winning strategy synthesis for \Sys player under some assumptions on \Env player. Two popular choices for enforcing \Env assumptions are: (i) specifying them as an \ltl formula, and (ii) incorporating the assumptions in the abstraction. In the Formal Methods community, the former has been explored using the Assume-Guarantee paradigm \cite{chatterjee2007assume, kress2018synthesis}. Unfortunately, the synthesis algorithms are 2-EXPTIME complete (in the size of the formula), and for the GR(1) fragment of \ltl, require three-nested fixed-point computation~\cite{bloem2012synthesis}. In the planning community, \emph{fairness} assumptions on the \Env player have been explored. Intuitively, such assumptions force \Env to allow \Sys player to make progress towards the goal \cite{francez1986fairness, schmuck2023solving, banerjee2023fast}. 
Fully Observable Nondeterministic Domains (FOND)  have been used to encode \Env assumptions directly in the abstraction \cite{Geffner2013}. However, planning with FOND is 2-EXPTIME complete and does not scale to large problems \cite{camacho2017non, de2018automata}.

Furthermore, in Formal Methods, assume-admissible synthesis \cite{brenguier2014complexity, brenguier2015assume} has been developed to compute strategies assuming all players pursue known objectives admissibly. Similarly, the robotics community has explored non-dominated (admissible) strategies under incomplete information \cite{kulkarni2019opportunistic} or for multi-objective MDPs using stochastic dominance \cite{rahmani2024preference}. Unlike these works, we make no assumptions about the \Env player's objectives, which are often unavailable. Instead, we focus on a zero-sum setting and synthesize admissible strategies that enable \Sys to operate effectively beyond the winning region in 2-player turn-based games.

\paragraph{Beyond Winning Strategies}
Several works explore alternatives to winning strategies, particularly Best Effort (BE) strategies and admissible strategies \cite{faella2009admissible, berwanger2007admissibility, de2023symbolic, benjamin2021best, van2025little, jamroga2023pretty, brandenburger2008admissibility, brenguier2014complexity}.

In the Formal Methods community, \cite{faella2009admissible} introduces BE strategies for $\omega$-regular objectives using dominance, with follow-up works focusing on automata-theoretic algorithms \cite{benjamin2021best} and extensions to nondeterministic planning domains \cite{de2023ltlf, de2023symbolic}. While \cite{de2023ltlf} proves that memoryless strategies suffice for BE with $\ltlf$ objectives, these approaches have two limitations in our context. First, BE strategies are primarily studied for \textit{qualitative} games, whereas we address \textit{quantitative} games. Second, BE strategies coincide with cooperative strategies in the pending region, leading to \textit{excessive optimism}. As illustrated in \cite{de2023ltlf}, a BE strategy implicitly assumes full cooperation from the \Env player in the pending region, which leads to passive behavior. 
Our notion of \textit{admissibly-rational} strategies mitigates this by explicitly ruling out such overly cooperative assumptions.

In games played on graphs, \cite{berwanger2007admissibility} first studied admissibility. However, this was for \emph{infinite-duration} \emph{non-zero sum} game setting with Boolean outcomes: Win or Lose. 
Works \cite{brenguier2014complexity, brenguier2015assume} extend this to $\omega$-regular objectives, establish the complexity of the problem and provide a synthesis algorithm. Recently, work \cite{brenguier2016admissibility} extends the notion of admissibility to non-zero sum \emph{quantitative} games where the payoff function is defined over \emph{infinite traces}. In zero-sum settings, Faella \cite{faella2009admissible} first studied admissibility for 2-player games with qualitative objectives. In contrast, we consider 2-player turn-based quantitative games in a zero-sum setting. Importantly, we neither know the \Env player's objective nor assume that they play admissibly. Finally, the task for \Sys player is specified in $\ltlf$ and hence must be accomplished in finite time.

The closest to our work is \cite{muvvala2025admissible}, which studies admissible strategies for quantitative games with reachability objectives that must be achieved in finite time. We build on the technical foundations of such strategies; however, the contributions of this work are distinct and address the fundamental limitations of admissible strategies. These strategies, as analyzed in \cite{muvvala2025admissible}, are unsuitable and impractical for robotics applications: they \nedit{may} require infinite memory and give rise to flawed behaviors. In the pending region, they are overly optimistic, implicitly assuming full cooperation from \Env player. In the winning region, they exhibit ``risky" behavior, deliberately transitioning from the winning region back to the pending region to achieve a better (lower) payoff, relying on \Env's cooperation. This paper introduces the novel concept of \textit{admissibly-rational} strategies, tailored to the specific requirements of the interactive robotics domain. Our formulation of admissibly-rational strategies simultaneously avoids the excessive optimism and risky behavior of admissible strategies, while also admitting memoryless strategy synthesis, thereby making them both behaviorally and computationally attractive.

\section{Problem Formulation}
\label{sec: prel}

The aim of this work is to enable a robot to do its \emph{best} to achieve a complex task in the face of human interventions using formal reasoning and game theory. In this section, we formulate this problem by first introducing quantitative games as abstractions of such interactions, 
and a temporal logic specification language that allows expressing tasks formally.

\subsection{Game Abstraction}
\label{sec: game abstraction}

\begin{definition}[2-player Quantitative Game]
    \label{def: game_abstraction}
 A two-player turn-based quantitative game is a tuple  $\G = (V, v_0, A, \Delta, C, \Pi, L)$, where
 \begin{itemize}

     \item $V=V_s \cup V_e$ is a finite set of states partitioned into \Sys states $V_s$ and \Env states $V_e$,
     
     \item $v_0 \in V$ is the initial state, 
     
     \item $A= A_s \cup A_e$ is the finite set of actions, where $a_s \in A_s$ and $a_e \in A_e$ are \Sys and \Env player actions, respectively,
     
     \item $\Delta: V \times A \to V$ is the transition function
     such that, for every $(v_i, a_i)  \in V_i \times A_i$, $\Delta(v_i, a_i) \in V_j$, where $i, j \in \{s, e\}$ and $i \neq j$,
     
     \item $C: V \times A \to \mathbb{N}^{0}$ is the cost function such that $C(v_s, a_s) > 0$ and $C(v_e, a_e) = 0$,     
     
     \item  $\Pi = \{\pi_0, \ldots, \pi_n\}$ is the finite set of task-related propositions that are true or false, and
     \item $L: V \to 2^{\Pi}$ is the labeling function that maps each state $v \in V$ to a set of atomic propositions $L(v) \subseteq \Pi$ that are true in $v$.  
 \end{itemize}
\end{definition}

\begin{figure}[t!]
    \centering
    \includegraphics[width=0.9\linewidth]
    {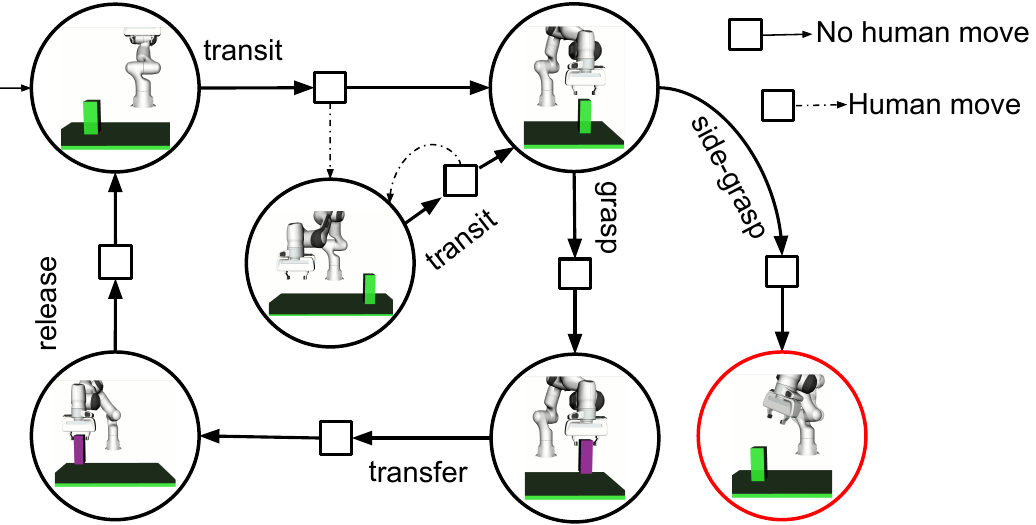}
    \caption{Manipulation Game Domain for single object and two locations from \cite{muvvala2022regret}. Circle and Square states belong to the \Sys and \Env player, respectively. }
    \label{fig: manip_abs}
\end{figure}

Every state in $V_s \cup V_e$ captures the current configuration of the robot and other agents (e.g., objects) in the workspace.
For example, Fig. \ref{fig: manip_abs} shows a simple manipulation game abstraction. Every state in the game consists of the end-effector's and object's configuration (location) in the workspace. For instance, the initial state is defined as $v_0 := (\Sys, O_{o1,l1},O_{\text{EndEff},\text{else}})$, where \Sys is an identifier to determine which player that state belongs to and $O_{i,j}$ represents object $i$ is at location $j$.
The edges correspond to physically viable actions from every player's states.

In Fig.~\ref{fig: manip_abs}, robot actions are {\small $A_s = \{\texttt{transit, transfer, grasp, release, side-grasp}\}$} and $A_e$ consists of feasible moves of the objects to the locations as well as ``no move.''
We note that such discrete abstractions are common in literature
\cite{pola2008approximately, kress2018synthesis, belta2007symbolic}
and can be constructed automatically for dynamical systems and robotic manipulators 
\cite{kloetzer2008fully, he2018automated, wells2021probmanip, muvvala2023stochastic}.

We assume game $\G$ is non-blocking, i.e., there exists at least one action at every state. We note that this is a non-restrictive, standard assumption in the literature (see \cite[Convention 1.1]{fijalkow2023games}).

Game $\G$, starting from the initial state $v_0$, is played in turns. 
\nedit{Given a \Sys objective $\varphi$ (see Section~\ref{ssec: ltlf}), the game continues until $\varphi$ is achieved; otherwise, it continues forever. Termination is formally modeled by augmenting $\G$ with terminal state $\vterm$ and action $\aterm$.  Let $\G_{\varphi}$ denote this augmented game.  Then, when objective $\varphi$ is satisfied at a state, action $\aterm$ is triggered, which enables a transition to $\vterm$ with zero cost. State $\vterm$ has no outgoing transitions, so reaching it terminates the game.
If objective $\varphi$ is never achieved, the game continues forever and the \Sys player keeps accumulating (positive) cost.}

\edit{We define a \emph{play} from $v_0$ to be a sequence of states $P^{v_0} := v_0 v_1 v_2 \ldots$ that is possible, i.e., for every $v_i \neq \vterm$, $\exists a_i$ s.t. $v_{i+1} = \Delta(v_i,a_i)$. A play is infinite  $P^{v_0} = v_0 v_1 \ldots \in V^{\omega}$ if, for all $i \in \mathbb{N}$,  $v_i \neq \vterm$, and  finite $P^{v_0} = v_0 v_1 \ldots v_n \in V^*$ if $v_n = \vterm$ and, for all $i < n$, $v_i \neq \vterm$. We denote by $v_i \in P^{v_0}$ if $v_i$ is visited by $P^{v_0}$. Also, we generalize the notation by using $P^v$ to indicate that play starts from $v\in V$.}

For $P^{v_0} = v_0 v_1 v_2 \ldots$, we define \emph{trace} $\rho := L(v_0) L(v_1) L(v_2) \ldots$ to be the sequence of the labels of the states in $P^{v_0}$.
Intuitively, a trace captures the evolution of the game (robot's progress) with respect to a task. As game $\G$ is played between two strategic agents, the choice of action at each state is given by their respective strategies. 

\begin{definition}[Strategy]
    \label{def: str}
    A \Sys player strategy $\sigma: V^* V_s \to A_s$ is a function that maps a play that ends in $V_s$ to an action in $A_s$. Similarly, an \Env player strategy is $\tau: V^* V_e \to A_e$. The set of all \Sys and \Env player strategies are denoted by $\Sigma$ and $\Tau$, respectively.
\end{definition}

Strategies that depend only on the last state of plays are called \textit{memoryless}, i.e., for every 
$P^v \in V^*V_s$, 
$\sigma(P^v) = \sigma(\mathrm{last}(P^v)$, 
where $\mathrm{last}(P^v) \in V_s$ is the last element of $P^v$. 
\nedit{Strategies that depend on not only the last state but also a finite number of states before that are called \textit{finite-memory}.}\footnote{
\nedit{A finite-memory strategy can be implemented by a finite-state transducer $(M, m_0, up, dec)$ where $M$ is the finite set of memory states, $m_0$ is the initial memory state, $up: M \times V \to M$ is the memory update function and $dec: M \times V \to A$ is the decision function \cite{brihaye2017pseudopolynomial}.
If $|M| = 1$, the strategy is memoryless. Strategies that cannot be implemented with any finite $M$ are called \emph{infinite-memory}.}
}
We define memoryless and finite-memory \Env player strategy similarly.
\nedit{These definitions extend to strategies on $\G_{\varphi}$ in a straightforward manner.
Note that, in $\G_{\varphi}$, strategies must take $\aterm$ as soon as \Sys objective $\varphi$ is satisfied.}

Given $\sigma$ and $\tau$, a play $P^{v_0}(\sigma, \tau) = v_0v_1\ldots$ is induced such that, for every $i\geq 0$, $v_{i+1} = \Delta(v_i, a_i)$, where $a_i = \sigma(v_0 v_1 \ldots v_i)$ if $v_i \in V_s$,  otherwise $a_{i} = \tau(v_0 v_1 \ldots v_i)$.
We say $\sigma$ is \emph{compatible} with a play $\play^{'v}$ if $\exists \tau \in \Tau$ such that $\play^{'v} = \play^{v}(\sigma, \tau).$

\begin{definition}[Total-Payoff \cite{brihaye2017pseudopolynomial}]
    Given strategies $\sigma$, $\tau$ and state $v \in V$, the \emph{payoff} of play $P^{v}(\sigma, \tau)$ 
    \nedit{
    with length $n = |P^{v}(\sigma, \tau)|$} is 
    \begin{equation}
    \nedit{\Val(P^{v}(\sigma, \tau)) :=
          \begin{cases}
              \sum^{n-1}_{i=0} C(v_i, a_i) &
              \text{if } n< \infty \\ 
              \infty & \text{otherwise,}
          \end{cases}
          \label{eq: val_def}
          }
    \end{equation}
    where 
    $a_i = \sigma(v_0 v_1 \ldots v_i)$ if $v_i \in V_s$, else $a_i = \tau(v_0 v_1 \ldots v_i)$.
\end{definition}

Note that payoff is finite for finite plays, \nedit{i.e., plays that achieve objective $\varphi$}, 
otherwise it is infinite since $C(v_s,a_s) > 0$. $\Val$ captures only the cost (energy) spent by the robot, as the cost of \Env actions is always zero. 

Intuitively, given a system objective, two extreme strategy choices for the \Env player are to play cooperatively or adversarially. Based on this, we define two notions of values derived from the payoff associated with these best- and worst-case scenarios.
Under a \Sys strategy $\sigma$, we define the \textit{cooperative} and \textit{adversarial values} for state $v$ respectively as
\begin{subequations}
    \label{eq: acval defs}
\begin{align}
    \cVal^{v}(\sigma) & := \inf_{\tau \in \Tau} \Val(P^{v}(\sigma, \tau)), \label{eq: cval def} \\
    \aVal^{v}(\sigma) & := \sup_{\tau \in \Tau} \Val(P^{v}(\sigma, \tau)).
    \label{eq: aval def}
\end{align}
\end{subequations}
The \textit{optimal cooperative} and \textit{adversarial values} for state $v$ are
\begin{align}
    \label{eq: opt acval def}
    \cVal^{v} := \inf_{\sigma \in \Sigma}
    \cVal^{v}(\sigma) \quad \text{and} \quad 
    \aVal^{v} := \inf_{\sigma \in \Sigma}
    \aVal^{v}(\sigma).
\end{align}
We say that \Sys player is playing optimistically if it chooses a $\sigma$ to achieve $\cVal^{v_0}$ (assumes \Env cooperates), and 
conservatively if it wants to ensure at least $\aVal^{v_0}$ (assumes \Env is adversarial). 
We say that a \Sys player is \textit{cooperation-seeking} if it chooses a $\sigma$ to ensure that the payoff is better than (or as good as) the optimal adversarial value if \Env player cooperates, i.e., $\cVal^v(\sigma) \leq \aVal^v.$

\subsection{Robotic Tasks in $\ltlf$}
\label{ssec: ltlf}

For tasks achievable in finite time, we use \textit{Linear Temporal Logic over finite traces} ($\ltlf$)~\cite{vardi2013ltlf}. An $\ltlf$ formula $\phi$ is defined over atomic propositions in $\Pi$, as defined below.

\begin{definition}[$\ltlf$ Syntax \cite{vardi2013ltlf}]
    An $\ltlf$ formula $\varphi$ is defined over atomic propositions in $\Pi$ and recursively constructed as   
    \begin{equation*}
        \phi := \pi \;|\; \neg \phi \;|\; \phi  \vee \phi \;|\; \Next \phi \;|\; \phi \Until \phi 
    \end{equation*}
    where $\pi \in \Pi$. Here, $\neg$ and $\vee$ are the boolean \emph{negation} and \emph{disjunction} operators, and $\Next$ and $\Until$ are temporal \emph{next} and \emph{until} operators, respectively.
\end{definition}
Using this grammar, we can derive conjunction ($\wedge$) and implication ($\implies$) (see \cite{vardi2013ltlf}).
Additionally,
we can define temporal operators \emph{eventually} ($\Eventually$) and \emph{globally} ($\Globally$) as
$\Eventually \phi \equiv \trueVal \, \Until \phi$ and $\Globally \phi \equiv \neg \Eventually \neg \phi$. 

\begin{definition}[$\ltlf$ semantics \cite{vardi2013ltlf}]
    The semantics of $\ltlf$ is defined over finite traces $\rho \in (2^\Pi)^*$. Let $|\rho|$ be the length of the trace and $\rho[i]$ be the $i^{th}$ symbol along $\rho$ for all $i \leq |\rho|$. 
    Then, we inductively define when $\rho$ satisfies $\varphi$ at instance $i$ (for $0\leq i \leq |\rho|$), denoted by $\rho, i \models \phi$, as 
    \begin{itemize}
        \item $\rho,i\; \models\; \pi\;$ iff $\pi\; \in\; \rho[i]$ %
        \item $\rho,i\; \models\; \neg \phi$ iff $\rho,i \not \models\; \phi$,
        \item $\rho,i\; \models\; \phi_1\; \wedge\; \phi_2$ iff $\rho,i\; \models\; \phi_1$ and $\rho,i\; \models\; \phi_2$,
        \item $\rho,i\; \models\; \Next \phi$ iff $i < |\rho|$ and $\rho,\; i+1\; \models\; \phi$,
        \item $\rho,i\; \models\; \phi_1\; \Until\; \phi_2$ iff $\exists j$ s.t. $ i \leq j \leq |\rho|$ and $ \rho,j\; \models\; \phi_2$ 
        and $\forall k$, $i \leq k < j$ we have that $\rho, k\; \models\; \phi_1$.
    \end{itemize}
    \label{def: ltl_semantics}
\end{definition}

\noindent
We say a $\play^{v_0}(\sigma, \tau)$ satisfies $\phi$, denoted by $\play^{v_0}(\sigma, \tau) \models \phi$, if its induced trace has a prefix that satisfies $\phi$.

\begin{example}
    Consider the example in Fig. \ref{fig: manip_amd_ex}.
    Robot's task is to ``build an arch with any two blocks as support and blue block on top.'' 
    Let atomic propositions $\pi_{ij}$ correspond to block $i \in \{r,y,b\}$, where $r$, $y$, and $b$ stand for red, yellow and, blue; being at location $j \in \{s,t\}$, where $s$ is a support and $t$ is the top location.
    Then, this task translates to the $\ltlf$ formula:
    \label{ex: ltlf_ex}
    \begin{align*}
        \phi = \Eventually ( \pi_{rs} \wedge \pi_{ys} \land \pi_{bt}) \land
        \Globally ( \neg (\pi_{rs} \wedge \pi_{ys}) \implies \neg \pi_{bt}).
    \end{align*}
\end{example}

Given task $\phi$, the robot should choose a strategy that results in a $\phi$-satisfying play. 
This is typically achieved through reactive synthesis: the process of synthesizing a \emph{winning} (enforcing) strategy $\sigma$, which guarantees that $P^{v_0}(\sigma, \tau) \models \phi$ under every $\tau \in \Tau$. However, such a strategy often does not exist, even in relatively simple cases. Thus, we explore what strategies are apt when winning strategies do not exist.

\subsection{Beyond Winning Strategies: Admissible Strategies}

\begin{figure}[t]
        \centering
        \scalebox{0.9}{
        \begin{tikzpicture}[->, auto ,node distance=1.8cm, on grid, line width=0.4mm,
                            initial/.style ={initial by arrow, initial left}, initial text=$ $]
            \tikzstyle{round}=[thick,draw=black,circle]
            \node[state,initial, inner sep=1pt,minimum size=0pt, label={\footnotesize $v_0$}] (v0) {\includegraphics[width=11mm]{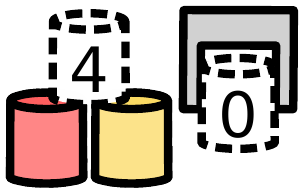}};
            \node[state, rectangle, inner sep=1pt, minimum size=15pt, right= of v0] (v1)  {\footnotesize $v_1$};
            \node[state, rectangle, inner sep=1pt, minimum size=15pt, below= of v0] (v2)  {\footnotesize $v_2$};
            \node[state, rectangle, node distance=1.3cm, inner sep=1pt, minimum size=15pt, above= of v1] (v3)  {\footnotesize $v_3$};
            \node[state, inner sep=1pt, minimum size=10pt, right= of v1, label={\footnotesize $v_4$}] (v4)  {\includegraphics[width=11mm]{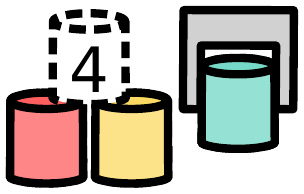}};
            \node[state, rectangle, inner sep=1pt, minimum size=15pt, right = of v4] (v5)  {\footnotesize $v_5$};
            \node[state, rectangle, inner sep=1pt, minimum size=15pt, below = of v4] (v6) {\footnotesize $v_6$};
            \node[state, accepting, inner sep=1pt,minimum size=10pt, right= of v5, label={\footnotesize $v_7$}] (v7) {\includegraphics[width=11mm]{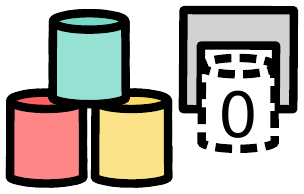}};
            \node[state, diamond, node distance=1.3cm, inner sep=1pt, minimum size=15pt, above= of v5] (vterm)  {\footnotesize $\vterm$};
            \node[minimum size=34pt] (cloud) at (1.8, -1.8) {};
            \node[minimum size=30pt] (cloud2) at (2.1, -1.8) {};
            \node[minimum size=25pt] (cloud3) at (1.8, -1.8) {};
            \AsymCloud{(2.0, -1.8))}{Losing}{0.5};
            \path[->]
            (v0) edge[ultra thick] node {\small 1} (v1)
            (v1) edge (v4)
            (v0) edge[out=295, in=45] node {\small 1} (v2)
            (v2) edge[out=135, in=245] (v0)
            (v0) edge[dash pattern={on 7pt off 2pt on 1pt off 3pt}] node {\small 100} (v3)
            (v3) edge (v4)
            (v3) edge[bend left=35] (cloud)
            (v0) edge[dotted] node {\small 1} (cloud3)
            (v1) edge (cloud)
            (v4) edge[ultra thick, out=25, in=135] node {\small 100} (v5)
            (v5) edge[out=225, in=335] (v4)
            (v5) edge (v7)
            (v4) edge[ultra thick, dashed] node {\small 1} (v6)
            (v6) edge (cloud2)
            (v6) edge[bend right] (v7)
            (v7) edge node[above right, pos=0.5, yshift=3pt] {\small $a_{\text{term}}$} (vterm);

            \begin{scope}[shift={(6,-3.75)}] %
                \draw[dotted] (1,2.5) -- (1.75,2.5) node[right] {$\sigma_1$};
                \draw[dash pattern={on 7pt off 2pt on 1pt off 3pt}] (1,2.0) -- (1.75,2.0) node[right] {$\sigma_2$};
                \draw[ultra thick] (1,1.5) -- (1.75,1.5) node[right] {$\sigma_3$};
                \draw[ultra thick, dashed] (-0.75,1.5) -- (0,1.5) node[right] {$\sigma_4$};
            \end{scope}
        \end{tikzpicture}
        }
        \caption{
        Manipulation example: $v_0$ to $v_7$, including $\vterm$ are game states. Robot's task is to build an arch ($\varphi$ in Example~\ref{ex: ltlf_ex}), which is completed when $v_7$ is reached. Losing represents a bottom strongly connected component (subgame) that, once entered, cannot be exited.
        Let action $a_{ij}$ enable the transition from $v_i$ to $v_j$ for all $i, j \in \{0, \ldots, 7\}$, and $a_{iL}$ enable a transition from $v_i$ to a state in Losing. The integers over the edges are the corresponding action costs.}
        \label{fig: manip_amd_ex}
\end{figure}

Note that, in the example in Figs.~\ref{fig: manip_mot}-~\ref{fig: manip_amd_ex}, no winning strategy exists. However, it is still desirable for the robot to \emph{try} its best to perform the task. To determine an appropriate strategy, we use the notion of \emph{dominance}, which induces a ranking of strategies according to their total payoff.

\begin{definition}[Dominance\cite{Leyton-Brown2008, brandenburger2008admissibility, brenguier2016admissibility}]
\label{def: dominance}
 Given a state $v \in V$, we say strategy $\sigma$ \emph{weakly dominates} $\sigma'$, denoted $\sigma \succ \sigma'$, if
\begin{enumerate}
    \item $\sigma$ always does as well as $\sigma'$, i.e., 
    \begin{equation*}
        \!\!\! 
        \forall \tau \in \Tau, \quad \Val(P^{v}(\sigma, \tau)) \leq \Val(P^{v}(\sigma', \tau)),
    \end{equation*} 
    and
    \item $\sigma_1$ sometimes does strictly better than $\sigma_2$, i.e., 
    \begin{equation*}
         \exists \tau \in \Tau \text{ s.t. } \Val(P^{v}(\sigma, \tau)) < \Val(P^{v}(\sigma', \tau)).
    \end{equation*}
\end{enumerate}
\end{definition}

When $\sigma$ dominates $\sigma'$ ($\sigma \succ \sigma'$), it means that irrespective of what the \Env player chooses, the payoff associated with $\sigma$ is never worse (larger) than $\sigma'$.
Intuitively, playing a dominated strategy is sub-optimal as \Sys player can do better. We say an agent is \textit{strategic} if it always plays a non-dominated strategy.

\begin{definition}[Admissible Strategy \cite{brandenburger2008admissibility, brenguier2016admissibility}]
\label{def: adm_str}
     A \Sys strategy $\sigma_{\adm} \in \Sigma$ is called \emph{admissible} ($\adm$) if it is not \emph{weakly dominated} by any other \Sys  strategy, i.e.,
     $\sigma_{\adm} \nprec \sigma$
     for all $\sigma \in \Sigma.$
     The set of admissible strategies is denoted by $\Sigma_{\adm} \subseteq \Sigma$.
\end{definition}

Admissible strategies are attractive also because they always exist~\cite{muvvala2025admissible, brenguier2015assume}, unlike winning strategies. Prior approaches that explore admissibility in game theory assume that both players have their respective objectives and always play admissibly
\cite{brandenburger2008admissibility, brenguier2016admissibility}.
We relax this strong assumption (i.e., knowledge of \Env player's objective) while still viewing \Env as a strategic agent. \Env can behave adversarially, cooperatively, or somewhere in between. In our setting, we desire the robot to play admissibly and strategically choose actions towards accomplishing its task while still allowing room for cooperation whenever possible. 

\begin{example}[Admissibly Rational]  
    Again, consider the robot in Fig.~\ref{fig: manip_amd_ex} tasked with $\varphi$ in Example \ref{ex: ltlf_ex}.
    Consider strategies $\sigma_1(\ldots v_0) = a_{0L}$ (always choose $a_{0L}$ at $v_0$), $\sigma_2(\ldots v_0) = a_{03}$ (always choose $a_{03}$ at $v_0$), and $\sigma_3(\ldots v_0) = \sigma_4(\ldots v_0) = a_{01}$. At state $v_4$, $\sigma_1$, $\sigma_2$, and $\sigma_3$ choose $a_{45}$ but $\sigma_4$ chooses $a_{46}$. 
    
    Under $\sigma_1$, the robot is \emph{not} doing its best as $\Val(\play^{v_0}(\sigma_1, \tau)) = \infty$ for all $\tau \in \Tau$. 
    This is captured in the notion of admissibility:
    for each $\sigma_i$, $i\in \{2,3,4\}$, there is at least one $\tau$ such that $\Val(P^{v_0}(\sigma_i,\tau)) < \infty$; hence, $\sigma_1$ is dominated by all the others and consequently not admissible. 
    
    All three $\sigma_2$, $\sigma_3$, and $\sigma_4$ are admissible as none is dominated by the others.  
    However, $\sigma_2$ is not the best choice because, if \Env cooperates in $v_1$, $v_3$, and $v_5$, the resulting $\Val(\play^{v_0}(\sigma_2, \tau)) = 200$ is worse than $\Val(\play^{v_0}(\sigma_3, \tau)) = 101$ and $\Val(\play^{v_0}(\sigma_4,\tau)) = 2$.
    Moreover, $\sigma_3$ is a safer choice than $\sigma_4$ because if $\Env$ decides to be adversarial even once in $v_5$ and $v_6$, task $\varphi$ immediately becomes infeasible (hopeless) under $\sigma_4$ but remains feasible under $\sigma_3$.
    
    Thus, a rational choice is to choose $\sigma_3$
    as it is admissible, ensures that $\varphi$ remains feasible whenever possible, and is open for cooperation.
    \label{ex: adm_ex}
\end{example}

As illustrated in the example above, admissible strategies, while desirable, can exhibit excessive optimism, e.g., $\sigma_4$. 
In this work, we focus on identifying a subset of admissible strategies that mitigates such optimism by incorporating the notion of rationality.
We call an admissible strategy \emph{rational} if (i) it ensures task completion when possible, while actively seeking cooperation. 
(ii) In cases where task completion cannot be guaranteed, an \emph{admissibly-rational strategy} should at least prevent
infeasibility of the
task while ensuring the existence of a satisfying play. (iii) If even this is not possible, the robot should adopt a \emph{hopeful} approach, which assumes that the \Env player does not consistently take the worst actions, which are called \emph{hopeless} strategies and denoted by $\Tau_{\hopeless}$. 
\begin{example}
    Consider the scenario in Fig. \ref{fig: manip_mot} and suppose the human intentionally drops an object underneath the table, where neither the robot nor the human can reach. This human action renders the task of building an arch \emph{infeasible} even if human and robot collaborate. \emph{Hopeless strategies} precisely capture this human behavior. The robot can be hopeful that the human will not behave hopelessly. 
\end{example}

We note, the choice that \Sys plays hopefully (assuming that \Env does not play a hopeless strategy) is purely a design choice and non-restrictive, as \Env player remains free to adopt any strategy during execution.
Thus, playing hopefully means the robot assumes the \Env player is not behaving hopelessly, and in response, the robot selects admissible strategies that are optimal under the worst-case scenario. We formalize admissibly-rational strategies below.

\begin{definition}[Admissibly-Rational Strategy]
\label{def: adm_rat}
We say a \Sys strategy $\sigma_{\admrat} \in \Sigma$ is \emph{admissibly rational} ($\admrat$) if $\sigma_{\admrat} \in \Sigma_{\adm}$ is admissible and adheres to the following prioritized objectives: 
    \begin{itemize}
        \item[\textbf{O1:}] 
        $\sigma_{\admrat}$ guarantees completion (satisfaction) of $\phi$ while seeking cooperation,
        i.e., for all $\tau \in \Tau$,
        $P^{v}(\sigma_{\admrat},\tau) \models~\varphi$ and $\cVal^v(\sigma_{\admrat}) \leq \aVal^{v}$,
        \item[\textbf{O2:}] if \textbf{O1} is not possible, $\sigma_{\admrat}$ at least ensures that $\varphi$ is not rendered infeasible by maintaining the existence of at least one play that satisfies $\varphi$,
        i.e., for all $\tau \in \Tau$, $P^{v_0}(\sigma_{\admrat}, \tau)$
        remains in $\{ v \in V \mid P^v(\sigma_{\admrat}, \tau') \models \varphi \text{ for some } \tau' \in \Tau\}$,
        \item[\textbf{O3:}] if neither \textbf{O1} nor \textbf{O2} is possible, $\sigma_{\admrat}$ optimizes for the worst-case payoff under the assumption that the \Env player is not acting hopelessly, i.e., $\sigma_{\admrat} = \arginf_{\sigma \in \Sigma_{\adm}} \sup_{\tau \in \Tau \setminus \Tau_{\hopeless}} \Val(P^{v_0}(\sigma,\tau))$ subject to $P^{v_0}(\sigma,\tau') \models \varphi$ for some $\tau' \in \Tau \setminus \Tau_{\hopeless}$.
    \end{itemize}
\end{definition}

In Example \ref{ex: adm_ex}, $\sigma_3$ is an admissibly-rational strategy. 
It enforces \textbf{O3} at $v_0$, where \textbf{O1} and \textbf{O2} cannot be satisfied, i.e., plays hopefully and minimizes worst-case payoff.  Moreover, at $v_4$, where $\textbf{O1}$ is not possible, it follows \textbf{O2}, i.e., ensures $\varphi$ remains feasible.  Finally, note that, $\sigma_3$ does not satisfy \textbf{O1} at all, yet it is still admissibly-rational since \textbf{O1} is not possible anywhere in this example.

Our goal in this work is to synthesize admissibly-rational strategies.

\begin{problem}
    \label{prob: problem_1} 
    Given a robot model as the game $\G$ and an $\ltlf$ task formula $\phi$, synthesize an admissibly-rational strategy $\sigma_{\admrat}$ as defined in Def.~\ref{def: adm_rat}.
\end{problem}

In our approach to Problem~\ref{prob: problem_1}, we aim to provide a formal characterization and analysis of admissibly-rational strategies,
including their existence and memory requirements, to guide the design of synthesis algorithms with \emph{minimal computational complexity}.
To this end, 
after introducing the necessary background on quantitative reachability games in Sec.~\ref{sec: dfa_games},
we define two new subsets of  $\Sigma_{\adm}$ in Sec.~\ref{sec: ra_adm} that capture the desired properties of admissibly-rational strategies and establish their algorithmic properties. 
Based on this foundation, in Sec.~\ref{sec: adm_rat_synth}, we present synthesis algorithms to solve Problem~\ref{prob: problem_1} 
and prove their soundness, correctness, and runtime complexities.  
Finally, in Sec.~\ref{sec:experiments}, we validate the theoretical properties of the synthesized strategies and demonstrate that the emergent behaviors that they induce are human-like. For ease of readability, we provide a summary of notations in Table~\ref{tab: notations} in the Appendix. 
\section{Background:\\Quantitative DFA Games and Strategies}
\label{sec: dfa_games}

The standard (winning) strategy synthesis involves three steps: translation of the $\ltlf$ specification into a Deterministic Finite Automaton (DFA), composition of the abstraction with the automaton (DFA Game), and computation of a strategy. We first briefly discuss the construction of a DFA game and then focus on how to compute admissibly rational strategies on this game.

\subsection{Overview of DFA Games}

For every $\ltlf$ formula $\phi$, a DFA $\A_\phi$ can be constructed that accepts precisely the traces that satisfy $\phi$ \cite{de2015synthesis}.

\begin{definition}[DFA\cite{de2015synthesis}]
    DFA $\mathcal{A}_\phi$ is a tuple $\mathcal{A}_\phi~=~(q_0, Q, \Gamma, \delta_{\phi}, Q_f)$, where
    \begin{itemize}
        \item $Q$ is a finite set of states,
        \item $q_0 \in Q$ is the initial state,
        \item $\Gamma =2^\Pi$ is a set of symbols,
        \item $\delta_{\phi}: Q \times \Gamma \to Q$ is the deterministic transition function, 
        \item $Q_f \subseteq Q$ is a set of accepting states. 
    \end{itemize}
\end{definition}
 
As defined earlier, trace $\rho \in \Gamma^*$ is a \emph{finite} sequence of symbols in $\Gamma$.
Trace $\rho = \rho_1 \rho_2 \ldots \rho_n$ induces a run $q_0 q_1 \ldots q_{n}$, where $q_{i+1} = \delta_{\phi}(q_{i}, \rho_{i+1})$ for every $0 \leq i < n$. 
Trace $\rho$ is accepted if the last state of its induced
run is in $Q_f$.  DFA $\mathcal{A}_\phi$ captures all possible traces that satisfy $\phi$, called the \emph{language} of $\phi$ or $\lang(\mathcal{A}_\phi)$ \cite{vardi2013ltlf}. Composing $\A_{\phi}$ with $\G$ results in a DFA Game that models all possible ways a \Sys can interact with the \Env while simultaneously capturing the status of the task completion.

\subsubsection*{DFA Game} A \emph{DFA Game} is defined as $\PA = \G \otimes \A_{\phi}$ where $\otimes$ is the composition operator. 

\begin{definition}[DFA Game]
    A \emph{DFA Game} is a tuple $\PA = (S= V \times Q \cup \{\sterm\}, s_0, A=A_s \cup A_e \cup \{\aterm\}, \delta_{\PA}, \bm{C}, S_f)$, where:
    \begin{itemize}
        \item $S = S_s \cup S_e \cup \{\sterm\}$ is the set of states with \Sys states $S_s = V_s \times Q$, \Env states $S_e = V_e \times Q$, and terminal state $\sterm$,
        \item $s_0=(v_0,\delta_\phi(q_0,L(v_0)))$ is the initial state,
        \item $A_s, A_e, \aterm$ are as defined in 
        Section \ref{sec: prel}.A,
        \item $S_f = V \times Q_f$ is the set of accepting states,
        \item 
        $\delta_{\PA}: S \times A \to S$ is the transition function s.t., 
        $\delta_{\PA}(s \in~S_f, \aterm) = \sterm$, and, for all $s \notin S_f \cup \{\sterm\}$, $\delta_{\PA}(s = (v,q), a) = (v',q')$ if $v'= \Delta(v, a)$ and $q'=\delta_{\phi}(q, L(v'))$,
        \item $\bm{C}: S  \times A \to \mathbb{N}^0$ 
        is the cost function defined based on $C$ in $\G$ as 
        $\bm{C}((v,q), a) = C(v, a)$ if $a\neq \aterm$, and 0 otherwise. 
    \end{itemize}
\end{definition}

The notions of strategy, play, and payoff extend from $\G$ to $\PA$ in a straightforward manner. \nedit{To distinguish notations, we use bold symbols 
for \Sys and $\Env$ strategies on $\PA$, i.e., $\psigma \in \pSigma$
and 
$\ptau \in \pTau$, respectively.
Similarly, the superscript $s$ in $\play^{s}$ (play) and $\Val(\play^s)$ indicates a play and its payoff on $\PA$.}
\nedit{Finally, we denote by $\pSigma_{\adm}$ the set of admissible strategies on $\PA$.}
Hereafter, our discussion focuses on the DFA game $\PA$, unless stated otherwise.

Since a feasible play on $\PA$ is constructed from $\delta_\PA$, its projection onto DFA $\mathcal{A}_\phi$ is a valid run of $\A_{\phi}$, and its projection onto $\G$ is a feasible play. 
\edit{
Hence, there is a one-to-one correspondence between the plays in $\PA$ and $\G$, preserving accepting and quantitative properties of the paths \cite{baier2008principles}.
Consequently, the problem of computing a winning strategy for task $\varphi$ on $\G$ reduces to finding a $\Sys$ strategy on $\PA$ that guarantees every play reaches an accepting state in $S_f$ under every $\Env$ strategy.
Note that all accepting plays, by construction, are finite since the only available action at $S_f$ states is $\aterm$, forcing termination in $\sterm$.}

\subsection{Cooperative and Adversarial Games} 
\label{ssec: cval_aval}

As $\ltlf$ specifications can be satisfied in finite time, all plays induced by a winning strategy $\psigma$ are finite, and hence their corresponding payoff is finite, i.e., $\Val(P^{s_0}(\psigma, \ptau))~<~\infty \;\forall~\ptau~\in~\pTau$.
We define an optimal winning strategy as a winning strategy that achieves the best worst-case outcome.

\begin{definition}[Optimal Winning Strategy]
    A \Sys player strategy $\psigma^* \in \pSigma$ at state $s \in S$ is optimal winning if it is (i) winning, i.e., $\Val(P^{s}(\psigma^*, \ptau)) < \infty$ for all $\ptau \in \pTau$, and (ii) has the lowest worst-case payoff value, i.e., 
    \begin{equation*}
        \psigma^* = \arginf_{\psigma \in \pSigma} \sup_{\ptau \in \pTau} \Val(P^{s}(\psigma, \ptau)).
    \end{equation*}
    The value secured by $\psigma^*$, i.e., $\sup_{\ptau\in \pTau} \Val(P^{s}(\psigma^*, \ptau))$, is called the \emph{worst-case optimal} $(\wco)$ value.
\end{definition}

In a cooperative game, the reachability objective of the \Sys player and \Env player are the same, i.e., both players want to reach a goal state as quickly as possible. 
\begin{definition}[Optimal Cooperative Strategy]
    An \emph{optimal cooperative strategy} $\psigma^*$ from state $s \in S$ is an optimal strategy when both players are playing cooperatively, i.e., 
    \begin{equation*}
        \psigma^* = \arginf_{\psigma \in \pSigma} \inf_{\ptau \in \pTau} \Val(P^{s}(\psigma, \ptau)). 
    \end{equation*}
The value secured by $\psigma^{*}$, i.e., $\inf_{\ptau \in \pTau} \Val(P^{s}(\psigma^*, \ptau))$ is called the cooperative optimal $(\coop)$ value.
\end{definition}

Similar to Section \ref{sec: prel}.B, we denote by $\cVal^{s}$ and $\aVal^{s}$ the optimal cooperative and adversarial values for state $s$, respectively. Further, the definitions for cooperative and adversarial values can be naturally extended to strategies over $\PA$.
The algorithms for computing the optimal winning and cooperative strategy already exist and run in polynomial time \cite{brihaye2017pseudopolynomial, khachiyan2008short}. 

\section{Admissibly-Rational Strategies}
\label{sec: ra_adm} 

In this section, we analyze the properties of admissibly-rational strategies in DFA Game $\PA$. 
We first \nedit{show how $\PA$ preserves admissibly-rational strategies for game $\G$ with respect to task $\phi$. Next, we}
discuss how optimal state values $\aVal^{s}$ and $\cVal^{s}$ partition the states in $\PA$ into three distinct regions. Then, for each region, we identify admissibly-rational strategies per Def.~\ref{def: adm_rat}.

\nedit{
The following proposition establishes the correspondence between $\admrat$ strategies on $\G$ and $\PA$, allowing us to focus on $\PA$ to address Problem~\ref{prob: problem_1}.
}

\begin{proposition}
    \label{prop: g_p_equiv}
    \nedit{
    Given game $\G$, an LTLf formula $\varphi$, and the corresponding DFA game $\PA=\G \otimes\A_\varphi$, a \Sys strategy on $\G$ is admissibly rational with respect to $\varphi$ if and only if its corresponding strategy on $\PA$ is admissibly rational.
    }
\end{proposition}

\nedit{The proof is provided in the Appendix; it uses the construction of $\PA$ to show that $\PA$ preserves plays, strategies, and their associated payoffs.}

By computing optimal winning and cooperative strategies in $\PA$,
the obtained optimal state values $\cVal^{s}$ and $\aVal^{s}$ naturally partition $S$ into three subsets,  \textit{winning region} $S_{\win}$, \textit{losing region} $S_{\los}$, and \textit{pending region} $S_{\pen}$, where
\begin{subequations}
    \label{eq: S partition}
    \begin{align}
        S_{\win} &= \{s \in S : \aVal^s < \infty\}, \\
        S_{\los} \; &= \{s \in S : \aVal^s = \cVal^s = \infty\}, \\
        S_{\pen} &= \{s \in S : \aVal^s = \infty, \cVal^s < \infty\}.
    \end{align}
\end{subequations}
Note that these regions are disjoint sets such that their union is $S$, and their pairwise intersections are empty.
In Example~\ref{ex: adm_ex}, the game has a reachability objective; hence, can be viewed as a DFA game.  Consequently, the states denoted by $v$ are semantically equivalent to DFA game states denoted by $s$. With this abuse of notation, the state partitions are: 
$S_{\win} = \{v_7\}$, $S_{\los} = \text{Losing}$, and $S_{\pen}=\{v_0,\ldots, v_6\}$.

We observe that, objective \textbf{O1} in Def.~\ref{def: adm_rat} is satisfied if and only if a play starts from $S_{\win}$. 
Similarly, objectives \textbf{O2} and \textbf{O3} can only be accomplished in $S_{\pen}.$
\nedit{Furthermore,}
for plays starting in $S_{\los}$
\nedit{no $\admrat$ strategy exists}
as no play
can reach an accepting state in $S_f$. 
Thus, we focus on strategies that satisfy \textbf{O1} in $S_{\win}$, and those that satisfy \textbf{O2} and \textbf{O3} in $S_{\pen}$.
We begin by examining $S_{\win}$. 

\subsection{\textbf{O1}: ``Win While Seeking Cooperation''}

We know that a winning strategy has the desirable property of enforcing a visit to $S_f$ from all states in $S_{\win}$. However, not every winning strategy is admissible \cite[Lemma 3]{muvvala2025admissible}. 
\textbf{O1} requires both admissibility and winning in addition to seeking cooperation.
We say strategy $\psigma \in \pSigma$ is \textit{cooperation-seeking} if it favors cooperation whenever it can, i.e., $\cVal^{s}(\psigma) \leq \aVal^{s}$.
In this section, we show that a subset of winning strategies, called Worst-case Cooperative Optimal ($\wcoop$), is always admissibly rational from the states in $S_{\win}$. 

Informally, a strategy $\psigma$ is $\wcoop$ if it is worst-case optimal and has the lowest cooperative value.

\begin{definition}[$\wcoop$ \cite{muvvala2025admissible}]
    Strategy $\psigma$ is Worst-case Cooperative Optimal if, 
    \begin{subequations}
    for all \Sys states $s \in S_s \cap S_{\win}$,
        \begin{align}
            & \aVal^{s}(\psigma) = \aVal^{s}, \text{ and } \aVal^{s}(\psigma) < \infty , \text{ and }
            \label{eq: wcoop_1}
            \\
            & \cVal^{s}(\psigma) = \min \{\cVal^{s}(\psigma) \;|\;  \psigma~\in~\pSigma_{\wco} \},
            \label{eq: wcoop_2}
        \end{align}
    \end{subequations}
    where $\pSigma_{\wco}$ is set of all $\wco$ strategies. We denote by $\pSigma_{\wcoop}$ the set of $\wcoop$ strategies.
    \label{def: wcoop}
\end{definition}

Recall that a strategy $\psigma$ is admissible if it is not weakly dominated by another strategy $\psigma'$. Strategies in $\pSigma_{\wcoop}$ are worst-case optimal and cooperative-optimal, so any $\psigma' \notin \pSigma_{\wcoop}$ is either not worst-case optimal or not cooperative-optimal, and thus cannot dominate $\psigma \in \pSigma_{\wcoop}$. Therefore, every $\wcoop$ strategy is admissible (see \cite{muvvala2025admissible} for proof).

For robotic applications, $\wcoop$ strategies are particularly desirable, as they always ensure winning and carry a notion of optimality. In fact, they are admissibly-rational as shown by the following lemma.

\begin{lemma}
    \label{lem: wcoop_adm_rat}
    In $S_{\win}$, a strategy $\psigma_{\admrat} \in \pSigma$ is admissibly rational if $\psigma_{\admrat} \in \pSigma_{\wcoop}$.
\end{lemma}
\begin{proof}
Let $\pSigma_{\admrat}$ and $\pSigma_{\win}$ be the set of all admissibly-rational and winning strategies, respectively. 
From Def. \ref{def: wcoop}, we have that, in $S_{\win}$, $\pSigma_{\wcoop} \subseteq \pSigma_{\wco}$. As every worst-case optimal strategy is also winning, we get $\pSigma_{\wco} \subseteq \pSigma_{\win}$. Thus, we have  $\pSigma_{\wcoop} \subseteq \pSigma_{\win}$. From \cite[Lemma 3]{muvvala2025admissible}, we know that every $\wcoop$ strategy is admissible thus implying that $\pSigma_{\wcoop} \subseteq \pSigma_{\adm}$.
Hence, $\pSigma_{\wcoop} \subseteq \pSigma_{\win} \cap \pSigma_{\adm}$.
Furthermore, $\cVal^s(\psigma)$ is minimum for every $\psigma \in \pSigma_{\wcoop}$ by \eqref{eq: wcoop_2}; hence, $\sigma$ is cooperation seeking (i.e., $\cVal^s(\psigma) \leq \aVal^{s}$). Thus, $\psigma \in\pSigma_{\wcoop} \implies \psigma \in \pSigma_{\admrat}$.
\end{proof}

Hence, to solve Problem~\ref{prob: problem_1} in $S_{\win}$, it suffices to compute $\wcoop$ strategies. The following lemma shows that it is sufficient to focus on memoryless strategies for this computation.

\begin{lemma}[Theorem 2 \cite{muvvala2025admissible}]
    $\wcoop$ strategies always exist and at least one is memoryless.
    \label{lem: wcoop_memoryless}
\end{lemma}

Since memoryless strategies suffice for computing $\wcoop$ 
strategies in $S_{\win}$, we can synthesize witnessing strategies using fixed-point methods. We present this algorithm and prove its correctness in Section~\ref{sec: adm_rat_synth}. Next, we characterize admissibly-rational strategies in the pending region $S_{\pen}$.

\subsection{\textbf{O2}: ``Maintain Feasibility When Not Winning''}

For states in $S_{\pen}$, no winning strategy exists. However, there may exist a strategy satisfying \textbf{O2}: an admissible strategy that preserves the feasibility of reaching $S_f$ for all plays starting in $S_{\pen}$ until $S_{\win}$ is reached. To capture these strategies, we define \emph{safe-admissible} strategies, which maintain task feasibility against all \Env strategies. Although their existence is non-trivial, any such strategy is admissibly rational and enforces \textbf{O2}.

We begin by identifying the subset of strategies that are admissible in $S_{\pen}$. This involves characterizing admissible strategies through the pruning of actions associated with dominated strategies.

\begin{lemma}
    \label{lem: adm_pen_reg}
    Given $\PA$, every action $a_s \in  A_s$ at every \Sys state $s \in S_s \cap S_{\pen}$ belongs to an
    admissible strategy $\pSigma_{\adm}$ if $\delta_{\PA}(s, a_s) \in S_{\pen}$. 
\end{lemma}

The proof is in the Appendix.
It relies on two key observations. First, a \Sys strategy $\sigma$ is not admissible if the plays induced by $\psigma$, starting from $S_{\pen}$, never reach $S_f$ for all
\Env player strategies. This includes \Sys strategies for which the plays either always reach $S_{\los}$ or never reach $S_{\win}$.
Second, 
the proof constructs a strategy
to conclude that all \Sys strategies $\psigma$ for which there exists a play to $S_f$ belong to a finite-memory admissible strategy.

Lemma~\ref{lem: adm_pen_reg} establishes that if action $a \in A_s$ keeps the game in $S_{\pen}$, $a$ belongs to an admissible strategy. Hence, we focus on strategies that never reach $S_{\los}$.
We say a strategy $\psigma_{\safe}$ is \textit{safe}  if 
every play under $\psigma_{\safe}$ visits only states in $S_{\pen} \cup S_{\win}$.
The set of all safe strategies and corresponding states are denoted by $\pSigma_{\safe}$ and $S_{\safe}$, respectively.
For the DFA game in Example~\ref{ex: adm_ex}, $S_{\safe} = \{v_0, v_2, v_4, v_5, v_7\}$, with $\psigma_{\safe}$ committing to $a_{02}$ at $v_0$ and $a_{45}$ at $v_4$. However, from $v_0$, this strategy makes reaching $S_f$ infeasible against any \Env strategy, violating a key requirement of \textbf{O2}. Hence, not every safe strategy is admissibly rational.

To ensure feasibility of reaching $S_f$ while being safe, we define safe-admissible strategies.

\begin{definition}[$\safeadm$]
Let $S_{\safeadm} \subseteq S_{\safe}$.
A strategy $\psigma_{\safeadm}$ for the \Sys player is \emph{safe-admissible} $(\safeadm)$ if, for every $s \in S_{\safeadm}$, the following conditions hold:
\begin{enumerate}
    \item 
    For every \Env strategy $\ptau \in \pTau$, play $\play^{s}(\psigma_{\safeadm}, \ptau)$ visits only states in $S_{\safeadm}$.
    \item 
    There exists an \Env strategy $\ptau' \in \pTau$ such that $\play^{s}(\psigma_{\safeadm}, \ptau')$ reaches $S_f$.
\end{enumerate}
    We denote the set of all $\safeadm$ strategies by $\pSigma_{\safeadm}$.
    \label{def: safeadm}
\end{definition}

In Example $\ref{ex: adm_ex}$, $S_{\safeadm} = \{v_4, v_5, v_7\}$ and 
$\sigma_{\safe}$ is $\safeadm$ for plays starting from $v_4$. However, when a play starts from $v_0$, $\psigma_{\safe}$ is \emph{not} $\safeadm$. 

\begin{corollary}
    \label{cor: safe_adm_not_exists}
    Given DFA Game $\PA$, a safe-admissible strategy is \emph{not} guaranteed to exist for every \Sys state $s \in S_{\safe} \cap S_{\pen}$. 
\end{corollary}

If a $\safeadm$ strategy exists from a state in $S_{\safeadm}$, it is admissibly rational. Such strategies choose admissible actions, are safe, i.e., ensure the play remains within $S_{\win} \cup S_{\pen}$, and guarantee that there exists a play reaching $S_f$ for some \Env strategy, i.e., maintain feasibility while pursuing $S_{f}$ if \Env cooperates.

\begin{lemma}
    \label{lem: sadm_adm_rat_equiv}
    Given DFA Game $\PA$, a \Sys strategy $\psigma_{\admrat} \in \pSigma$ is admissibly rational from $s \in S_{s} \cap S_{\safeadm}$ iff $\psigma_{\admrat}~\in~\pSigma_{\safeadm}$.
\end{lemma}

The proof is in the Appendix. 
Hence, we can solve Problem~\ref{prob: problem_1} for the states in $S_{\pen} \cap S_{\safeadm}$ by computing $\safeadm$ strategies. The following lemma shows it suffices to consider memoryless strategies for this purpose.

\begin{lemma}
    \label{lemma: memoryless safe adm str}
    Memoryless strategies are sufficient for $\safeadm$ strategies.
\end{lemma}
\begin{proof}

    By the first condition of Def.~\ref{def: safeadm}, 
    every $\safeadm$ strategy is safe. Since memoryless strategies suffice for safety \cite[Theorem 1]{bloem2018graph}, a memoryless $\psigma_{\safeadm}$ can enforce this condition.

    For the second condition in Def.~\ref{def: safeadm}, consider the subgame where the \Sys player is restricted to $\pSigma_{\safeadm}$. By definition, there exists at least one $\ptau \in \pTau$ such that $\psigma \in \pSigma_{\safeadm}$ results in a play reaching $S_f$. As memoryless strategies also suffice for reachability objectives \cite[Theorem 1]{bloem2018graph}, a memoryless $\psigma_{\safeadm}$ can enforce this condition while remaining safe.
\end{proof}

Lemma~\ref{lemma: memoryless safe adm str} implies that fixed-point operations can be used to efficiently synthesize 
$\safeadm$ (equivalently, admissibly-rational) strategies for the states in $S_{\pen} \cap S_{\safeadm}$.  We introduce an algorithm that synthesizes 
maximal $S_{\safeadm}$ with its corresponding $\psigma_{\safeadm}$ strategy 
in Section~\ref{sec: adm_rat_synth}.

We remark that an important property of $\psigma_{\safeadm}$ is that no play under $\psigma_{\safeadm}$ exits $S_{\safeadm}$, and for every $s \in S_{\safeadm}$, the cooperative value 
$\cVal^{s}(\psigma_{\safeadm}) < \infty$. However, this is not the case for the remaining pending states in $S_{\pen} \setminus S_{\safeadm}$, e.g., for the game in Fig.~\ref{fig: manip_amd_ex}, 
$v_0 \in S_{\pen} \setminus S_{\safeadm}$, and under $a_{02}$, the cooperative value from $v_0$ is $\infty$ even though $v_0 \notin S_{\los}$.  
Next, we characterize admissibly-rational strategies for these pending states.

\subsection{\textbf{O3}: ``Be Hopeful If Given No Other Choice"}

In the remaining pending states in $S_{\hadm} = S_{\pen} \setminus S_{\safeadm}$, neither objective \textbf{O1} nor \textbf{O2} can be enforced. These are precisely the states where we can aim for \textbf{O3}. One reason that \textbf{O2} is unachievable in $S_{\hadm}$ is that the \Env player can force the play into $S_{\los}$ when the \Sys player tries to reach $S_f$ from such states  (e.g., $v_0$ in Fig.~\ref{fig: manip_amd_ex}). Given no better alternative, it is reasonable to hope that the \Env player does not act fully adversarially in these critical states. Accordingly, we define \Env strategies that force plays to $S_{\los}$ as hopeless.

\begin{definition}[Hopeless strategy]
    Let $S_{\hadm} = S_{\pen} \setminus S_{\safeadm}$. Given DFA Game $\PA$, a strategy $\ptau_{\hopeless} \in \pTau$ for \Env player is \emph{hopeless} if, 
    there exists $s \in S_{\hadm}$ such that $\play^{s}(\psigma, \ptau_{\hopeless})$ reaches $S_{\los}$ for all \Sys strategies $\psigma \in \pSigma_{\adm}$.
\end{definition}

An \Env strategy that is not hopeless is called hopeful ($\ptau_{\hopeful}$), with the set of all such strategies denoted $\pTau_{\hopeful}$.\footnote{Prior works on BE synthesis (e.g., \cite{aminof2023dominant}) also define hopeless strategies, but in a stricter sense: any \Env strategy enforcing $\neg \varphi$ is hopeless. Our definition is more relaxed, allowing hopeful strategies that may still enforce $\neg \varphi$.}
\nedit{On $\G$, we say $\tau$ is hopeless if its corresponding strategy on $\PA$ is hopeless.}
In Fig.~\ref{fig: manip_amd_ex}, 
$S_{\hadm} = \{v_0,\ldots,v_3,v_6\}$, and 
$\ptau_{\hopeless}$ commits to actions that reach Losing. Note that $a_{54}$ at $v_5$ does not belong to any hopeless strategy because $v_5 \notin S_{\hadm}$.\footnote{ Under the stricter definition of hopeless strategy in~\cite{aminof2023dominant}, $a_{54}$ belongs to a hopeless strategy since it enforces $\neg \varphi$.} 

To achieve \textbf{O3}, we define admissible strategies that are also worst-case optimal under hopeful \Env strategies. 

\begin{definition}[$\hadm$]
    \label{def: hope_adm}
    Given DFA Game $\PA$, a \Sys 
    strategy $\psigma_{\hadm} \in \pSigma$ from $s \in S_{\hadm}$ is \emph{hopeful-admissible} $(\hadm)$, if $\psigma_{\hadm} \in \pSigma_{\adm}$ is admissible and $\psigma_{\hadm}$ is worst-case optimal against hopeful \Env strategies, i.e.,
    \begin{equation}
        \psigma_{\hadm}= \arginf_{\psigma \in \pSigma_{\adm}} \sup_{\ptau \in \pTau_{\hopeful}} \Val(P^{s}(\psigma, \ptau)).\label{eq: hadm_eq}
    \end{equation}
\end{definition}

In Fig.~\ref{fig: manip_amd_ex}, $\psigma_{\hadm} = \sigma_4$ which chooses $a_{01}$ at $v_0$ as this strategy is admissible and worst-case optimal assuming \Env does not select $a_{1L}$ or $a_{3L}$. 

${\hadm}$ strategies are interesting as, similar to $\wcoop$, they are admissible, carry a notion of optimality, and guarantee worst-case outcome under a mild assumption on \Env player. 
In $S_{\hadm} \subseteq S_{\pen}$, hopeful-admissible strategies satisfy \textbf{O3} and hence are admissibly rational.

\begin{lemma}
    \label{lem: hadm_adm_rat_equiv}
    Given DFA Game $\PA$, a \Sys strategy $\psigma_{\admrat} \in \pSigma$ is admissibly rational from $s \in S_{\hadm}$ iff $\psigma_{\admrat} \in \pSigma_{\hadm}$.
\end{lemma}

The proof is in the Appendix.
Unlike $\safeadm$ strategies, $\hadm$ strategies always exist, as shown below. Furthermore, memoryless strategies are sufficient.

\begin{lemma}
    \label{lem: hadm_exists}
     Given DFA Game $\PA$, a hopeful-admissible $(\hadm)$ strategy always exists from $s \in S_{\hadm}$ and a memoryless strategy suffices for $\hadm$ strategies.
\end{lemma}
\begin{proof}
    We first note that a hopeless strategy $\ptau_{\hopeless}$ only exists if a play starts in the pending region, i.e., $s \in S_{\pen}$. Further, by construction, for every $\psigma \in \pSigma_{\adm}$ 
    there exists at least one $\ptau \in \pTau$ such that
    $\play^{s}(\psigma, \ptau) \models \varphi$ 
    (\cite[Lemma 1]{muvvala2025admissible}).
    Thus, there exists at least one $\ptau \in \pTau_{\hopeful}$ which implies $\pTau_{\hopeless} \subset \pTau$. From \cite[Theorem 4]{muvvala2025admissible}, we have $\pSigma_{\adm}(s) \neq \emptyset \;\forall s \in S$ thus $\psigma_{\hadm} =~\arginf_{\psigma \in \pSigma_{\adm}} \sup_{\ptau \in \pTau_{\hopeful}} \Val(P^{s}(\psigma, \ptau)) \neq \emptyset$. 

    As $\pSigma_{\adm} \neq \emptyset$ and $\pTau_{\hopeful} \neq \emptyset$, a witnessing strategy for optimal worst-case can be synthesized. As \eqref{eq: hadm_eq} is $\wco$, using  \cite[Corollary 18]{brihaye2017pseudopolynomial}, we  conclude that memoryless strategies suffice for optimal values.
\end{proof}

\subsection{Analysis: Existence and Memory Complexity}
\label{sec: existence memory}
 
From Lemmas~\ref{lem: wcoop_adm_rat}, \ref{lem: sadm_adm_rat_equiv}, and \ref{lem: hadm_adm_rat_equiv},
we can construct an admissibly-rational strategy as
 \begin{equation*}
     \psigma_{\admrat}(s) =
     \begin{cases}
        \psigma_{\wcoop}(s) & \text{if } s \in S_{\win} \\
        \psigma_{\safeadm}(s) & \text{if } s \in S_{\pen} \cap S_{\safeadm} \\
        \psigma_{\hadm}(s) & \text{if } s \in S_{\pen} \setminus S_{\safeadm}. \\
     \end{cases}
 \end{equation*}

\noindent
Further, by Lemmas~\ref{lem: wcoop_memoryless} and \ref{lem: hadm_exists}, an $\admrat$ strategy always exists \nedit{in winning and pending region}.

\begin{theorem}[Existence]
    \label{thm: existence}
    Given DFA Game $\PA$, \nedit{with $s_0 \notin S_{\los}$}, there always exists an $\admrat$ strategy.
\end{theorem}

The proof follows directly from Lemmas~\ref{lem: wcoop_memoryless} and \ref{lem: hadm_exists}, despite Corollary~\ref{cor: safe_adm_not_exists}, which states that a $\safeadm$ strategy may not exist. In such a case, $S_{\safeadm} = \emptyset$, so $\psigma_{\admrat}(s) = \psigma_{\hadm}(s)$ for all $s \in S_{\pen}$, which is guaranteed to exist by Lemma~\ref{lem: hadm_exists}.

Admissibly-rational strategies preserve the desirable existence properties of admissible strategies while being more strategic in winning and pending regions. Also, unlike admissible strategies, admissibly-rational strategies do not require memory on $\PA$. This property enables us to design efficient fixed-point-based algorithms, where strategy for each objective \textbf{O1}-\textbf{O3} can be synthesized in parallel.

\begin{theorem}[Memory Complexity]
    The memory requirements for $\admrat$ strategies are characterized as follows:
    \begin{enumerate}
        \item On DFA Game $\PA$, memoryless strategies are sufficient,
        \item On Game $\G$, finite-memory \nedit{strategies suffice, and memoryless strategies are insufficient in general.}
    \end{enumerate}
    Moreover, \nedit{if $s_0 \notin S_{\los}$}, $\psigma_{\admrat}$ can always be synthesized.
    \label{thm: admrat_memory}
\end{theorem}
\ifproof
\begin{proof}
To prove this, we first show that memoryless strategies are sufficient to compute optimal 
$\aVal^{{s}}$ and $\cVal^{{s}}$. Next, we show that DFA Game $\PA$ is well-formed, which implies that witnessing strategies for $\aVal^{{s}}$ and $\cVal^{{s}}$ from every state can always be computed. Finally, from Lemmas \ref{lemma: memoryless safe adm str} and \ref{lem: hadm_exists}, we conclude that memoryless strategies are sufficient for $\admrat$. 

We first define well-formed games. We say game $\PA$ is well-formed if and only if there exists a \emph{witnessing} strategy that secures $\aVal^s$ and $\cVal^s$ and can be synthesized, i.e., $\exists \psigma^*$ such that $\aVal^{s} (\psigma^*) = \aVal^s$ (same for $\cVal^{{s}}$).
It is known that for the games where one player has a reachability objective while minimizing their quantitative objectives, are well-formed games \cite[Theorem 1]{brihaye2017pseudopolynomial}. The proof follows from the Borel Determinacy result from \cite{martin1975borel} that shows that the Value Iteration algorithm converges and at least one play corresponding to the optimal value exists. Finally, a strategy compatible with that play can always be constructed.

In the adversarial setting, \cite{khachiyan2008short} shows that memoryless strategies are sufficient for the two-player, non-negative weights scenario. Thus, for all states in $\PA$, we have that $\cVal^s(\psigma) = \cVal^s$ for $\coop$ and $\aVal^s(\psigma) = \aVal^s$ for $\wco$. From Lemma \ref{lem: hadm_exists} we establish that $\hadm$ always exists. As computation of $\hadm$ is similar to $\wco$, except that the permissible set of strategies for both players is different, memoryless strategies are sufficient for $\hadm$ strategies. Finally, from Lemmas \ref{lemma: memoryless safe adm str} and \ref{lem: hadm_exists}, we conclude that memoryless strategies are sufficient for $\admrat$ strategies on $\PA$. 

\noindent
\textbf{Finite-memory sufficies for $\G$:\;} 
\nedit{Using the mapping from the proof of Proposition~\ref{prop: g_p_equiv}, we have
$\iota: S \to V$ (without $\sterm$). Given $\iota$, every play on $\PA$ induces a play on $\G$ and a run on $\A_{\phi}$.}
Thus, a strategy $\psigma$ on $\PA$ can be converted to a strategy $\sigma$ on $\G$ 
\nedit{by $\sigma(\play^v) = \psigma(\iota^{-1}(\play^v))$ where $\iota^{-1}$ is defined as per proof of Proposition~\ref{prop: g_p_equiv}. From Proposition~\ref{prop: g_p_equiv}, we conclude $\sigma$ is $\admrat$ on $\G$ iff $\psigma$ is $\admrat$ on $\PA$.} Specifically, a memoryless strategy on $\PA$ yields a finite-memory strategy on $\G$ that tracks the current DFA state, with memory bounded by $|Q|$, \nedit{and can be implemented as finite-state transducer.}

\noindent
\nedit{
\textbf{Memoryless strategies are insufficient on $\G$:\;} To prove this, it is sufficient to show that there exists an instance for which no memoryless strategy on $\G$ with $\phi$
is $\admrat$ but a finite-memory strategy is.  Consider a game where $V_s= \{v_0\}$, $V_e=\{v_1, v_2\}$, $A_s = \{a_1, a_2\}$, and $A_e =\{a_3\}$, with $\Delta(v_0, a_i) = v_i$ and $C(v_0, a_i) = 1$ for all \Sys actions. Under $a_3$, $\Delta(v_e, a_3) = v_0$. Suppose, $L(v_0) = \emptyset$, $L(v_i) = \{\pi_i\}$, and 
$\varphi = \Eventually \pi_1 \wedge \Eventually \pi_2$.}

\nedit{
The \Env player has only a single strategy $\tau$ (choose $a_3$). Every memoryless strategy $\sigma$ on $\G$ selects the same action at every visit to $v_0$. Thus, the induced play visits either $v_1$ or $v_2$ but not both. Hence, the plays induced by $\sigma$ never satisfies $\varphi$, and $\Val(P^{v_0}(\sigma,\tau)) = \infty$.
However, a \emph{finite-memory} strategy $\sigma'$ that chooses $a_1$ at the first visit to $v_0$ and $a_2$ afterwards induces a play that satisfies $\varphi$ with $\Val(P^{v_0}(\sigma',\tau)) = 2$. Thus, $\sigma' \succ \sigma$, i.e., every memoryless strategy on $\G$ is dominated, hence not admissible, and therefore not $\admrat$.}
\end{proof}

\fi

The proof is provided in the Appendix. Note that existence does not trivially guarantee that a witnessing optimal strategy can always be synthesized \cite[Lemma 3]{brenguier2016admissibility}. However, for our games, a witnessing admissibly-rational strategy can be computed, as shown in the proof. These favorable computational results confirm that admissibly rational strategies are desirable both for their induced behaviors and for their computational tractability.

\section{Synthesis Framework}
\label{sec: adm_rat_synth}

\begin{algorithm}[tb!]
    \caption{Admissibly-Rational Strategy Synthesis}
    \label{algo: adm_rat}
    \SetKwInOut{Input}{Input}\SetKwInOut{Output}{Output}
    \SetKwFunction{SafetyGame}{SafetyGame}   
    \SetKwFunction{SafeAdmGame}{SafeAdmGame}
    \SetKwFunction{CooperativeGame}{CooperativeGame}
    \SetKwFunction{AdversarialGame}{AdversarialGame}   
    \Input{DFA Game $\PA$}
    \Output{$\pSigma_{\admrat}$ strategy}
    $\cVal^{s}, \pSigma_{\coop} \gets \CooperativeGame(\PA)$ \\
    $\pSigma_{\wco} \gets \AdversarialGame(\PA)$ \\
    $S_{\pen}, S_{\win}, S_{\los} \gets$ per \eqref{eq: S partition}\\
    \lIf{$s_0 \in S_{\los}$}{\KwRet{$Null$}
    }
    \ForAll{$s \in S_{\win} \cap S_s$}
    {
        $\pSigma_{\wcoop}(s) \gets \{\pSigma_{\wco}(s) \cap \pSigma_{\coop}(s)\}$
    }
    \lIf{$s_0 \in S_{\win}$}
    {\KwRet{$\pSigma_{\admrat} \gets \pSigma_{\wcoop}$}}
    \Comment{Alg.~\ref{algo: safe_adm}: $\safeadm$ strategies}
    $\pSigma_{\safeadm} \gets \SafeAdmGame(\PA, S_{\los})$ \\
    \lIf{$\pSigma_{\safeadm}(s_0) \neq \emptyset$}
    {\KwRet{$\pSigma_{\admrat} \gets \pSigma_{\wcoop} \circ \pSigma_{\safeadm}$}}
    \Comment{Compute $\hadm$ strategies}
    $\pSigma_{\hadm} \gets \AdversarialGame(\PA^{\pSigma_{\adm}, \pTau_{\hopeful}})$ \\
    \Comment{Compose per Def.~\ref{def: adm_rat}}
    \KwRet{$\pSigma_{\admrat} \gets \pSigma_{\wcoop} \circ \pSigma_{\safeadm} \circ \pSigma_{\hadm}$}
\end{algorithm}

Our main algorithm for synthesis of $\admrat$ strategies is shown in Alg.~\ref{algo: adm_rat}.
For \textbf{O1}, we synthesize $\pSigma_{\wcoop}$ from $S_{\win}$ that always exist.
For states in the pending region, we compute $\safeadm$ strategies that enforce \textbf{O2}. If $\safeadm$ does not exist from $s_0$, Alg. \ref{algo: adm_rat} computes hopeful-admissible strategies that enforce \textbf{O3} and are guaranteed to exist (Lemma \ref{lem: hadm_exists}).

In Algs. \ref{algo: adm_rat}-\ref{algo: safe_adm}, we use the notation $\pSigma_i(s)$ to indicate the set of actions that are valid for a memoryless strategy $i \in\{\wcoop, \wco, \coop,\safeadm, \safe\}$ to pick at state $s$, i.e., $\psigma_i(s) \in \pSigma_i(s)$ for every $\psigma_i \in \pSigma_i$.

As part of $\pSigma_{\wcoop}$ synthesis, we first compute $\cVal^{s}$ and $\aVal^{s}$ and their corresponding optimal strategies for all states $s$ in $\PA$. This procedure involves computing a sequence of state value vectors, $W$. Initially, $W_{0}(s) = \infty$ for all non-accepting states and $W_{0}(s) = 0$ otherwise. Then, a new vector, $W_{i}$ at the $i^{th}$ iteration is computed by optimizing the state values locally. At \Sys states, we minimize the sum of \Sys action cost and $W_{i-1}(s')$ where $s'$ is the successor state. For adversarial settings, at \Env states, we maximize the sum (worst-case) and update $W_{i}(s)$. For cooperative settings, at \Env states, we minimize the sum (best-case). We repeat this process until a fixed-point is reached $(W_{i-1} \equiv W_{i})$. To compute witnessing optimal strategy, we extract the actions corresponding to $\aVal^{s}$ and $\cVal^{s}$ at each state. Finally, for  $\pSigma_{\wcoop}$, we compute the subset of actions that are worst-case and cooperative optimal for all $s \in S_{\win}$.

\begin{algorithm}[tb]
    \caption{$\safeadm$ Strategy Synthesis}
    \label{algo: safe_adm}
    \SetKwInOut{Input}{Input}\SetKwInOut{Output}{Output}
    \SetKwFunction{SafetyGame}{SafetyGame}
    \SetKwFunction{CooperativeGame}{CooperativeGame}
    \SetKwProg{Fn}{Function}{:}{end}
    \Input{DFA Game $\PA$, $S_{\los}$}
    \Output{$\safeadm$ strategy}
    $L \gets S_{\los}; L' \gets \emptyset$ \\
    \While{$L' \neq L$}{
        $L' \gets L$ \\
        $S_{\safe}, \pSigma_{\safe} \gets \SafetyGame(\PA, S\setminus L)$ \\
        $\cVal^{s}, \pSigma_{\coop} \gets \CooperativeGame(\PA^{\pSigma_{\safe}})$ \\
        $L \gets \{s \;|\; \cVal^{s} = \infty\}$
    }
    \ForAll{$s \in S_{\safe} \cap S_s$ and $\cVal^{s} < \infty$}{
        $\pSigma_{\safeadm}(s) = \text{set of $a_s = \cVal^s(\psigma)$ for all $\psigma \in \pSigma_{\coop}$}$
    }
    \KwRet{$\pSigma_{\safeadm}$} \\
    \Comment{Safety Game over $\PA$}
    \Fn{\SafetyGame($\PA$, $S'$)}{
    $X \gets S'; X' \gets \emptyset$ \\
    \While{$X' \neq X$}{
        $X' \gets X$ \\
        \ForAll{$s \in X$}{
            \If{$s \in S_s$}{
                 \If{$\exists a : \delta_{\PA}(s,a) \in X$}{
                    $\pSigma_{\safe}(s) \gets \{a: \delta_{\PA}(s,a) \in X\}$
                 }
                 \lElse{$X \setminus \{s\}$}}
            \lElseIf{$\exists a: \delta_{\PA}(s,a) \notin X$}{
                $X \setminus \{s\}$}
        }
    }
    \KwRet{$S_{\safe} := X$, $\pSigma_{\safe}$}
    }
\end{algorithm}

To synthesize $\safeadm$ strategies, we propose 
Alg.~\ref{algo: safe_adm}, which involves a nested fixed-point operation. We first compute the set of all safe strategies by playing a safety game (Lines 10 - 20). This computation involves a greatest fixpoint operation, for which efficient algorithms exist \cite{plaku2013falsification, latvala2003efficient}. Next, we check if a play under safe strategies reaches $S_f$ by restricting \Sys to safe strategies ($\PA^{\pSigma_{\safe}}$), and computing $\cVal^{s}$ (Line 5). If there exists $s \in S_{\safe}$ such that $\cVal^{s} = \infty$, we temporarily categorize them as ``losing"
(Line 6). We repeat the process, avoiding these newly identified losing states, effectively pruning strategies that lead to them until a fixpoint is reached.

\begin{theorem}[Correctness of Alg.~\ref{algo: safe_adm}]
    \label{thm: safe_adm_thm}
    Given a DFA Game $\PA$, Alg. \ref{algo: safe_adm} correctly computes the set of \emph{all} memoryless $\safeadm$ strategies, if one exists.
\end{theorem}
\ifproof
\begin{proof}

Lemma \ref{lem: sadm_adm_rat_equiv} establishes that Conditions 1 and 2 of Def.~\ref{def: safeadm} are necessary and sufficient for a strategy to be admissibly rational from states in $S_{\safe}$. Thus, to prove the correctness of Alg. \ref{algo: safe_adm}, we need to show the algorithm only synthesizes strategies that satisfy Def. \ref{def: safeadm}. To show that the algorithm computes the set of all (memoryless) strategies, we show that it synthesizes the set of all strategies for Conditions 1 and 2.

\textit{Permissive Strategy Computation:}
Safety game computation in Alg. \ref{algo: safe_adm} is an attractor set computation that computes all safe states. By construction, \Sys player can take any action from a safe state and thus we compute the set of all safe strategies. Works \cite{bloem2018graph, manna1992temporal} prove the correctness of the algorithm. In work \cite{brihaye2017pseudopolynomial}, they establish the correctness of computing all memoryless strategies corresponding to $\cVal^{{s}}$.
Thus,  Alg. \ref{algo: safe_adm} computes the maximally permissive $\pSigma_{\safeadm}$ strategies. 
\end{proof}

\fi

The proof is provided in the Appendix. It first shows that each iteration correctly identifies the maximal $S_{\safe}$ and its corresponding strategy. Then, by relying on the correctness of the $\cVal^{s}$ computation, it establishes Alg.~\ref{algo: safe_adm} is correct.

We compute $\hadm$ strategies (Line \nedit{10} of Alg.~\ref{algo: adm_rat}) for states in $S_{\hadm}$, where no $\safeadm$ strategy exists. To do this, we first identify $\ptau_{\hopeless}$. Intuitively, we focus on states where the \Env player has the choice to act hopelessly and restrict these actions.
To do this 
we use the following procedure: for all \Env states $s_e \in S_{\pen} \cap S_e$, we check for actions $a_e$ such that $\delta_{\PA}(s_e, a_e) \in S_{\los}$. If none exist, then $\pTau_{\hopeless} = \emptyset$; otherwise, we set $\ptau_{\hopeless}(s) = a_e$.
For the \Sys player, we further remove actions from $s \in S_{\pen}$ that belong to non-admissible strategies leading to $S_{\los}$ (by Lemma~\ref{lem: adm_pen_reg}). Finally, we solve an adversarial game to compute $\pSigma_{\hadm}$.  

Alg.~\ref{algo: adm_rat} constructs and returns $\pSigma_{\admrat}$ by composing 
$\pSigma_{\wcoop}$, $\pSigma_{\safeadm}$, and $\pSigma_{\hadm}$.

\begin{remark}
    Alg.~\ref{algo: adm_rat} 
    computes a set of $\admrat$ strategies, also known as \emph{permissive} strategies~\cite{bernet2002permissive}. Permissive strategies are attractive as they allow the \Sys player to choose a strategy from a larger set of $\admrat$ strategies and thus capture a richer set of behaviors for the \Sys player.
\end{remark}

\begin{theorem}[Correctness \& Complexity of Alg.~\ref{algo: adm_rat}]
    \label{thm: alg_sound}
    \nedit{Given DFA Game $\PA$, if $s_0 \notin S_{\los}$,}
    Alg.~\ref{algo: adm_rat} returns a set of memoryless $\admrat$ strategies and has $O(|S| \cdot (|E| + |S|\log(|S|)))$ polynomial time complexity, where $|S|$ and $|E|$ are the number of states and edges in $\PA$, respectively. 
\end{theorem}

\ifproof
\begin{proof}
\nedit{If $s_0 \in S_{\los}$, Alg.~\ref{algo: adm_rat} returns $Null$ after computing $\cVal^{s}$ and $\aVal^{s}$.
This is correct since no play from $S_{\los}$ satisfies $\varphi$. Thus, \textbf{O3} cannot be met, and no $\admrat$ strategy exists. Otherwise, by Theorem~\ref{thm: existence}, an $\admrat$ strategy exists, and we show that Alg.~\ref{algo: adm_rat} returns one.}

For $\coop$, synthesis can be viewed as a single-player game, as both players are playing cooperatively. Thus, synthesizing a witnessing strategy 
reduces to the classical shortest path problem in a weighted graph. This can be solved in polynomial time ($O(|E| + |S|\log|S|)$) by Dijkstra's 
algorithms for non-negative weights \cite{Mehlhorn2008algo}.

In the adversarial setting ($\wco$), \cite[Theorem 1]{khachiyan2008short} shows that optimal values can be computed in (strongly) polynomial time ($O(|E| + |S|\log|S|)$). 
For the unit-weight cost, we obtain even better complexity $O(|E| + |S|)$.
For $\pSigma_{\wcoop}$ computation, we iterate through all winning states $O(|S|)$.

Safety Game in Alg.~\ref{algo: safe_adm} is based on greatest fixed-point computation. The worst-case complexity is known to be linear time ($O(|E|)$) \cite[Theorem 1]{bloem2018graph}. As $\coop$ and safety computations are polynomial, Alg.~\ref{algo: safe_adm} runs in polynomial time, i.e., $|S| \times (O(|E|) + O(|E| + |S|\log|S|)) \approx (O(|S| \cdot (|E| + |S|\log|S|))$. As $\hadm$ computation is the same as playing an adversarial game, its complexity is also polynomial. Thus, Alg. \ref{algo: adm_rat} has polynomial time complexity.

The correctness of $\wco$ and $\coop$ algorithms and the computation of all memoryless strategies is established in \cite{brihaye2017pseudopolynomial, khachiyan2008short}.
Thus, computation of $\pSigma_{\wcoop}$ as per Def. \ref{def: wcoop}, $\pSigma_{\safeadm}$ as per Theorem \ref{thm: safe_adm_thm}, and $\pSigma_{\hadm}$ as per Def. \ref{def: hope_adm} gives the set of $\admrat$ strategies. 
\end{proof}

\fi

The proof is provided in the Appendix. It builds on prior results on soundness proofs of various strategies discussed in Section \ref{sec: ra_adm}.
Finally, as the runtime complexities of cooperative, adversarial, and safety games are polynomial in the size of the game, the proof shows that Alg.~\ref{algo: adm_rat} runs in polynomial time.

\section{Experiments}
\label{sec:experiments}

\begin{figure*}[t]
    \centering
    \begin{subfigure}[b]{0.125\linewidth}
        \centering
        \includegraphics[width=0.99\linewidth]{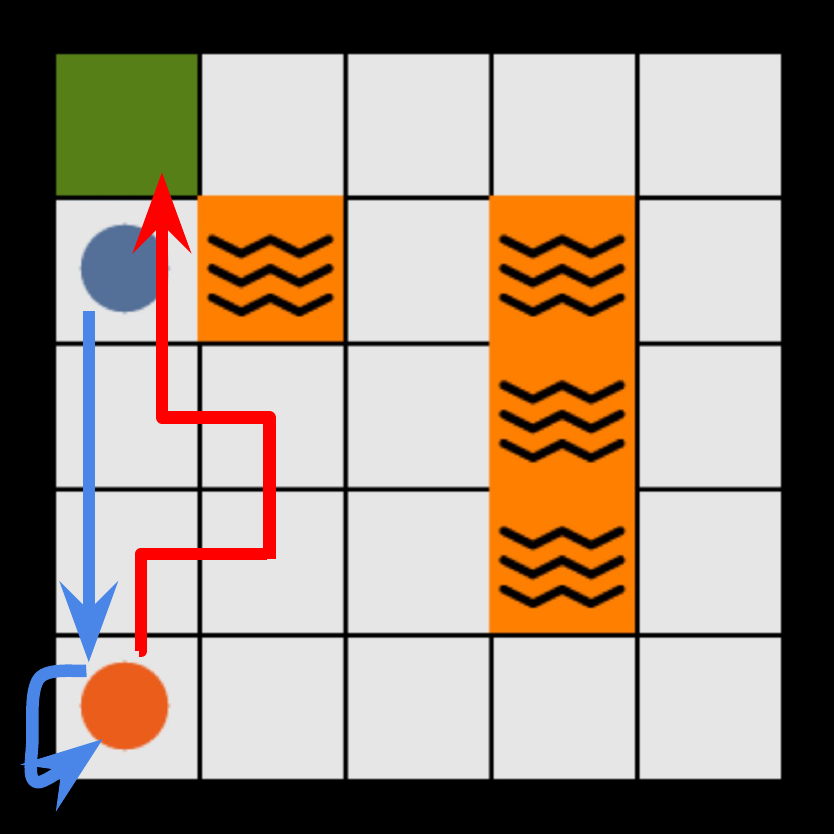}
        \caption{$\mathbb{E}_1$: GW}
        \label{fig: minigrid_env_1}
    \end{subfigure}%
    ~
    \begin{subfigure}[b]{0.215\linewidth}
        \centering
        \includegraphics[width=0.99\linewidth]{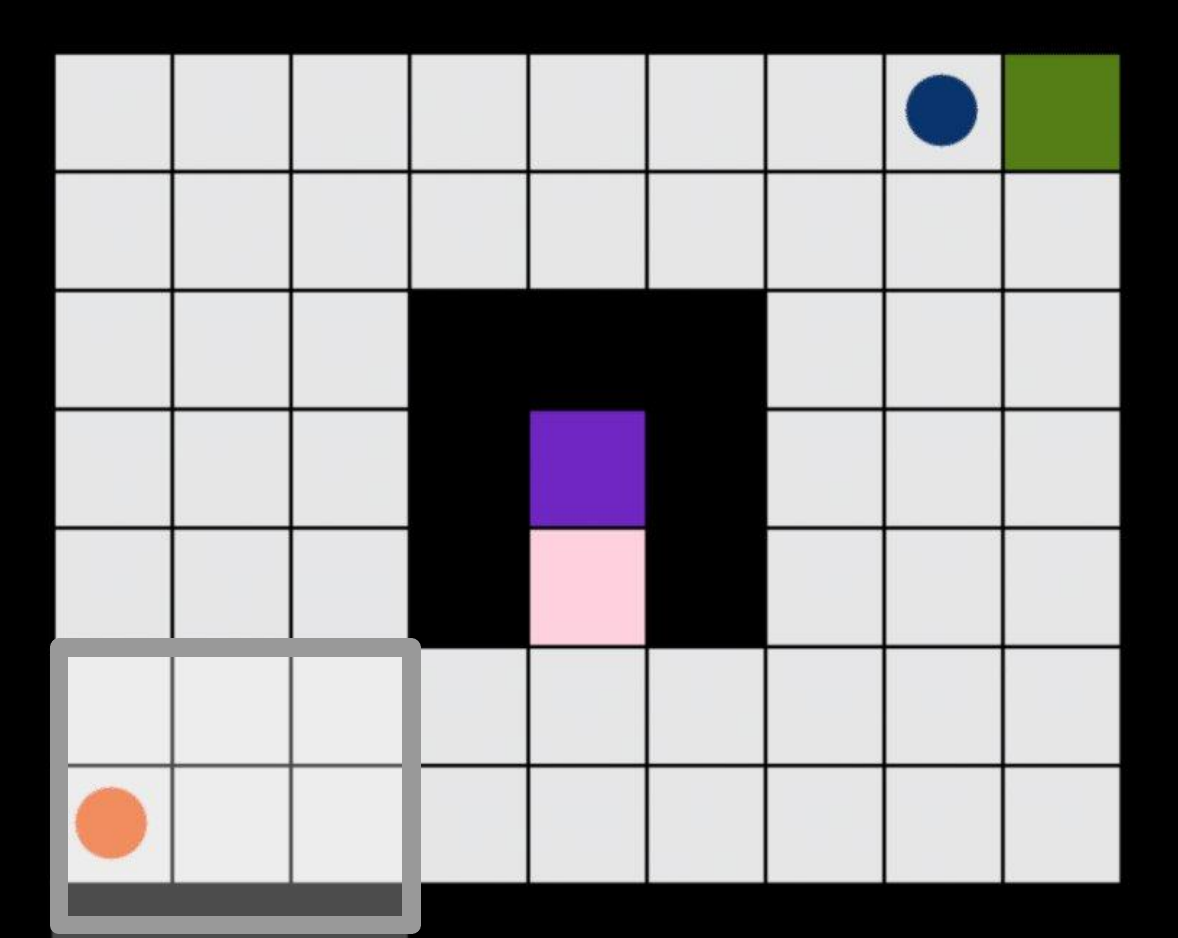}
        \caption{$\mathbb{E}_2$: 1-Door GW}
        \label{fig: minigrid_env_2}
    \end{subfigure}%
    ~
    \begin{subfigure}[b]{0.17\linewidth}
        \centering
        \includegraphics[width=0.99\linewidth]{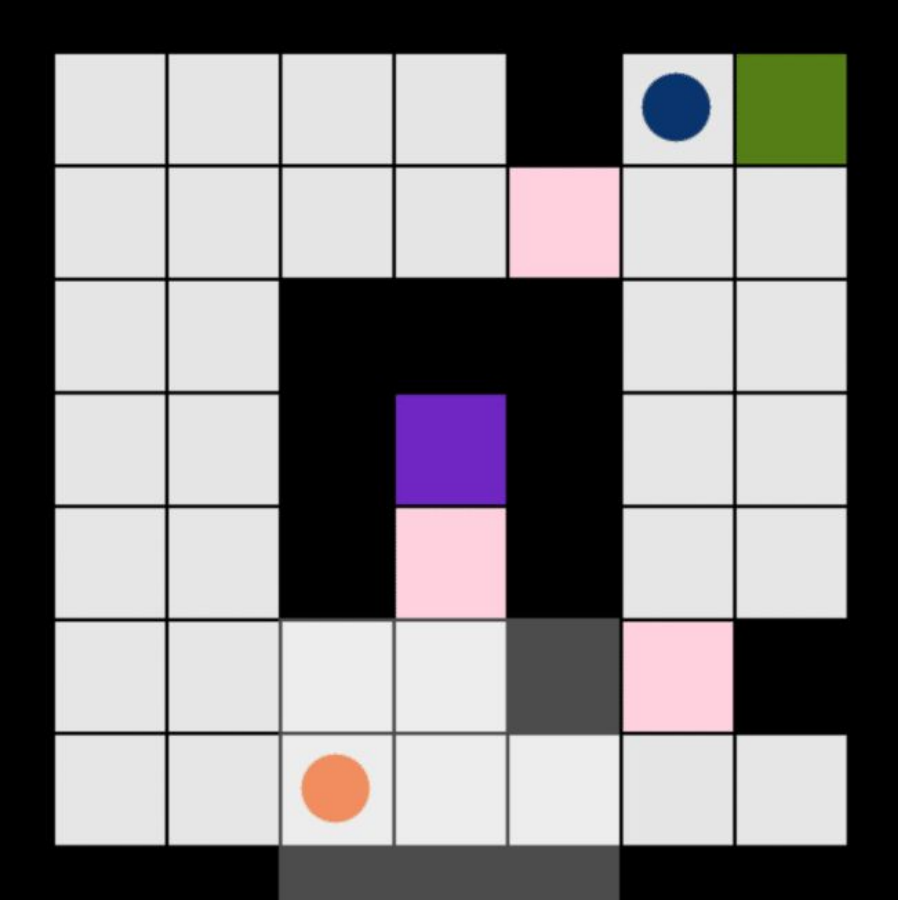}
        \caption{$\mathbb{E}_3$: 3-Door GW}
        \label{fig: minigrid_env_3}
    \end{subfigure}%
    ~
    \begin{subfigure}[b]{0.17\linewidth}
        \centering
        \includegraphics[width=0.99\linewidth]{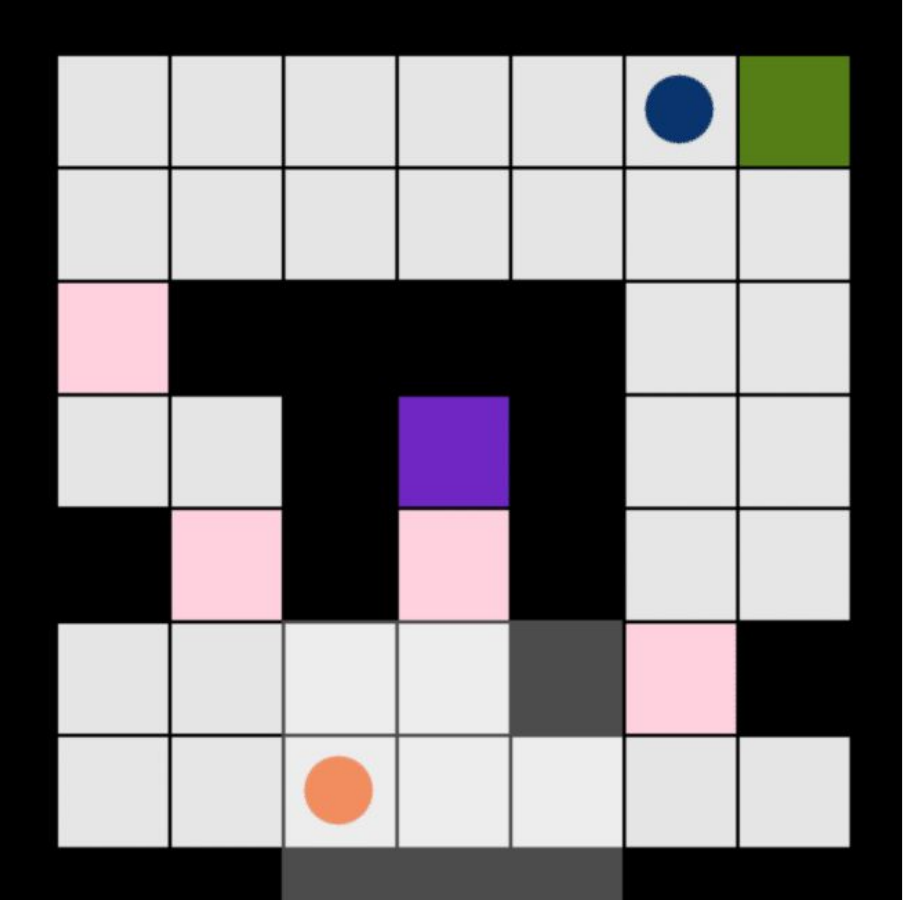}
        \caption{$\mathbb{E}_4$: 4-Door GW}
        \label{fig: minigrid_env_4}
    \end{subfigure}%
    ~
    \begin{subfigure}[b]{0.17\linewidth}
        \centering
        \includegraphics[width=0.99\linewidth]{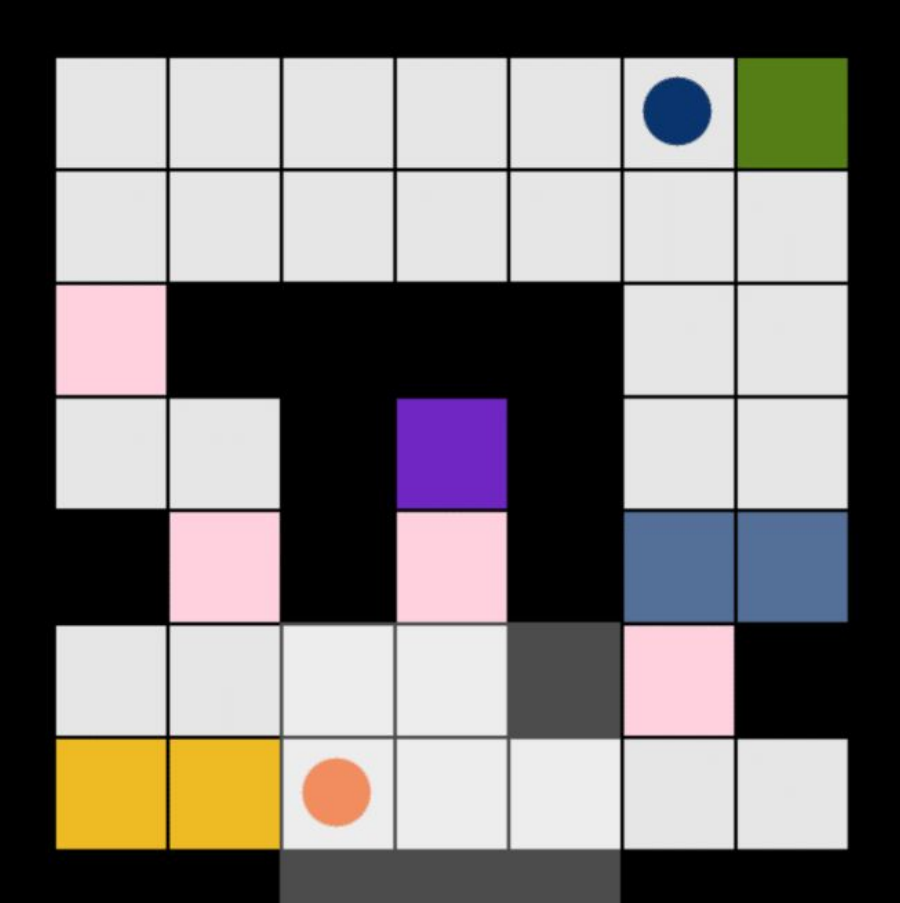}
        \caption{$\mathbb{E}_5$: Modified $\mathbb{E}_4$}
        \label{fig: minigrid_env_5}
    \end{subfigure}%
    \caption{
    Gridworld Scenarios with initial state configuration.
    Our robot (\Sys) in orange starts the game and is played in turns. (a) shows a roll-out for our robot under $\psigma_{\admrat}$ against a partially adversarial \Env.
    }
    \label{fig: minigrid_scn}
    \end{figure*}
\begin{table*}[t!]
    \centering
    \caption{Benchmark comparison of \Sys strategies against various \Env strategies. The game is rolled out (simulated) 1000 times, each for 100 steps. 
    The \Sys strategy $\adm^*$ refers to memoryless admissible, and the \Env strategy $\wco$-$\rand$ denotes a strategy that alternates between adversarial ($\wco$) and random ($\rand$) strategies.
    Columns Comp (task completed), Incomp (task incomplete), Viol (task violated) show the number of plays ending in $S_f$ (task completed), $(S_{\pen} \cup S_{\win}) \setminus S_f$ (task incomplete but still feasible or enforceable), and $S_{\los}$ (task violated), respectively.
    Bold numbers indicate the best results.
    }
    \label{tab: gw_emp_results_waiting}
    \begin{tabular}{ll|ccc|ccc|ccc|ccc}
        \toprule
          \multirow{2}{*}{Scenario} & \multicolumn{1}{c|}{\multirow{2}{*}{\diagbox{\Sys $\psigma$}{\Env $\ptau$ }}} & \multicolumn{3}{c|}{$\rand$} & \multicolumn{3}{c|}{$\wco$} & \multicolumn{3}{c|}{$\coop$} & \multicolumn{3}{c}{$\wco$-$\rand$} \\
          &  & Comp & Incomp & Viol & Comp & Incomp & Viol & Comp & Incomp & Viol & Comp & Incomp & Viol \\
        \midrule
        \midrule
        \multirow{3}{*}{$\mathbb{E}_1$} 
            & $\rand$ 
                & 166 & 574 & 260 & 0 & 53 & 947 & 316 & 470 & 214 & 40 & 25 & 935 \\
            & \textbf{BE} & 542 & 182 & 276 & 0 & 0 & 1000 & \textbf{1000} & 0 & \textbf{0} & 146 & 17 & 837 \\
            & $\adm^*$ 
                & 521 & 197 & 282 & 0 & 0 & 1000 & \textbf{1000} & 0 & \textbf{0} & 252 & 0 & 748 \\
            & $\admrat$ 
                & \textbf{557} & 443 & \textbf{0} & 0 & \textbf{1000} & \textbf{0} & \textbf{1000} & 0 & \textbf{0} & \textbf{998} & 2 & \textbf{0} \\
        \midrule
        \multirow{3}{*}{$\mathbb{E}_2$} 
            & $\rand$ 
                & 0 & 972 & 28 & 0 & 709 & 291 & 0 & 999 & 1 & 0 & 737 & 263 \\
            & \textbf{BE} & 195 & 721 & 84 & 0 & 489 & 511 & \textbf{1000} & 0 & {\textbf{0}} & 248 & 617 & 135 \\
            & $\adm^*$ 
                & 205 & 728 & 67 & 0 & 518 & 482 & \textbf{1000} & 0 & \textbf{0} & 300 & 474 & 226   \\ 
            & $\admrat$ 
                & \textbf{213} & 787 & \textbf{0} & 0 & \textbf{1000} & \textbf{0} & \textbf{1000} & 0 & \textbf{0} & \textbf{469} & 531 & \textbf{0}  \\
        \midrule
        \multirow{3}{*}{$\mathbb{E}_3$} 
            & $\rand$ 
                & 0 & 845 & 155 & 0 & 453 & 547 & 1 & 842 & 157 & 0 & 473 & 527 \\
            & \textbf{BE} & 167 & 754 & 79 & 0 & 417 & 583 & \textbf{1000} & 0 & \textbf{0} & 154 & 568 & 278 \\
            & $\adm^*$ 
                & \textbf{190} & 716 & 94 & 0 & 398 & 602 & \textbf{1000} & 0 & \textbf{0} & 263 & 355 & 382  \\
            & $\admrat$
                & 146 & 854 & \textbf{0} & 0 & \textbf{1000} & \textbf{0} & \textbf{1000} & 0 & \textbf{0} & \textbf{567} & 433 & \textbf{0} \\
        \midrule
        \multirow{3}{*}{$\mathbb{E}_4$} 
            & $\rand$ 
                & 0 & 967 & 33 & 0 & 645 & 355 & 0 & 985 & 15 & 0 & 614 & 386 \\
            & \textbf{BE} & 56 & 895 & 49 & 0 & 516 & 484 & \textbf{1000} & 0 & \textbf{0} & 217 & 542 & 241 \\
            & $\adm^*$ 
                & \textbf{122} & 815 & 63 & 0 & 544 & 456 & \textbf{1000} & 0 & \textbf{0} & 233 & 516 & 251 \\
            & $\admrat$
                & 115 & 885 & \textbf{0} & 0 & \textbf{1000} & \textbf{0} & \textbf{1000} & 0 & \textbf{0} & \textbf{398} & 602 & \textbf{0}  \\
        \midrule
        \multirow{3}{*}{$\mathbb{E}_5$} 
            & $\rand$
                & 0 & 827 & 173 & 0 & 495 & 505 & 0 & 891 & 109 & 0 & 469 & 531 \\
            & \textbf{BE} & 49 & 867 & 84 & 0 & 593 & 407 & \textbf{1000} & 0 & \textbf{0} & 148 & 700 & 152 \\
            & $\adm^*$ 
                & 86 & 819 & 95 & 0 & 666 & 334 & \textbf{1000} & 0 & \textbf{0} & 120 & 679 & 201 \\
            & $\admrat$ 
                & \textbf{87} & 913 & \textbf{0} & 0 & \textbf{1000} & \textbf{0} & \textbf{1000} & 0 & \textbf{0} & \textbf{405} & 595 & \textbf{0} \\
        \bottomrule
    \end{tabular}
\end{table*}

We evaluate our proposed framework and illustrate the emergent behavior of admissibly-rational strategies using two sets of case studies: (i) five gridworld scenarios where the environments and the tasks get progressively complex, and (ii) two manipulator scenarios where the robot can collaborate with a human.
In all the scenarios, the initial state of the game is in the pending region (no winning strategy exists). 

The games we consider are fully observable, turn-based 2-player games. In both case studies, each player has complete knowledge of the other player, such as positions on the gridworld or actions in the manipulator domain. We implemented our synthesis framework as a tool, which we will make publicly available upon acceptance of the paper. The supplementary material consists of 2 additional rollouts for the manipulator scenario.

Below, we first present the qualitative and quantitative analysis of admissibly-rational against admissible and random strategies across the case studies, followed by an empirical evaluation of the synthesis algorithm, including its scalability.

\subsection{Gridworld Case Studies}
We consider five distinct scenarios $\mathbb{E}_1$-$\mathbb{E}_5$, which are illustrated in Fig.~\ref{fig: minigrid_scn}. 
We note that scenario $\mathbb{E}_1$ is from \cite{muvvala2025admissible} and we provide direct comparison of $\admrat$ vs. $\adm$ strategies. In these scenarios, the orange agent is our robot (\Sys player) and the blue agent is another robot controlled by the \Env player. Each agent can move one step in each cardinal direction or choose to wait. The abstractions are taken from  \cite{watanabe2021probabilistic} and extended to multiple agents.

\paragraph*{Setup}

Scenario $\mathbb{E}_1$ from \cite{muvvala2025admissible} requires our orange (\Sys) robot to reach the green goal region ($\pi_g$) while avoiding the orange lava regions ($\pi_l$) and the blue (\Env) robot ($\pi_b$), expressed by the $\ltlf$ formula $$\phi_1 = \neg ( \pi_{l} \lor \pi_b )\Until \pi_g.$$

In scenarios $\mathbb{E}_2$–$\mathbb{E}_5$, our orange robot (\Sys) must first photograph ($\pi_p$) the blue intruder robot (\Env), then report it to security in the purple region ($\pi_s$), and finally exit the building through the green region ($\pi_g$). The robot must avoid being captured by the intruder ($\pi_b$) and may go to security only after taking the photo.

Pink regions are doors that either robot can lock after passing through, blocking the other from using it. Our robot has a right-facing, vertically centered directional camera with a $3 \times 3$ field of view (shown as a gray box in Fig.~\ref{fig: minigrid_env_2}), and the intruder is considered photographed when within this view. The camera cannot see through black walls.
The $\ltlf$ task formula is
\begin{equation*}
    \phi_2 = \Eventually \left({\pi_p} \wedge \Eventually \left({\pi_s} \wedge \Eventually \left({\pi_g}\right)\right)\right) \wedge \Globally(\neg\pi_b) \wedge (\neg{\pi_s} \Until {\pi_p}).
\end{equation*}
Scenario $\mathbb{E}_5$ considers a similar setup with an additional requirement that our robot must dry off on the carpet in the yellow regions ($\pi_c$) if it traverses through water in the blue regions ($\pi_w$) before reporting to security or exiting the building. Thus, the task formula is 
\begin{equation*}
    \phi_3 = \phi_2 \wedge \Globally \left(\pi_w \implies \left(\neg\left(\pi_s \vee \pi_g\right) \Until \pi_c\right)\right). 
\end{equation*}

\begin{table}[t!]
    \centering
    \caption{Average payoff of plays reaching $S_{\win}$ for results in Table \ref{tab: gw_emp_results_waiting}. Bold numbers indicate the best results.}
    \label{tab: gw_emp_mean}
    \begin{tabular}{ll|ccc}
        \toprule
        \multirow{2}{*}{} & 
        \multirow{2}{*}{\Sys $(\psigma)$} & \multicolumn{3}{c}{\Env $(\ptau)$}
        \\
        & & \multicolumn{1}{c}{$\rand$} & \multicolumn{1}{c}{$\coop$} & \multicolumn{1}{c}{$\wco$-$\rand$} \\ 
        \midrule
        \midrule
        \multirow{2}{*}{$\mathbb{E}_1$} 
            & $\adm^*$ &  11.82 & \textbf{5.0} & \textbf{9.04} \\
            & $\admrat$ & \textbf{11.41} & 6.0 & 13.75 \\
        \midrule
        \multirow{2}{*}{$\mathbb{E}_2$} 
           & $\adm^*$ & 37.77 & 19.0 & \textbf{37.76} \\ 
           & $\admrat$ & \textbf{36.36} & \textbf{19.0} & 37.86 \\
        \midrule
        \multirow{2}{*}{$\mathbb{E}_3$} 
           & $\adm^*$ & \textbf{35.81} & 22.0 & \textbf{36.13} \\
           & $\admrat$ & 35.86 & \textbf{22.0} & 38.59 \\
        \midrule
        \multirow{2}{*}{$\mathbb{E}_4$} 
            & $\adm^*$ & 38.18 & 22.0 & \textbf{37.84} \\
            & $\admrat$ & \textbf{37.59} & \textbf{ 22.0} & 39.57 \\
        \midrule
        \multirow{2}{*}{$\mathbb{E}_5$}
            & $\adm^*$ & 43.19 & 25.0 & 44.25 \\
            & $\admrat$ & \textbf{42.95} & \textbf{25.0} & \textbf{43.91} \\
        \bottomrule
    \end{tabular}
\end{table}
\begin{figure}[t]
    \centering
    \includegraphics[width=0.8\columnwidth]{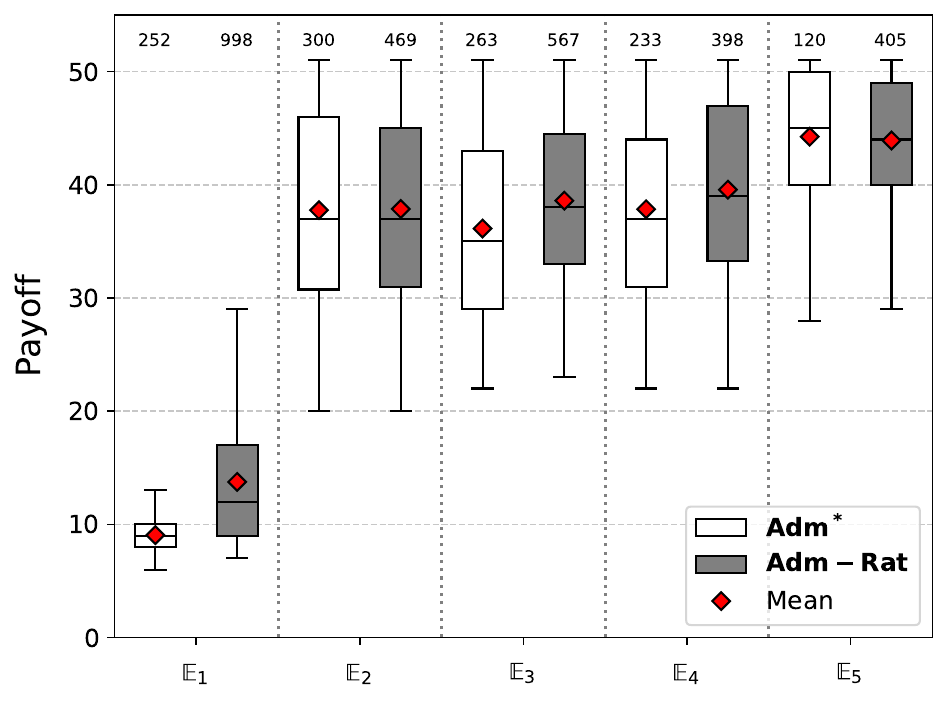}
\caption{Box plots for payoffs of the plays that successfully completed the task under $\adm^*$ and $\admrat$ strategies against $\wco$-$\rand$ \Env strategy from Table~\ref{tab: gw_emp_results_waiting}. 
The numbers on top of boxplots are the number of plays.}
\label{fig: payoff_sys_vs_env_adv_rnd}
\end{figure}

\paragraph*{Benchmark Results}
Table \ref{tab: gw_emp_results_waiting} examines the performance of $\admrat$ strategies against 
random ($\rand$), Best-Effort (\textbf{BE}), 
and memoryless admissible\footnote{As $\adm$ strategies are generally finite memory \cite[Thm.\ 1]{muvvala2025admissible}, we specifically compute $\wcoop$ and $\coop$ ($\sco$) which admit memoryless strategies~\cite{brihaye2017pseudopolynomial}}
($\adm^*$)\footnote{$\sco \equiv \coop$ in pending region. See \cite[Appendix]{muvvala2025admissible} for details.}
strategies for the \Sys player considering four types of \Env strategies: random ($\rand$), cooperative ($\coop$), adversarial ($\wco$), and partly adversarial partly random ($\wco$-$\rand$). Under $\wco$-$\rand$, the \Env alternates between $\wco$ and $\rand$ strategies.

Table \ref{tab: gw_emp_results_waiting} clearly demonstrates
the strategic nature of $\admrat$ strategies
in performing the task.
Across all case studies and for all \Env strategies, $\admrat$ consistently achieves a 0\% failure rate, meaning the \Sys never enters $S_{\los}$, i.e., never allows a violation to task. This is a stark contrast to $\adm^*$, which exhibits high failure rates for an adversarial \Env player, e.g., 
$100\%$ for $\mathbb{E}_1$. 
This highlights two points: (i) the optimistic tendency of $\adm^*$ strategies, and (ii) $\admrat$'s ability to enforce \textbf{O2}, ensuring task feasibility in \emph{all} scenarios regardless of the \Env strategy while remaining admissible.

Furthermore, while $\adm^*$ and $\admrat$ both achieve a 100\% task accomplishment rate when \Env is purely cooperative, $\admrat$'s strength extends significantly beyond this. When the \Env player is random ($\rand$) or partially random ($\wco$-$\rand$), $\admrat$ strategies consistently secure a similar or notably higher winning rate compared to $\adm^*$. For instance, 
$\admrat$ success rate in completing the task is $55.7\%$ against the $\rand$ \Env in $\mathbb{E}_1$ versus $\adm^*$'s $52.1\%$. More importantly, for a more strategic \Env $\wco$-$\rand$, $\admrat$ shows a success rate that is \emph{significantly higher} than that of $\adm^*$, e.g., $99.8\%$ versus $25.2\%$ for $\mathbb{E}_1$. This clearly illustrates the benefits of $\admrat$ strategies in ensuring task completion even when the \Env player is not purely adversarial.

\textbf{BE} strategies coincide with winning strategies in the winning region and with cooperative strategies in the pending region. 
This characterization induces excessive optimism in pending region, as can be observed in Table \ref{tab: gw_emp_results_waiting}. If the \Env player is assumed to be cooperative, \textbf{BE} strategies always complete the task. However, 
the task completion rate drops significantly (e.g., to 14.8\% in scenario $\mathbb{E}_5$) when the \Env behaves partly adversarially ($\wco$-$\rand$). Under a purely adversarial \Env ($\wco$), the completion rate falls to 0\% across all scenarios, while the task violation rate increases sharply (e.g., to 40.7\% in $\mathbb{E}_5$). In contrast, $\admrat$ also ensures 100\% task completion for a cooperative \Env player, while the task is never violated when the \Env is purely adversarial ($\wco$) or partly adversarial ($\wco$-$\rand$). This demonstrates that the proposed $\admrat$ strategy significantly mitigates the excessive optimism exhibited by \textbf{BE} strategies.

\begin{figure}[t]
    \centering
    \begin{subfigure}[b]{0.334\linewidth}
        \centering
        \includegraphics[width=0.99\linewidth]{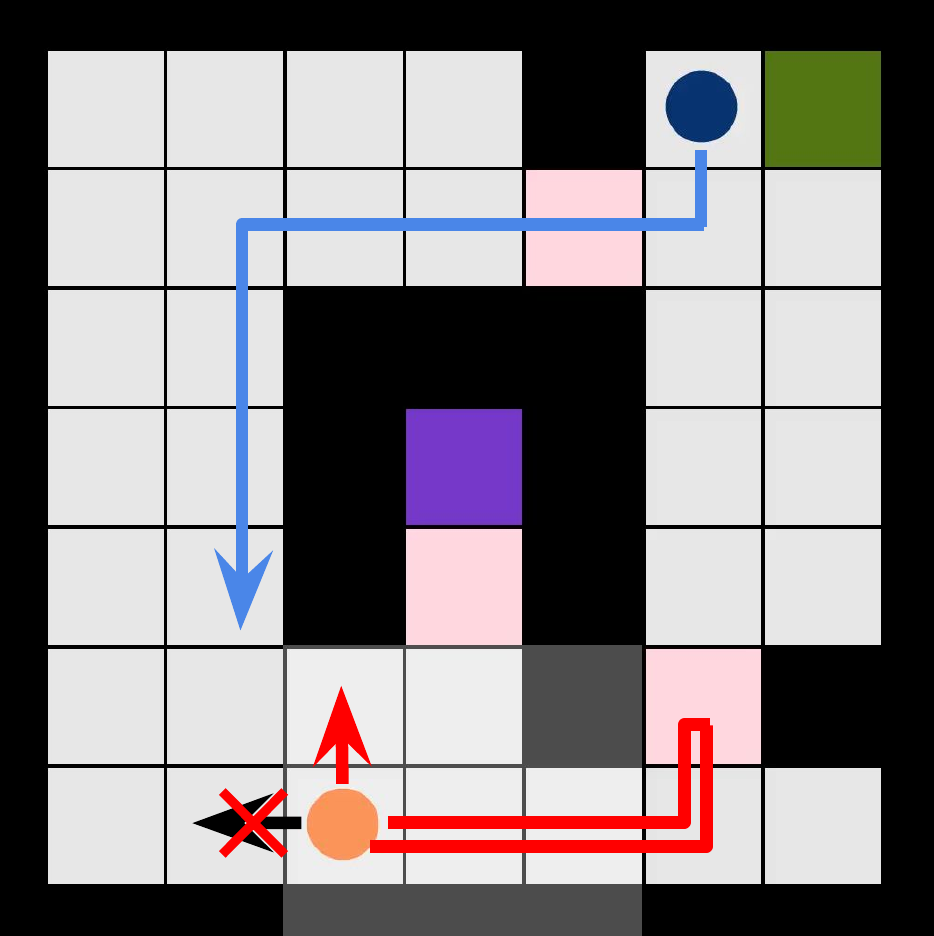}
        \caption{Timestep: 1-15}
        \label{fig: rollout_1}
    \end{subfigure}%
    \begin{subfigure}[b]{0.334\linewidth}
        \centering
        \includegraphics[width=0.99\linewidth]{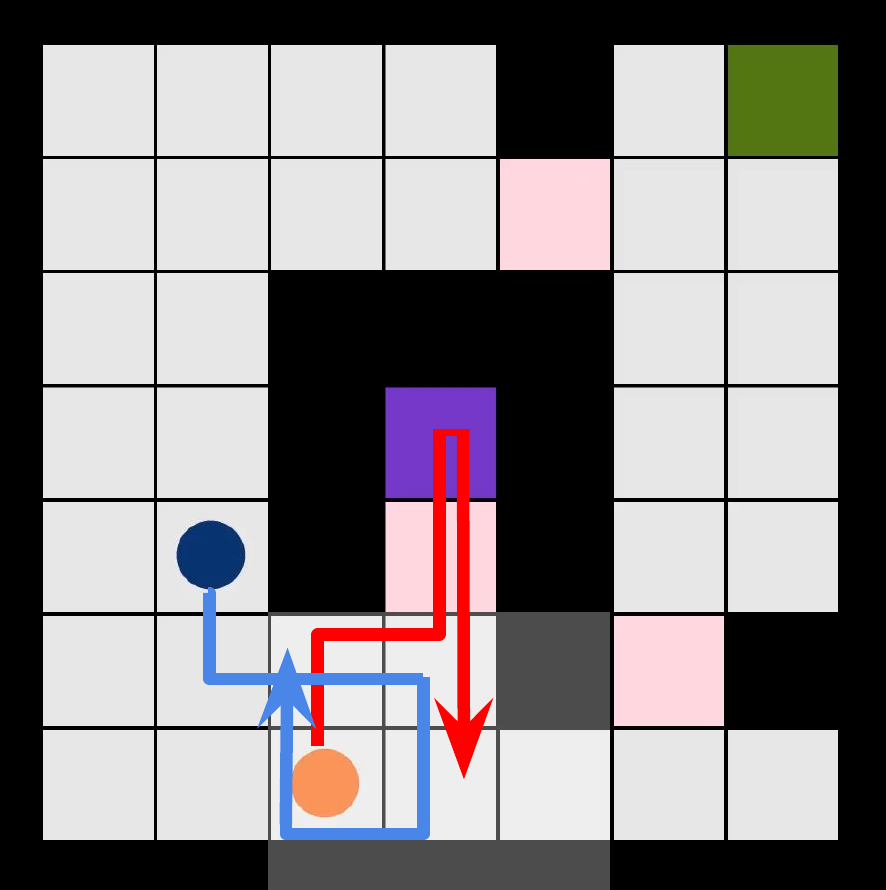}
        \caption{Timestep: 16-27}
        \label{fig: rollout_2}
    \end{subfigure}%
    \begin{subfigure}[b]{0.336\linewidth}
        \centering
        \includegraphics[width=0.99\linewidth]{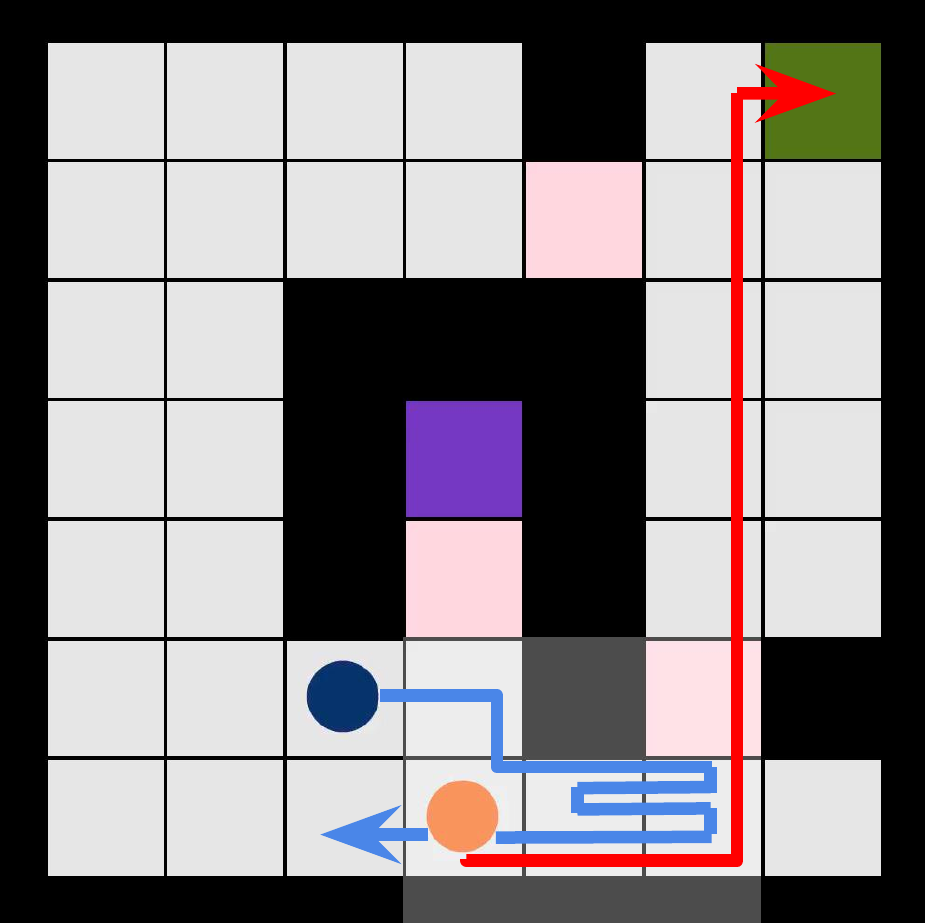}
        \caption{Timestep: 28-47}
        \label{fig: rollout_3}
    \end{subfigure}%
    \caption{$\mathbb{E}_3$: Roll-out under $\psigma_{\admrat}$. Black arrow with a red cross indicates 
    alternative action that is not admissibly rational.}
    \label{fig: minigrid_rollout_e3}
\end{figure}
\begin{figure}[t]
    \centering
    \begin{subfigure}[b]{0.33\linewidth}
        \centering
        \includegraphics[width=0.99\linewidth]{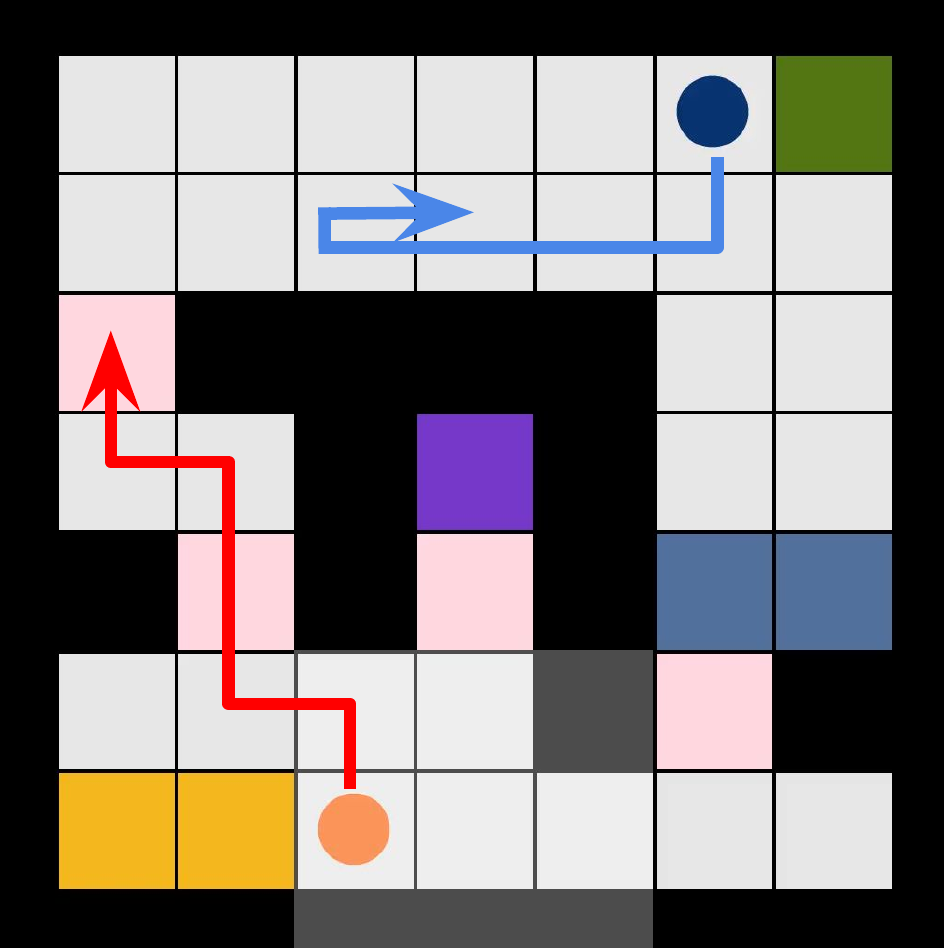}
        \caption{Timestep: 1-9}
        \label{fig: rollout_4}
    \end{subfigure}%
    \begin{subfigure}[b]{0.334\linewidth}
        \centering
        \includegraphics[width=0.99\linewidth]{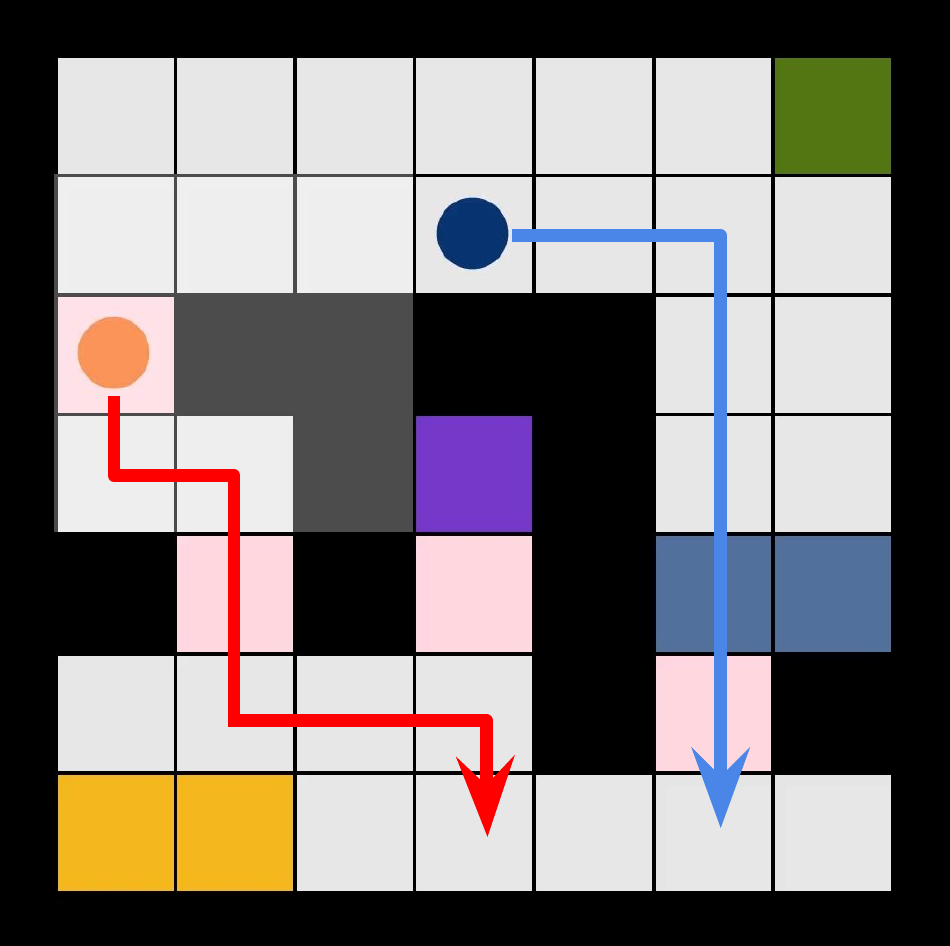}
        \caption{Timestep: 10-21}
        \label{fig: rollout_5}
    \end{subfigure}%
    \begin{subfigure}[b]{0.332\linewidth}
        \centering
        \includegraphics[width=0.99\linewidth]{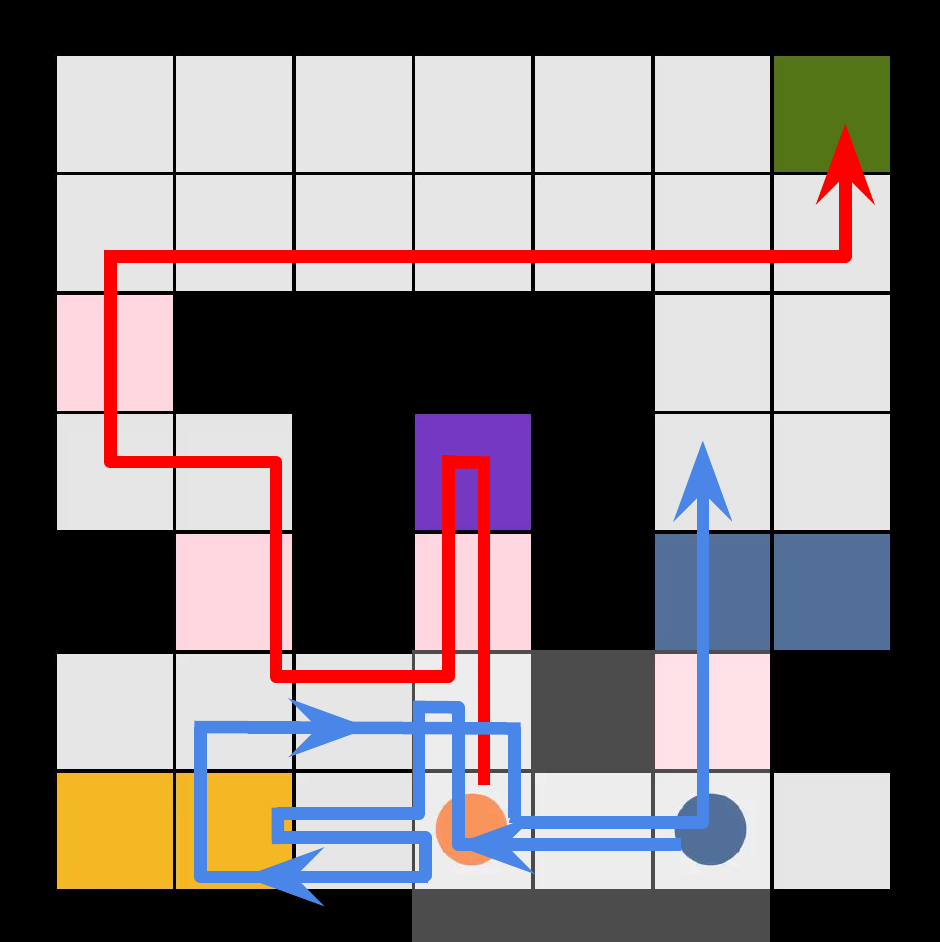}
        \caption{Timestep: 22 - 41}
        \label{fig: rollout_6}
    \end{subfigure}%
    \caption{$\mathbb{E}_5$: Roll-out under $\psigma_{\admrat}$.}
    \label{fig: minigrid_rollout_e5}
\end{figure}

Beyond qualitative performance, as illustrated in Table \ref{tab: gw_emp_mean} and Fig. \ref{fig: payoff_sys_vs_env_adv_rnd}, $\admrat$ strategies also maintain competitive quantitative performance. Table \ref{tab: gw_emp_mean} shows that $\admrat$ achieves similar or slightly higher average payoffs compared to $\adm^*$. 
This demonstrates that prioritizing safety with $\admrat$ does \emph{not} lead to overly conservative behaviors (compromise cost of task accomplishment). We observe that $\admrat$ strategies not only have a consistently higher winning rate ($1.6$-$3.9\times$) than $\adm^*$ but also maintain comparable payoffs. Thus, the results 
suggests that $\admrat$
strategies effectively 
enable \Sys to operate beyond winning region for diverse \Env behaviors (purely adversarial, purely cooperative, or mixed).    

\begin{figure*}[t]
    \centering
    \begin{subfigure}[b]{0.24\linewidth}
        \centering
        \includegraphics[width=0.99\linewidth]{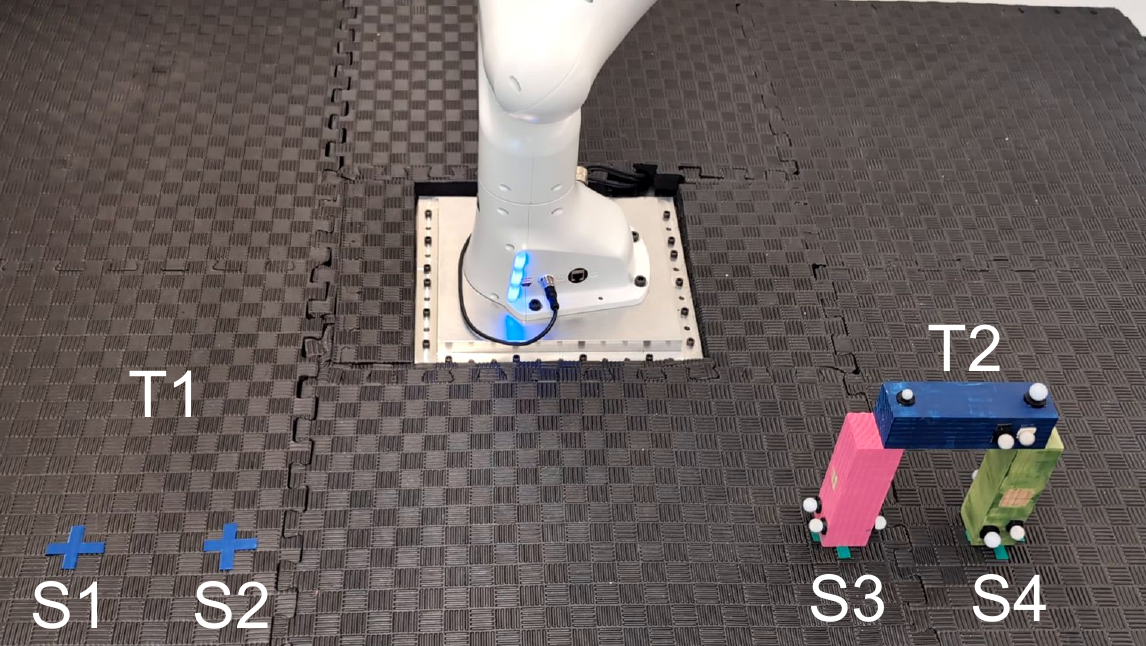}
        \caption{}
        \label{fig: manip1}
    \end{subfigure}%
    ~
    \begin{subfigure}[b]{0.24\linewidth}
        \centering
        \includegraphics[width=0.99\linewidth]{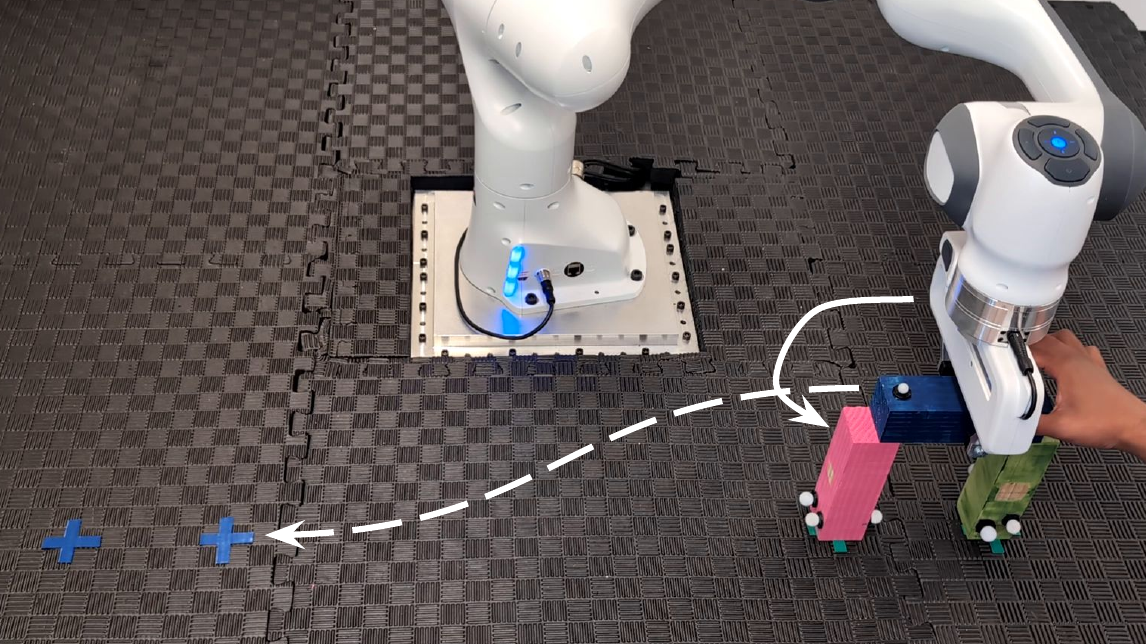}
        \caption{}
        \label{fig: manip2}
    \end{subfigure}%
    ~
    \begin{subfigure}[b]{0.24\linewidth}
        \centering
        \includegraphics[width=0.99\linewidth]{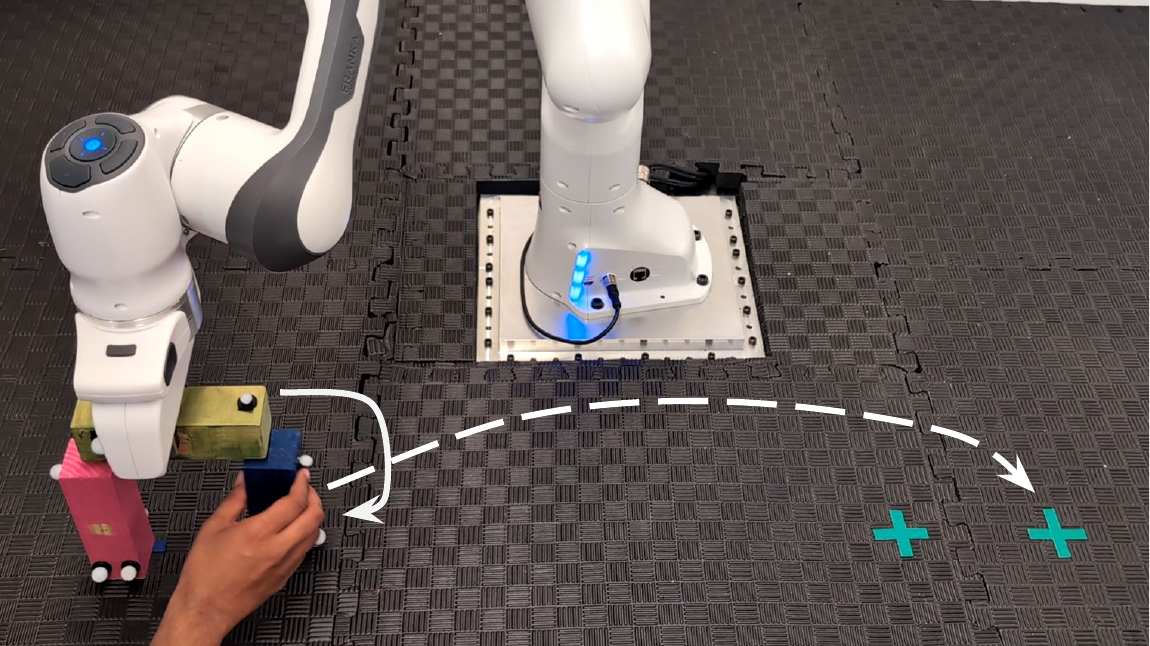}
        \caption{}
        \label{fig: manip3}
    \end{subfigure}%
    ~
    \begin{subfigure}[b]{0.24\linewidth}
        \centering
        \includegraphics[width=0.99\linewidth]{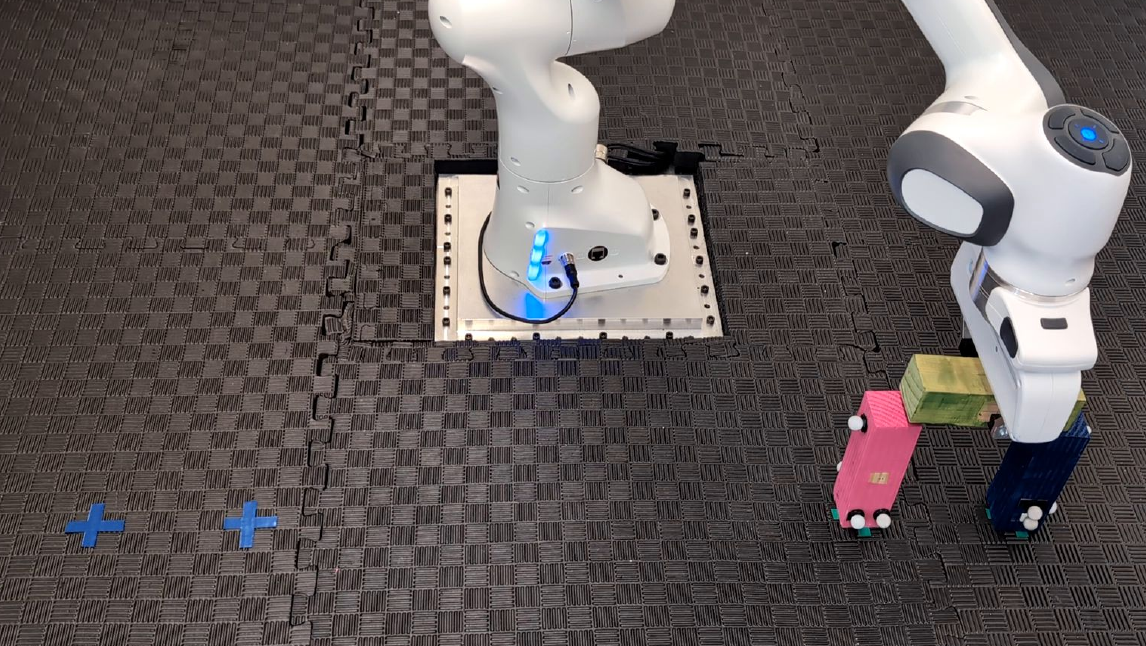}
        \caption{}
        \label{fig: manip4}
    \end{subfigure}
    \caption{Solid and dashed lines correspond to robot and human strategy, respectively. 
    (a) Initial setup for $\mathbb{M}_1$. (b) Robot transits to \texttt{blue} but human moves it to $S_2$. Robot reacts and moves \texttt{pink} to $S_1$. (c) Robot moves \texttt{green} to $T_1$ but human moves \texttt{blue} to $S_4$. The robot reacts and places \texttt{green} on $S_2$. (d) Robot builds arch at $A_2$.}
    \label{fig: manip_exp_1}
\end{figure*}

\begin{figure*}[t]
    \centering
    \begin{subfigure}[b]{0.24\linewidth}
        \centering
        \includegraphics[width=0.99\linewidth]{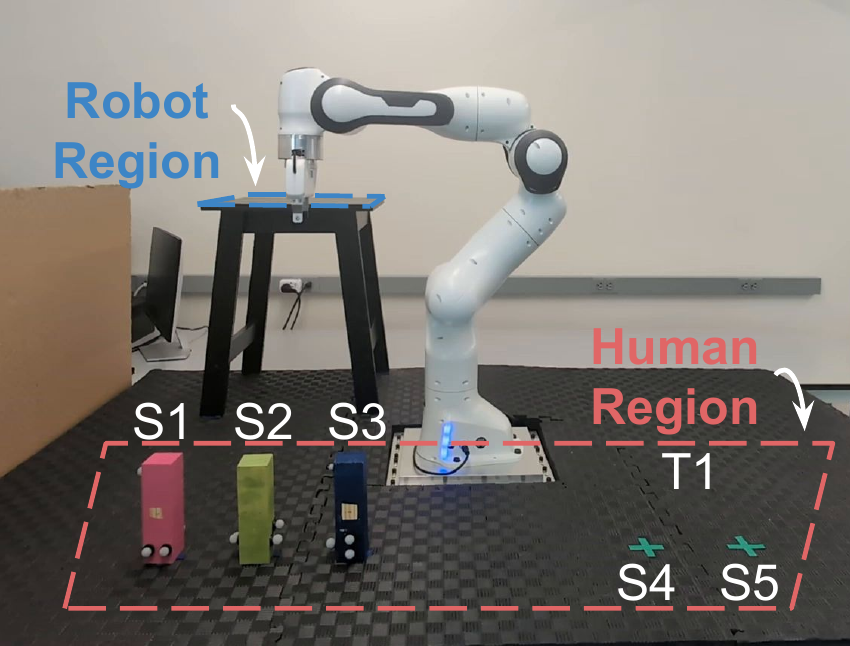}
        \caption{}
        \label{fig: manip5}
    \end{subfigure}%
    ~
    \begin{subfigure}[b]{0.24\linewidth}
        \centering
        \includegraphics[width=0.99\linewidth]{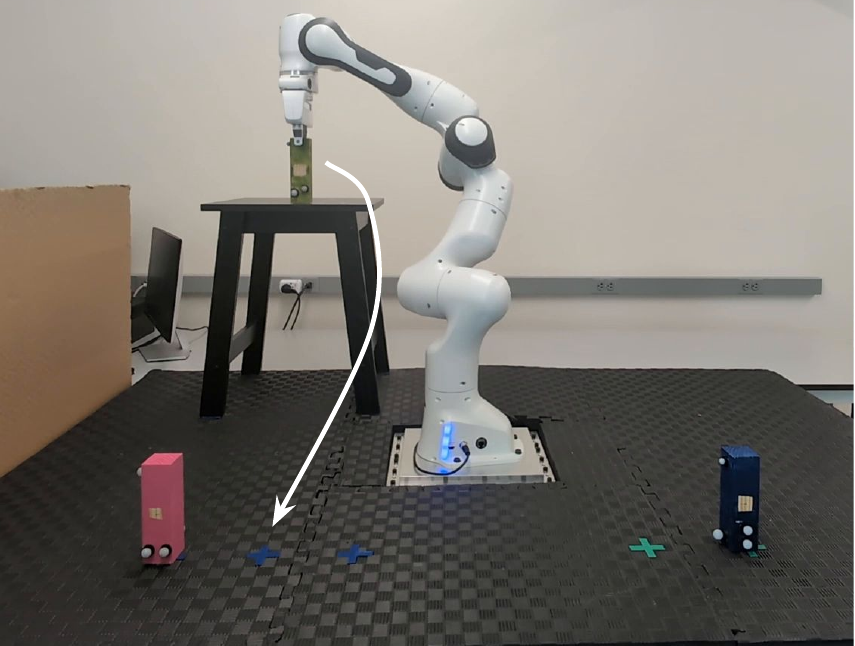}
        \caption{}
        \label{fig: manip6}
    \end{subfigure}%
    ~
    \begin{subfigure}[b]{0.24\linewidth}
        \centering
        \includegraphics[width=0.99\linewidth]{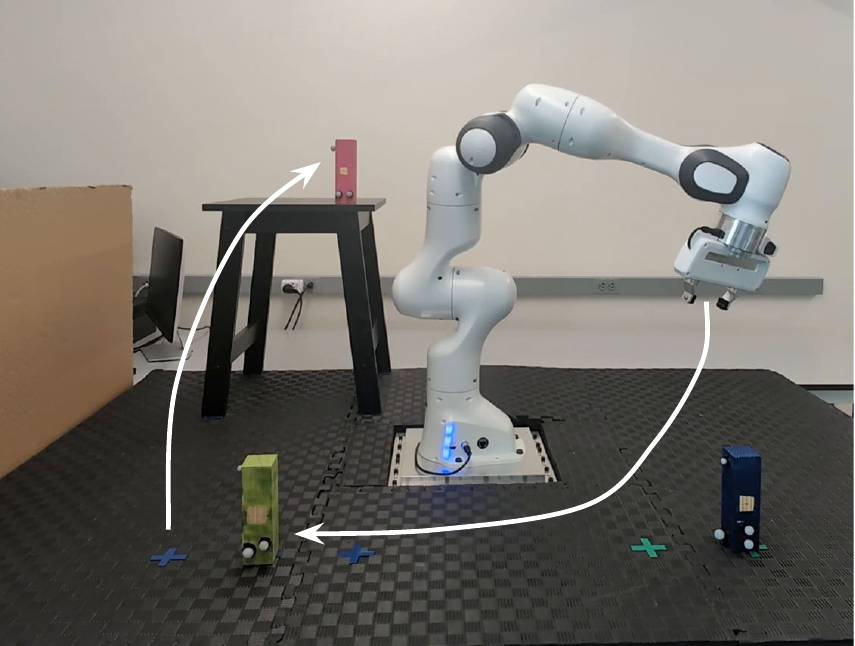}
        \caption{}
        \label{fig: manip7}
    \end{subfigure}%
    ~
    \begin{subfigure}[b]{0.24\linewidth}
        \centering
        \includegraphics[width=0.99\linewidth]{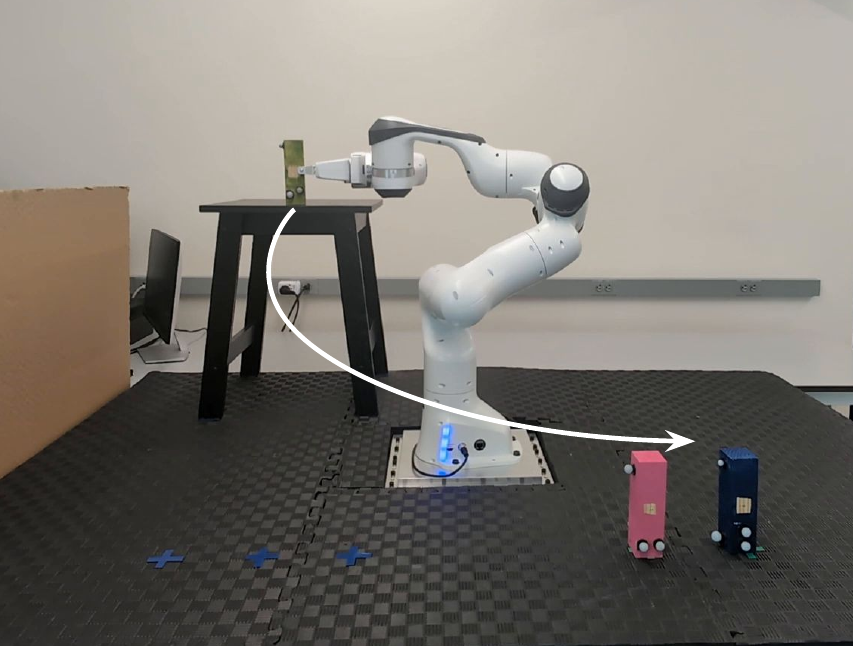}
        \caption{}
        \label{fig: manip8}
    \end{subfigure}\\
    \begin{subfigure}[b]{0.24\linewidth}
        \centering
        \includegraphics[width=0.99\linewidth]{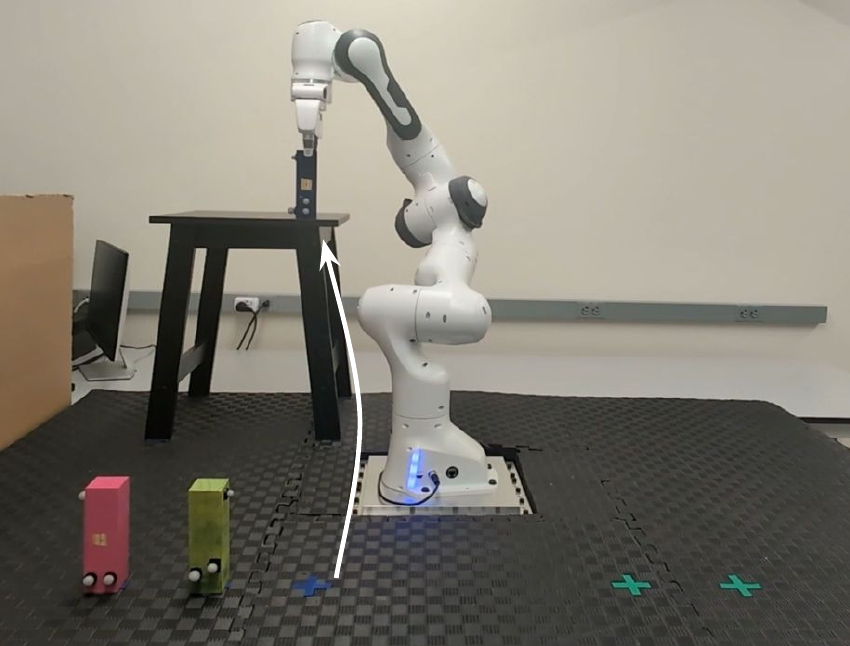}
        \caption{}
        \label{fig: manip9}
    \end{subfigure}%
    ~
    \begin{subfigure}[b]{0.24\linewidth}
        \centering
        \includegraphics[width=0.99\linewidth]{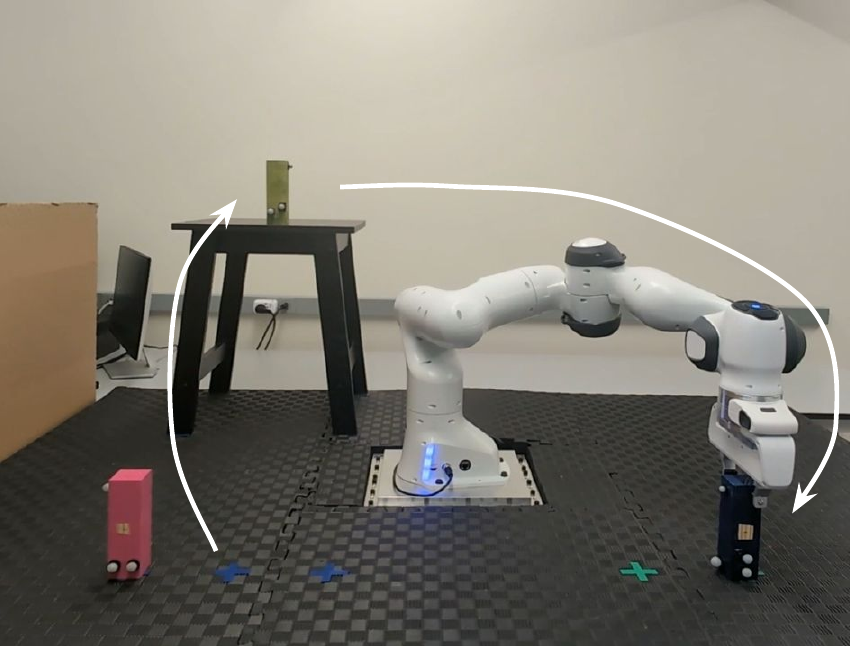}
        \caption{}
        \label{fig: manip10}
    \end{subfigure}%
    ~
    \begin{subfigure}[b]{0.24\linewidth}
        \centering
        \includegraphics[width=0.99\linewidth]{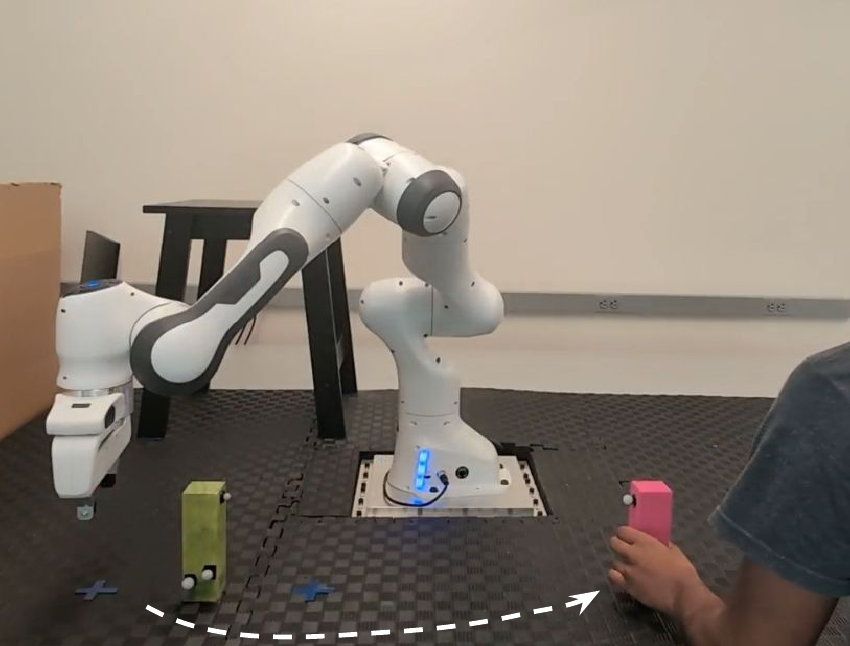}
        \caption{}
        \label{fig: manip11}
    \end{subfigure}%
    ~
    \begin{subfigure}[b]{0.24\linewidth}
        \centering
        \includegraphics[width=0.99\linewidth]{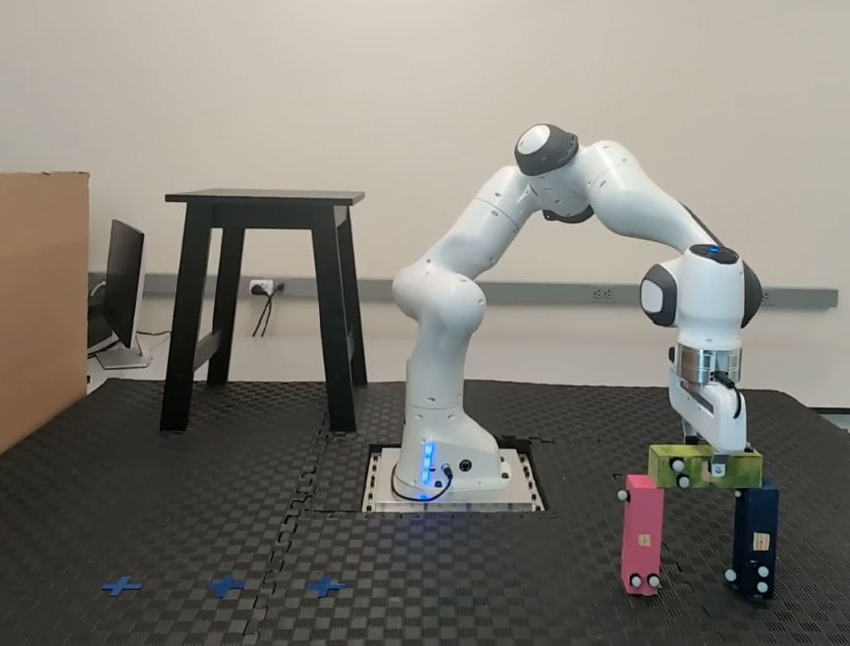}
        \caption{}
        \label{fig: manip12}
    \end{subfigure}
    \caption{
    \nedit{Two rollouts for $\mathbb{M}_2$: one (a)-(d) without and one (e)-(h) with human intervention.}
    (a)~Initial setup for $\mathbb{M}_2$. Robot first moves \texttt{blue} and then \texttt{green} to the stool (not shown in the figure). (b)~Next, robot moves \texttt{blue} to $S_5$ and moves \texttt{green} to $S_2$. This strategy enforces safety and gives human a chance to be cooperative. (c) $\sigma_{\safeadm}$ first moves \texttt{pink} and then \texttt{green} to the stool. This strategy enforces safety. (d) Finally, robot builds an arch in $S_4$, $S_5$ and $T_1$. 
    \nedit{
    (e)-(f) Robot moves \texttt{blue} and \texttt{green} to the stool and then \texttt{blue} to support location and \texttt{green} back to the table. (g) Human moves \texttt{pink} to support location. (h) Robot finishes the arch, by placing \texttt{green} at $T_1$, in fewer steps.}
    See supplementary material for videos.}
    \label{fig: manip_exp_all}
\end{figure*}

\paragraph*{Emergent Behaviors (Roll-outs)}
To demonstrate the emergent behaviors under $\admrat$, we unroll sample plays in $\mathbb{E}_1$, $\mathbb{E}_3$, and $\mathbb{E}_5$. 
The supplementary material includes videos of plays.
The results are shown in Figs.~\ref{fig: minigrid_env_1},~\ref{fig: minigrid_rollout_e3}, and \ref{fig: minigrid_rollout_e5}.

In $\mathbb{E}_1$ (Fig.~\ref{fig: minigrid_env_1}), 
$\psigma_{\admrat}$ initially directs the robot to move north. When the blue robot moves south, the robot moves east to avoid a collision. As the blue robot continues south, $\psigma_{\admrat}$ guides the robot north and then west, eventually reaching the green region.

We note that an $\adm$ strategy allows the orange robot to stay in place after moving north (at time step 3), but $\psigma_{\admrat}$ avoids this, as staying in place does not guarantee collision avoidance.

Figs.~\ref{fig: minigrid_rollout_e3} and \ref{fig: minigrid_rollout_e5} 
show roll-outs of $\psigma_{\admrat}$ against an intruder that is mostly adversarial, i.e., tries to catch our robot, in $\mathbb{E}_3$ and  $\mathbb{E}_5$.
The figures highlight key decision points and illustrate the strategic nature of $\safeadm$ strategies.

In $\mathbb{E}_3$, 
$\psigma_{\admrat}$ secures the door on the bottom and then moves west. 
In Fig.~\ref{fig: rollout_1}, 
a $\psigma_{\adm}$ assigns the action shown as a black arrow, but $\psigma_{\admrat}$ does not, even though it enables observing the intruder.
This is because that action allows the intruder to secure the door near the security region, leading to a violation of $\varphi_2$. 
In Fig.~\ref{fig: rollout_2}, the robot simultaneously secures the door and photograph the intruder, then reports to security. In Fig.~\ref{fig: rollout_3}, the robot proceeds to the green region through its secured door, which the intruder can not traverse.

In $\mathbb{E}_5$, a naive strategy for the robot is to secure the door on the bottom right. However, this strategy is ineffective as $\phi_3$ requires the robot to dry off every time it traverses through water. In Fig.~\ref{fig: rollout_4}, $\psigma_{\admrat}$ secures doors on the left while the intruder avoids being photographed. In Fig.~\ref{fig: rollout_5}, the robot returns to photograph the intruder before securing the door to security. Finally, the robot navigates through its secured doors to reach the green region while avoiding both water and the intruder (Fig.~\ref{fig: rollout_6}).

\subsection{Manipulation Domain Case study}

Here, we consider two manipulation domains, $\mathbb{M}_1$ and $\mathbb{M}_2$ shown in Figs. \ref{fig: manip1} and \ref{fig: manip5}, respectively. A robot ($\Sys$ player) and a human (\Env player) operate in the shared workspace and move objects. 
The states and transitions in the manipulation domain are as discussed in Section \ref{sec: prel}.A. The semantics of the game are as follows:
from a \Sys state, the robot commits to an action and evolves to \Env state. At \Env state, the human either chooses to move an object or do nothing. The human turn ends when the robot completes the action it committed to. The assumption is that the human does \emph{not} withhold an object and does \emph{not} move an object that the robot is about to grasp. The manipulation domain game abstraction is taken from  \cite{muvvala2022regret}.
Note that we can easily extend the existing model to capture more expressive interactions such as multiple human moves. We refer the reader to \cite[Sec. III]{muvvala2023stochastic} for more details.

There are three objects, \texttt{green}, \texttt{pink}, and \texttt{blue} in the workspace and the task for the robot is to build an arch with any two blocks as supports and the \texttt{green} block on top. We assume a uniform cost of 1 for all robot actions in both scenarios. 

\begin{table*}[t]
\centering
\caption{Scalability and computation times. The table reports, for each scenario, the model size 
(game $\G$, DFA $\mathcal{A}_{\varphi}$, and DFA game $\PA$), 
total strategy synthesis time, and percentage of time spent on major operations in Algs.~\ref{algo: adm_rat}-\ref{algo: safe_adm}. As $\safeadm$ exists from initial state, we need not compute $\hadm$.}
\label{tab: size_and_synth_time}
\begin{tabular}{c|rr|cr|rr |r|cccc|cc}
\toprule
\multirow{2}{*}{}  & \multicolumn{2}{c|}{$\G$} & \multicolumn{2}{c|}{$\mathcal{A}_{\phi}$} & \multicolumn{2}{c|}{$\PA$} & \multicolumn{1}{c|}{Str. Synth.} & \multicolumn{4}{c|}{Alg.~\ref{algo: adm_rat} ($\admrat$) Ops. (\%)} & \multicolumn{2}{c}{Alg.~\ref{algo: safe_adm} ($\safeadm$) Ops. (\%)} \\ %
& \multicolumn{1}{c}{$|V|$} & \multicolumn{1}{c|}{$|\Delta|$} & \multicolumn{1}{c}{$|Q|$} & \multicolumn{1}{c|}{$|\delta_{\phi}|$} & \multicolumn{1}{c}{$|S|$} & \multicolumn{1}{c|}{$|\delta_{\PA}|$} & \multicolumn{1}{c|}{Time (s)} & ${\coop}$ & ${\wco}$ & ${\wcoop}$ & ${\safeadm}$ & $\safe$ & ${\coop}$  \\ %
\midrule \midrule
$\mathbb{E}_1$ & 840 & 2,683 & 3 & 5 & 842 & 2,685 & 1.57 & 22.28 & 28.36 & 0.08 & 49.28 & 1.07 & 70.95 \\ %
$\mathbb{E}_2$ & 17,492 & 68,131 & 5 & 15 & 69,969 & 272,524 & 131.88 & 33.59 & 24.53 & 0.05 & 41.84 & 2.15 & 72.79 \\ %
$\mathbb{E}_3$ & 37,280 & 135,206 & 5 & 15 & 149,121 & 540,820 & 321.09 & 37.39 & 20.54 & 0.04 & 42.03 & 2.38 & 74.29 \\ %
$\mathbb{E}_4$ & 55,406 & 197,270 & 5 & 15 & 221,625 & 789,072 & 495.93 & 36.12 & 18.98 & 0.03 & 44.87 & 1.87 & 79.20 \\ %
$\mathbb{E}_5$ & 55,406 & 197,270 & 9 & 39 & 443,249 & 1,577,476 & 941.16 & 40.83 & 22.40 & 0.02 & 36.76 & 2.67 & 76.57 \\ %
\midrule
$\mathbb{M}_1$ & 3,898 & 17,058 & 2 & 3 & 3,899 & 16,999 & 4.34 & 26.91 & 22.77 & 0.01 & 50.32 & 0.82 & 57.04 \\ 
$\mathbb{M}_2$ & 15,280 & 81,600 & 3 & 5 & 15,282 & 81,530 & 38.22 & 22.15 & 13.05 & 0.00 & 64.80 & 0.67 & 84.33 \\
\bottomrule
\end{tabular}
\end{table*}

Prior works that consider this task either assume bounded human interventions
or restrict human moves such that a winning strategy always exists 
\cite{he2017reactive, muvvala2022regret}. We relax these assumptions by removing the bound and allow human to intervene everywhere.
For $\mathbb{M}_1$ in Fig.~\ref{fig: manip_exp_1}, we have 2 sets of locations $A_1 = \{S_1, S_2, T_1\}$ and $A_2 = \{S_3, S_4, T_2\}$ where the arch can be built. Here, $S_i$ and $T_j$ are supports and top locations for all $i \in \{1, 2, 3, 4\}$ and $j \in \{1, 2\}$. A block must be placed on top if and only if the corresponding support locations are occupied. The task $\phi_4$ is: %
\begin{equation*}
    \phi_4 = \Eventually (\pi_{\texttt{green},T_j} \wedge arch)
\end{equation*}
where $\pi_{\texttt{green},T_j}$ and $arch$ correspond to \texttt{green} block on top and all locations in either $A_1$ or $A_2$ being occupied, respectively.

Figs. \ref{fig: manip1}-\ref{fig: manip4} show a roll-out for robot under $\psigma_{\admrat}$ with two human moves. To build an arch with \texttt{green} on top, the robot first needs to dismantle the current arch. As shown in Fig.~\ref{fig: manip2}, the robot first attempts to grasp \texttt{blue} but before doing so, the human intervenes and moves \texttt{blue} to $A_1$. Under $\psigma_{\admrat}$, the strategy to build an arch in $A_1$ is safe and cooperative-optimal as it requires fewer actions than building an arch in $A_2$, if the human cooperates.
Thus, the robot first moves \texttt{pink} to support in $A_1$ and then attempts to move \texttt{green} on top. However, in Fig. \ref{fig: manip3}, human intervenes by moving \texttt{blue} to $S_4$ in $A_2$. $\psigma_{\admrat}$ is to place \texttt{green} in either arch locations and build arch in the other location, as it requires fewer moves. In Figs.~\ref{fig: manip3}-\ref{fig: manip4}, robot places \texttt{green} at $S_2$ and builds arch at $A_2$.

In $\mathbb{M}_2$ (Fig.~\ref{fig: manip_exp_all}), we add an additional constraint to $\phi_4$ that \texttt{green} must never be in a support location when an arch is constructed. %
\begin{equation*}
    \phi_5 = \phi_4 \wedge \Globally \big(\neg(\pi_{\texttt{green}, S_4} \wedge arch) 
    \wedge \neg(\pi_{\texttt{green}, S_5} \wedge arch)\big) 
\end{equation*}
where $\pi_{\texttt{green}, S_i}$ correspond to \texttt{green} block at support location $S_i$, and the arch locations are $S_4$, $S_5$, and $T_1$. 
For illustrative purposes, we consider
a robot region (on stool) where only the robot can manipulate objects and a human region (on table) where both human and robot can manipulate objects. For simplicity of presentation, \nedit{Figs. \ref{fig: manip5}-\ref{fig: manip8}} shows a roll-out with no human intervention. The supplementary video includes additional roll-outs.

$\psigma_{\admrat}$ is to first move and place \texttt{green} and \texttt{blue} on the stool (robot region). This ensures that the human can \emph{not} force task violation by building an arch with \texttt{green} as support. Next, a safe and cooperative-optimal strategy is to first place \texttt{blue} in support $S_5$ and then place \texttt{green} in a non-support location as shown in Fig.~\ref{fig: manip6}. This ensures that if the human cooperates, we can safely build an arch in fewer steps. In Fig.~\ref{fig: manip7}, under $\psigma_{\admrat}$, the robot commits to moving \texttt{pink} to the robot region to ensure the task feasibility. As discussed earlier, the robot then commits to moving \texttt{green} to the robot location as well. Finally, in Fig.~\ref{fig: manip8}, the robot first moves \texttt{pink} to the support and then moves \texttt{green} to the top to finish task~$\phi_5$.

\nedit{
Figs.~\ref{fig: manip9}-\ref{fig: manip12} show a second roll-out for $\mathbb{M}_2$ with one cooperative human move. Here, Figs.~\ref{fig: manip9}-\ref{fig: manip10} show the same moves as the previous rollout. However, when the robot is in transit to \texttt{pink}, human intervenes and places it at the support location as shown in Fig.~\ref{fig: manip11}. An admissibly-rational strategy is to grasp and place \texttt{green} on top. This is a safe, cooperative-optimal strategy and ensures that the robot finishes the task in fewer steps if the human does not intervene. In Fig.~\ref{fig: manip12}, the robot successfully finishes task $\phi_5$. 
}

\subsection{Scalability and Computation Time}
Table~\ref{tab: size_and_synth_time} reports the size of various abstractions and total synthesis time for computing $\admrat$ strategies and relative computation times averaged over 10 runs.

We observe that the strategy synthesis time grows polynomially
in the size of $\PA$. Further, as the size increases, the total strategy synthesis time is dominated by solving the cooperative game (whose winning region is much larger than the adversarial game). Combining strategies of $\coop$ and $\wco$ into $\wcoop$ is not costly per se, which explains the small overhead.

Synthesis of $\coop$  and $\safeadm$ combined requires more than $70\%$ of the total time for all scenarios, as this requires computing multiple fixed-points as discussed in Sec. \ref{sec: adm_rat_synth}.
In Alg.~\ref{algo: safe_adm}, most of the time is spent computing $\cVal^{s}$ values for states in $\PA$ as we need to back-propagate the optimal state values until we reach a least fixed-point of the attractor computation. In contrast, in a safety game, the values of the states are binary, i.e., safe or unsafe. Once a state is classified as unsafe, we need not reason over it again, which leads to faster computation time as seen in Table~\ref{tab: size_and_synth_time}.

Thus, the results show that synthesis time grows polynomially
in the size of the game and most of the computation time is spent computing $\safeadm$ strategies as it involves multiple fixed-point operations. Further, as the size of $\PA$ increases, $\coop$ computation dominates $\wco$ and $\safeadm$ computation, and computing $\wcoop$ requires minimal overhead.

\section{Conclusion}

This paper investigates what a robot should do when a winning strategy does not exist. We introduce admissibly-rational strategies, which retain the existence guarantees of admissible strategies, \nedit{except in losing region,} while enabling strategic behavior in the pending region. Unlike prior work, our synthesis approach reduces to a classical fixed-point computation, making it computationally efficient. We prove the algorithms are correct and run in polynomial time.

Through case studies, we demonstrate that admissibly-rational strategies produce effective behaviors in both competitive and non-competitive settings, performing as well as or better than admissible strategies in both qualitative and quantitative metrics.

One interesting future direction is to develop symbolic implementations for faster synthesis.  Another direction is to integrate reinforcement learning to synthesize an optimal admissibly-rational strategy based on the behavior (history of the interaction) of the other agent. Finally, for real-world deployment, it is important to consider and develop contingency plans if assumptions, such as the \Env player never withholds objects, are violated.

\bibliographystyle{IEEEtran}
\bibliography{IEEEabrv,refs}
\appendix
\section*{Proof of Proposition \ref{prop: g_p_equiv}}

\begin{proof}

\color{black}
We establish the equivalence by showing that the
construction of $\PA$ preserves plays, strategies,
and their associated payoffs.
First, consider the augmented game $\G_\varphi$,
as defined in Sec.~\ref{sec: game abstraction}. Define the projection
$\iota:S\to V\cup\{\vterm\}$ by
$\iota(s= (v,q))=v$ and
$\iota(\sterm)=\vterm$.
We extend $\iota$ to plays component-wise.

Conversely, every play
$P^{v_0}=v_0v_1\ldots$ on $\G_\varphi$
uniquely determines a play on $\PA$ through
the deterministic evolution of $\A_\varphi$.
Specifically, define
$\iota^{-1}(P^{v_0})=s_0s_1\ldots$, where
$s_i=(v_i,q_i)$,
$q_0=\delta_\varphi(q_0,L(v_0))$,
and
$q_{i+1}=\delta_\varphi(q_i,L(v_{i+1}))$.
Terminal states are mapped accordingly.
By construction, $\iota$ and $\iota^{-1}$ are inverse
mappings on plays starting from the respective
initial states. Moreover, a play on
$\G_\varphi$ satisfies $\varphi$ iff its corresponding play on $\PA$
reaches $S_f$.

Next, every \Sys strategy $\sigma$ on
$\G_\varphi$ induces a strategy
$\psigma$ on $\PA$ by
$\psigma(P^s)=
\sigma(\iota(P^s))$.
Conversely, every strategy $\psigma$
on $\PA$ induces a strategy $\sigma$
on $\G_\varphi$ by
$\sigma(P^v)=
\psigma(\iota^{-1}(P^v))$.
The same correspondence holds for \Env strategies.
Since corresponding plays follow identical actions
and incur identical costs, their payoffs are equal:
$\Val(P^{v_0}(\sigma,\tau))
=
\Val(P^{s_0}
(\psigma,\ptau)).$
Consequently, the cooperative and adversarial
values, including their optimal values, are
preserved under this correspondence.

Furthermore, since dominance is defined through
payoff comparisons against all \Env strategies,
payoff preservation implies that
$\sigma \succ \sigma' \iff
\psigma \succ \psigma'.$
Thus, admissibility is preserved.

Finally, objectives \textbf{O1} to \textbf{O3} in Def.~\ref{def: adm_rat} depend on
$\varphi$, admissibility, and the
corresponding cooperative and adversarial payoffs.
Since all these properties are preserved, a \Sys
strategy is $\admrat$ on $\G$ with respect
to $\varphi$ iff its corresponding
strategy is $\admrat$ on $\PA$.
\end{proof}

\begin{table}[tbp]
\centering
\caption{Summary of notations}
\label{tab: notations}
    \resizebox{1\linewidth}{!}{%
    \begin{tabular}{cll}
        \toprule
            & \textbf{Notation} & \textbf{Description} \\
            \midrule
            \multirow{4}{*}{\shortstack[c]{2-player \\ Game \\ $\mathcal{G}$}} & $V$ & Set of all states (\Sys: $V_s$, \Env: $V_e$) \\
             & $A$ & Set of all actions (\Sys: $A_s$, \Env: $A_e$) \\
             & $\play^v$ & A play starting from state $v$ \\
             & $\play^v(\sigma, \tau)$ & Play from $v$ induced by $\sigma$ and $\tau$ \\
            \midrule
            \multirow{2}{*}{\shortstack[c]{DFA \\ $\mathcal{A}_{\phi}$}} & $Q$ & Set of all states \\
             & $Q_f$ & Set of accepting/final states ($Q_f \subseteq Q$) \\
            \midrule
            \multirow{10}{*}{\shortstack[c]{DFA \\ Game \\ $\mathcal{P}$}} & $S$ & Set of all states (\Sys: $S_s$, \Env: $S_e$,\\
            & &\qquad \qquad \qquad \qquad \qquad Terminal: $\sterm$) \\
             & $S_{\win}$ & Winning region \\
             & $S_{\los}$ & Losing region \\
             & $S_{\pen}$ & Pending region \\
             & $S_{\safe}$ & Set of all safe states \\
             & $S_{\safeadm}$ & Region where a $\safeadm$ strategy exists \\
             & $S_{\hadm}$ & Region where a $\hadm$ strategy exists \\
             & $\play^s$ & A play starting from state $s$ \\
             & $\play^s(\psigma, \ptau)$ & Play from $s$ induced by $\psigma$ and $\ptau$ \\
            \midrule
            \multirow{10}{*}{\shortstack[c]{\Sys \\ Strategies}} & $\sigma$; \nedit{$\bm{\sigma}$} & \Sys player strategy \nedit{on $\G$ and $\PA$ respectively} \\
            & $\gSigma$; \nedit{$\pSigma$} & Set of all \Sys player strategies \nedit{on $\G$} \\
            & &\qquad \qquad \qquad \qquad \qquad \nedit{and $\PA$ respectively} \\
             & \nedit{$\pSigma_{\coop}$} & Set of all Cooperative Optimal strategies \\
             & \nedit{$\pSigma_{\wco}$} & Set of all Worst-case Optimal strategies \\
             & \nedit{$\pSigma_{\wcoop}$} & Set of all Worst-case Cooperative \\
             & & \qquad \qquad \qquad \qquad \quad  Optimal strategies \\
             & \nedit{$\pSigma_{\safe}$} & Set of all Safe strategies \\
             & \nedit{$\pSigma_{\safeadm}$} & Set of all Safe-admissible strategies \\
             & \nedit{$\pSigma_{\hadm}$} & Set of all Hopeful-admissible strategies \\
             & $\Sigma_{\admrat}$; \nedit{$\pSigma_{\admrat}$} & Set of all Admissible-Rational strategies \nedit{on} \\ 
             & &\qquad \qquad \qquad \qquad \qquad \nedit{$\G$ and $\PA$ respectively} \\
            \midrule
            \multirow{4}{*}{\shortstack[c]{\Env \\ Strategies}} & $\tau$; \nedit{$\bm{\tau}$} & \Env player strategy \nedit{on $\G$ and $\PA$ respectively} \\
            & $\gTau$; \nedit{$\pTau$} & Set of all \Env player strategies \nedit{on $\G$} \\
            & &\qquad \qquad \qquad \qquad \qquad \nedit{and $\PA$ respectively}\\
             & $\Tau_{\hopeful}$; \nedit{$\pTau_{\hopeful}$} & Set of all hopeful strategies \nedit{on $\G$ and $\PA$} \\ 
             & $\Tau_{\hopeless}$; \nedit{$\pTau_{\hopeless}$} & Set of all hopeless strategies \nedit{on $\G$ and $\PA$} \\
            \midrule
            \multirow{5}{*}{Valuations} & $L$ & Labeling function \\
            & $C$; \nedit{$\bm{C}$} & Cost function \nedit{on $\G$ and $\PA$ respectively} \\
             & $\Val$ & Payoff associated with a play \\
             & $\cVal^*$ & Cooperative value for state $* \in \{v, s\}$ 
             \\
             & $\aVal^*$ & Adversarial value for state $* \in \{v, s\}$
             \\
        \bottomrule
    \end{tabular}
    }
\end{table}
\section*{Proof of Lemma \ref{lem: adm_pen_reg}}
    \begin{proof}
First (\textbf{P1}), we show that \emph{any} \Sys player action from pending state to \Env player state in the losing region does \emph{not} belong to an admissible strategy. Next (\textbf{P2}), we will show that \emph{all} \Sys player actions that transition to states in the pending region belong to an admissible strategy. Finally, we show that all such actions belong to a \emph{finite-memory} admissible strategy.

By construction, for all states in the losing region $\cVal^{s} = \aVal^{s} = \infty$ and in the pending region $\cVal^{s} < \infty$ and $\aVal^{s} = \infty$. From \cite[Thm. 3]{muvvala2025admissible}, necessary and sufficient conditions for a strategy $\psigma$ to be admissible are
\begin{subequations}
    \begin{align}
        & \big(\cVal^{h}(\psigma) < \aVal^{h} \big) \;\; \vee \label{eq: first_adm_eq}\\
        & \big(\aVal^{h} = \aVal^{h}(\psigma) = \cVal^{h}(\psigma) = \acVal^{h} \big). 
    \end{align}
    \label{eq: adm_eq}
\end{subequations}
Here $h$ is a finite prefix of a play $\play^{s}$ and $\acVal^h := \min \{\cVal^h(\psigma) \mid \psigma \in \pSigma, \aVal^h(\psigma) \leq \aVal^h\}$ is the minimum cooperative value from all worst-case optimal strategies from state $s$.
The definitions for strategies, $\cVal^{{h}}$, and $\aVal^{{h}}$, are appropriately defined over history $h$
in \cite{muvvala2025admissible}. 
Given history $h$ and $s \in S_s \cap S_{\pen}$ the last state in $h$, consider two strategies $\psigma_1$ and $\psigma_2$ that are compatible with $h$ and diverge at $s$.

\textbf{P1:} Say $s_i = \delta_{\PA}(s, \psigma_i(h))$ for $i \in \{1, 2\}$. If $s_1 \in S_{\pen}$ and $s_2 \in S_{\los}$ then $\cVal^h(\psigma_2) \not< \aVal^h$ and $\aVal^{h} = \aVal^{h}(\psigma_2) = \cVal^h(\psigma_2) \neq \acVal^{h}$. Thus, every $\psigma$ that transitions to $S_{\los}$ from $S_{\pen}$ is not admissible.

\textbf{P2:} For all $\psigma$ that are compatible with $h$ and $s' = \delta_{\PA}(s, \psigma(h))$ where $s, s' \in S_{pen}$, we have that $\cVal^h(\psigma) \neq \infty$ while $\aVal^{h} = \aVal^{h}(\psigma) = \infty$. 
Further, for every history $h$ of $\play^{s_0} = s_0 s_1 s_2 \ldots s_n$ such that $s_j \in S_{\pen}$ for all $0 \leq j \leq n$; 
$\cVal^{h}(\psigma) < \aVal^{h}$ 
is satisfied.
Intuitively, under every strategy $\psigma$, there exists a path to the goal state if \Env player cooperates and there always exists an \Env player (adversarial) strategy that ensures a play never reaches a goal state. Thus, every action $a_s$ belongs to admissible strategy $\psigma$ as they satisfy Eq.~\eqref{eq: first_adm_eq}.

Finally, we show that $a_s$ belongs to a \emph{finite-memory} admissible strategy. 
\nedit{
Let $\psigma$ and $\psigma'$ be memoryless strategies such that $\psigma \in \pSigma_{\coop}$ and $\psigma'$ be a $\pSigma_{\wcoop}$. From Lemma~\ref{lem: wcoop_memoryless} and \cite{khachiyan2008short}, we know that they always exist.
Let $\psigma''$ play $a_s$ at the initial history $h = s$, where $\delta_{\PA}(s, a_s) \in S_{\pen}$. $\psigma''$ at every later history, $h\cdot\delta_{\PA}(s, a_s)$, plays as per $\psigma'(\last(h))$ if $\last(h) \in S_{\win}$ and $\psigma(\last(h))$ otherwise. Thus, for every history $h$ compatible with $\psigma''$ and ends in $S_{\pen}$, we have $\cVal^h(\psigma'') \neq \infty$ and $\aVal^h = \infty$. Thus $\psigma''$ satisfies Eq.~\eqref{eq: first_adm_eq} and is admissible. For histories that end in $S_{\win}$, we already show that $\psigma''$ is admissible in Lemma~\ref{lem: wcoop_adm_rat}. For histories that end in $S_{\los}$, they trivially satisfy Eq.~\eqref{eq: adm_eq} and are admissible. Thus, $\psigma''$ is admissible. Since $\psigma''$ must track the choice of $a_s$ at the first state, it is a finite-memory strategy that can be implemented as a 2-state transducer. }
\end{proof}

\section*{Proof of Lemma \ref{lem: sadm_adm_rat_equiv}}
    \begin{proof}
    We need to show that  $\psigma \in \pSigma_{\safeadm} \iff \psigma \in \pSigma_{\admrat}$. 

    \paragraph*{$(\psigma \in \pSigma_{\safeadm} \implies \psigma \in \pSigma_{\admrat})$} From Def. \ref{def: safeadm}, we have that, a strategy  $\psigma \in \pSigma_{\safeadm}$ only visits a subset of safe states $S_{\safeadm}$. As states $s \in S_{\los}$ do not belong to $S_{\safe} \supseteq S_{\safeadm}$, $\psigma$ ensures no play visits states in $S_{\los}$. Consequently, plays always visit states in $S_{\pen} \cup S_{\win}$, from which there always exists a play to $S_f$. Further, by design $\psigma$ only visits a subset of safe states $S_{\safeadm} \subseteq S_{\safe}$ 
    such that $\exists \ptau \in \pTau$ under which $\play^{s}(\psigma, \ptau) \models \varphi$. 

    From \cite[Theorem 3]{muvvala2025admissible}, a sufficient condition for strategy $\psigma \in \pSigma$ to be admissible is $\cVal^{s}(\psigma) < \aVal^{s}$ for plays starting from $s \in S$. For every state $s \in S_{s} \cap S_{\safeadm} \cap S_{\pen}$, we have $\aVal^{s} = \infty$. Further, $\cVal^{s}(\psigma) < \infty$ for all $\sigma \in \pSigma_{\safeadm}$ due to the second condition in Def. \ref{def: safeadm}. Thus, every strategy $\psigma \in \pSigma_{\safeadm}$ from states in $s \in S_{s} \cap S_{\safeadm} \cap S_{\pen}$ satisfies \textbf{O2}, thus $\psigma \in \pSigma_{\admrat}$. 

    \paragraph*{$(\psigma \not\in \pSigma_{\safeadm}) \implies (\psigma \not\in \pSigma_{\admrat}))$} From Def. \ref{def: safeadm}, $\psigma \not\in \pSigma_{\safeadm} \implies \neg 1 \vee \neg 2$ (conditions in the def). Informally, $\neg 1$ means starting from $s \in S_{s} \cap S_{\safeadm}$, either a play $\play^{s}$ induced by $\psigma \notin \pSigma_{\safeadm}$ visits states in $S_{\safe} \setminus S_{\safeadm}$ or $S_{\pen} \setminus S_{\safe}$. If $\neg 2$ holds then, there exists state $s \in S_{\safeadm}$ such that $\play^{s}(\psigma, \ptau) \not\models \varphi$ for any $\ptau \in \pTau$ and for every $\psigma \not\in \pSigma_{\safeadm}$.

    If $\neg 1$ holds then, $\forall \psigma \in \pSigma \setminus \pSigma_{\safeadm}$ there exists $\ptau \in \pTau$ such that $\play^{s}(\psigma, \ptau)$ either visits states in $S_{\safe} \setminus S_{\safeadm}$ or $S_{\pen} \setminus S_{\safe}$. If $\play^{s}(\psigma, \ptau)$ visits states $s' \notin S_{\safe}$ then there exists $\ptau \in \pTau$ such that $\play^{s'}(\psigma, \ptau)$ reaches $S_{\los}$ for every $\psigma$. Thus, $\psigma \notin \pSigma_{\admrat}$ as it does not enforce \textbf{O2} (task feasibility). 
    
    If $\play^{s}(\psigma, \ptau)$ visits states $s' \in S_{\safe} \setminus S_{\safeadm}$, then a safe strategy always exists from $s'$. However, safety, by definition, does not guarantee reachability to $S_f$.
    Observe that, by definition of $\safeadm$, from states in $S_{\safeadm}$, there must exists $\psigma' \in \pSigma_{\safeadm}$ such that $\play^{s}(\psigma', \ptau) \models \varphi$ for some $\ptau \in \pTau$. As $\psigma'$ performs as good as $\psigma$ ($\aVal^{s}(\psigma) = \aVal^{s}(\psigma') = \infty$) and sometimes better ($\cVal^{s}(\psigma) = \infty$, $\cVal^{s}(\psigma') < \infty$), $\psigma' \succ \psigma$. Thus, from states $s \in S_{\safeadm}$ and for all $\psigma \notin \pSigma_{\safeadm}$, $\psigma' \succ \psigma$. Thus, $\psigma \notin \pSigma_{\adm} \implies \psigma \notin \pSigma_{\admrat}$.    
    
    If $\neg 2$ holds then $\play^{s}(\psigma, \ptau) \not\models \varphi$ for all $\psigma \in \pSigma \setminus \pSigma_{\safeadm}$ and for all $\ptau \in \pTau$. From \cite[Theorem 3]{muvvala2025admissible}, a necessary condition for strategy $\psigma$ to be admissible is, if $\cVal^{s} < \aVal^{s}$ then $\psigma$ is admissible if and only if $\cVal^{s}(\psigma) < \aVal^{s}$. As $s \in S_{\safeadm}$, $\aVal^{s} = \infty$ and $\cVal^{s}(\psigma') < \infty$ for all $\psigma' \in  \pSigma_{\safeadm}$. As $\play^{s}(\psigma, \ptau) \not\models \varphi$ for all $\psigma \notin \pSigma_{\safeadm}$, we get $\cVal^{s}(\psigma) = \infty$. Thus, $\psigma' \succ \psigma$ for every $\psigma \notin \pSigma_{\safeadm}$. Hence $\psigma \notin \pSigma_{\adm} \implies \psigma \notin \pSigma_{\admrat}$.
\end{proof}

\section*{Proof of Lemma \ref{lem: hadm_adm_rat_equiv}}
    \label{proof: hadm_adm_rat_equiv}
    \begin{proof}
    We need to show that $\psigma \in \pSigma_{\admrat} \iff \psigma \in \pSigma_{\hadm}$. 

    $\psigma \in \pSigma_{\hadm} \implies \psigma \in \pSigma_{\admrat}$: By Def. \ref{def: hope_adm}, we have that every hopeful-admissible strategy is also admissible and worst-case optimal. Thus $\psigma \in \pSigma_{\adm}$ and $\psigma$ is $\wco$ against hopeful \Env strategies. Next, we need to show that there always exists a play that reaches $S_f$. We start by noting two important properties. 
    
    First, for a strategy to be admissible, a necessary condition is $\cVal^{s}(\psigma) < \aVal^{s}$ if $\cVal^{s} < \aVal^{s}$. For states $s \in S_{\hadm}$, $\aVal^{s} = \infty$ and $\cVal^{s} < \infty$.
    As $\psigma$ is by definition admissible, there must exist an \Env strategy $\ptau \in \pTau$ such that at least one play reaches $S_f$ ($\cVal^{s}(\psigma) < \infty$). 
    
    Second, for hopeless \Env strategies $\ptau \in \pTau_{\hopeless}$, the plays induced by such strategies, $\play^{s}(\psigma, \ptau)$, for every \Sys strategy $\psigma \in \pSigma_{\adm}$ reaches $S_{\los}$ (for some $s \in S_{\hadm}$). Thus, the induced plays never contain plays that only visit states in $S_{\pen}$ or reach $S_{\win}$. Thus, under $\ptau \in \pTau_{\hopeful}$, there must exist at least one play that reaches $S_{f}$ for every $\psigma \in \pSigma_{\adm}$.

    Thus, from the above two properties, we get that for every $\psigma \in \pSigma_{\adm}$, there exists $\ptau \in \pTau_{\hopeful}$ such that $\play^{s}(\psigma, \ptau) \models \varphi$ (reaches $S_{f}$). Thus, $\psigma \in \pSigma_{\admrat}$ is admissibly rational as it satisfies \textbf{O3}. 

    $\psigma \notin \pSigma_{\hadm} \implies \psigma \notin \pSigma_{\admrat}$: We observe that $\psigma \notin \pSigma_{\hadm}$ implies either $\psigma \notin \pSigma_{\adm}$ or $\psigma$ is admissible, but $\psigma$ is not worst-case optimal against hopeful \Env strategies. If $\psigma \notin \pSigma_{\adm}$ then by definition it is not $\hadm$. Next, we discuss the case where $\psigma$ is admissible but not worst-case optimal. From \cite[Theorem 3]{muvvala2025admissible}, a sufficient condition for a strategy to be admissible is $\cVal^{s}(\psigma) < \aVal^{s}$ if $\cVal^{s} < \aVal^{s}$. Thus, we could have cooperative strategies ($\cVal^{s}(\psigma)$) that are admissible but not worst-case optimal. However, as $\psigma$ is not worst-case optimal, it is not $\hadm$. Thus, $\psigma \notin \pSigma_{\hadm} \implies \psigma \notin \pSigma_{\admrat}$. 
\end{proof}

\section*{Proof of Theorem \ref{thm: admrat_memory}}

\section*{Proof of Theorem \ref{thm: safe_adm_thm}}
    \begin{proof}

Lemma \ref{lem: sadm_adm_rat_equiv} establishes that Conditions 1 and 2 of Def.~\ref{def: safeadm} are necessary and sufficient for a strategy to be admissibly rational from states in $S_{\safe}$. Thus, to prove the correctness of Alg. \ref{algo: safe_adm}, we need to show the algorithm only synthesizes strategies that satisfy Def. \ref{def: safeadm}. To show that the algorithm computes the set of all (memoryless) strategies, we show that it synthesizes the set of all strategies for Conditions 1 and 2.

\textit{Permissive Strategy Computation:}
Safety game computation in Alg. \ref{algo: safe_adm} is an attractor set computation that computes all safe states. By construction, \Sys player can take any action from a safe state and thus we compute the set of all safe strategies. Works \cite{bloem2018graph, manna1992temporal} prove the correctness of the algorithm. In work \cite{brihaye2017pseudopolynomial}, they establish the correctness of computing all memoryless strategies corresponding to $\cVal^{{s}}$.
Thus,  Alg. \ref{algo: safe_adm} computes the maximally permissive $\pSigma_{\safeadm}$ strategies. 
\end{proof}

\section*{Proof of Theorem \ref{thm: alg_sound}}

\end{document}